\documentclass[lettersize,journal]{IEEEtran}
\usepackage{amsmath,amsfonts}
\usepackage{algorithmic}
\usepackage{algorithm}
\usepackage{array}
\usepackage{textcomp}
\usepackage{stfloats}
\usepackage{url}
\usepackage{verbatim}
\usepackage{graphicx}
\usepackage{cite}

\usepackage{booktabs} 

\usepackage{multirow} 
\usepackage[flushleft]{threeparttable}
\usepackage{subcaption}
\usepackage{color}
\usepackage{utfsym}
\usepackage{float}

\usepackage{xcolor, colortbl}
\usepackage[colorlinks, linkcolor=blue, citecolor=blue]{hyperref}

\usepackage[margin=0.45in, includefoot]{geometry}
\usepackage{array}
\usepackage{tabularx} 
\usepackage{amsfonts}
\usepackage{ragged2e}
\usepackage{siunitx}
\usepackage{overpic} 

\usepackage{fancyhdr}
\fancypagestyle{firstpage}{
  \fancyhf{}
    \fancyhead[C]{%
      \parbox{0.8\textwidth}{\centering
        \vspace{2mm}
        \fontsize{10}{10}\selectfont
        \color{gray!90}
        This paper has been accepted for publication at the \\IEEE Transactions on Pattern Analysis and Machine Intelligence, 2026. © IEEE%
      }%
    }
  
}

\newcolumntype{Y}{>{\centering\arraybackslash}X}
\newcolumntype{Z}{>{\centering\arraybackslash}p{0.76cm}}
\usepackage{colortbl}
\definecolor{best}{RGB}{190,225,190}
\definecolor{second}{RGB}{190,210,240}
\definecolor{my_red}{RGB}{220, 60, 65}
\definecolor{my_blue}{RGB}{0, 90, 150}
\definecolor{my_green}{RGB}{35, 95, 30}

\hypersetup{
    colorlinks=true, breaklinks=true,
    urlcolor=blue, linkcolor=blue, anchorcolor=blue, citecolor=blue,
    hypertexnames=true, final=true,
    pdfpagemode = UseNone, 
    pdfauthor = {},
    pdftitle = {},
    pdfsubject = {},
    pdfkeywords = {}
}

\usepackage[normalem]{ulem}
\newcommand{\stkout}[1]{\ifmmode\text{\sout{\ensuremath{#1}}}\else\sout{#1}\fi}

\usepackage{xr}

\usepackage[switch]{lineno} 
\usepackage{comment}
\makeatletter
\newcommand*{\addFileDependency}[1]{
\typeout{(#1)}
\@addtofilelist{#1}
\IfFileExists{#1}{}{\typeout{No file #1.}}
}\makeatother

\begin{document}

\title{Event-based Optical Flow\\ Using Spatio-temporal Registration}

\author{Zhichao~Li,
        Arren~Glover,~\IEEEmembership{Member,~IEEE,}
        Lorenzo~Natale,~\IEEEmembership{Senior Member,~IEEE,}~and~Chiara~Bartolozzi,~\IEEEmembership{Member,~IEEE}
\IEEEcompsocitemizethanks{\IEEEcompsocthanksitem Zhichao Li is with Event-Driven Perception for Robotics, Istituto Italiano di Tecnologia, 16163 Genoa, Italy, Humanoid Sensing and Perception, Istituto Italiano di Tecnologia, 16163 Genoa, Italy, and also with University of Genoa, 16146 Genoa, Italy (e-mail: zhichao.li@iit.it).
\IEEEcompsocthanksitem Arren Glover and Chiara Bartolozzi are with Event-Driven Perception for Robotics, Istituto Italiano di Tecnologia, 16163 Genoa, Italy (e-mail: arren.glover@iit.it; chiara.bartolozzi@iit.it).
\IEEEcompsocthanksitem Lorenzo Natale is with Humanoid Sensing and Perception, Istituto Italiano di Tecnologia, 16163 Genoa, Italy (e-mail: lorenzo.natale@iit.it).

}
}

\markboth{Journal of \LaTeX\ Class Files,~Vol.~14, No.~8, August~2021}%
{Shell \MakeLowercase{\textit{et al.}}: A Sample Article Using IEEEtran.cls for IEEE Journals}


\maketitle
\thispagestyle{firstpage}

\begin{abstract}
 Optical flow forms a fundamental information for various motion related vision problems: e.g. SLAM, visual odometry, and object motion estimation. Event cameras are ideal vision sensors for on-line, dynamic tasks that require optical flow estimation, as they have high temporal resolution, high dynamic range and low latency. However, efficiently decoding optical flow from events for high frequency operation while maintaining accuracy is still an open problem. Batch-based optical flow algorithms (CNN or contrast maximisation) accumulate event data over a short period of time and achieve state-of-the-art performance in terms of accuracy, but at the cost of algorithm latency and lower update rates (on par with traditional cameras). In contrast, event-by-event algorithms only compute flow vectors in small, local regions, achieving a lower latency, but losing accuracy when global information is ignored.
 In this paper, we introduce a spatio-temporal registration framework to increase accuracy of current state-of-the-art event-by-event flow estimation, while also introducing a twofold algorithm acceleration approach and a real-time implementation strategy to mitigate the impact of computation scaling with event rate. We evaluate our event-by-event optical flow algorithm on MVSEC, achieving state-of-the-art results for event-by-event algorithms, and performance comparable to batch-based methods. Our method is also computationally efficient, enabling processing of the higher resolution DSEC dataset, and is the only event-by-event algorithm tested to run completely in real-time. Furthermore, we demonstrate its effectiveness and efficiency through qualitative evaluations on the ECD and the high-resolution M3ED datasets. Finally, we introduce a moving object dataset, which is outside the autonomous driving domain, to evaluate the general applicability of the proposed optical flow algorithm. The code is available open-source [\url{https://event-driven-robotics.github.io/event-flow-str/}].
\end{abstract}


\section{Introduction}
\label{sec:introduction}

%
%
%
%

\begin{figure*}[t]
\hspace{-0.4cm} 
\includegraphics[width=7.7in]{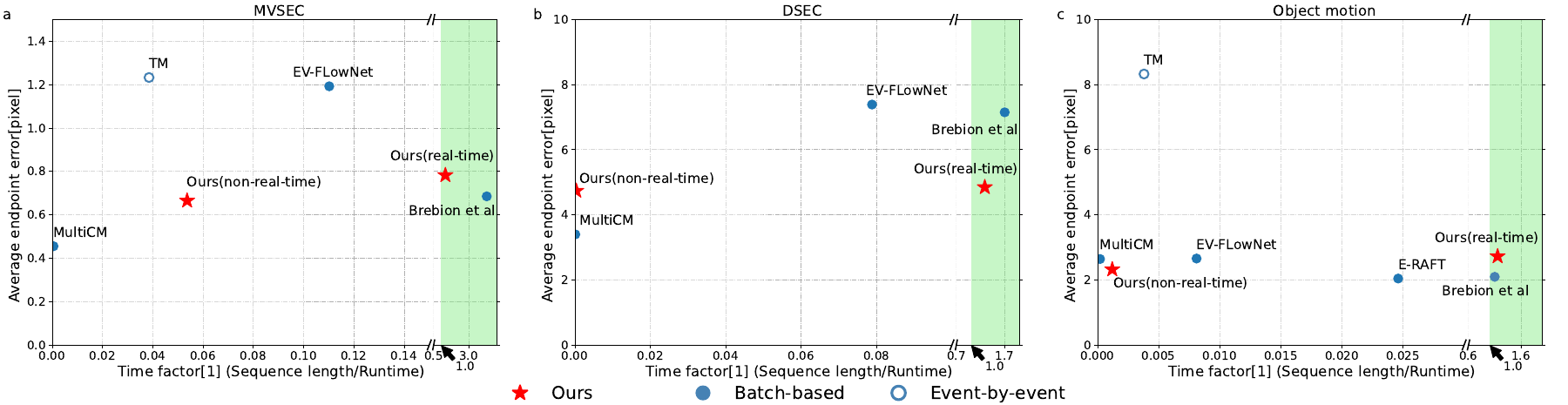}
\caption{Runtime vs. accuracy, comparing our algorithm to the state-of-the-art (see Table~\ref{table:real_time_computaion} for precise values). The x-axis shows the time factor, where large values indicate faster processing and better computational efficiency. a, b and c show results testing from MVSEC, DSEC and Object motion dataset respectively~(check Sec.\ref{sec:Datasets} for more details about datasets). The time factor~(check Section~\ref{sec: runtime comparison against SOTA} for the definition) $>=1$ means real-time (green background), while, for example, a time factor of 0.1 is $10 \times$ slower than real-time.}
\label{MVSEC_T_AC}
\end{figure*}

\IEEEPARstart{E}{vent} cameras~\cite{gallego2020event} are infiltrating research for both moving camera (e.g. autonomous driving~\cite{omeiza2021explanations, 9129849} or image stabilisation~\cite{guilluy2021video}) and stationary camera (e.g. security monitoring~\cite{9271895}) application domains. They are well suited for optical flow estimation due to their unique features: asynchronous pixels and data communication, sub-millisecond temporal resolution, low latency and high dynamic range. Without the global shutter (during which photons are integrated over a fixed time-period) motion blur is mostly eliminated, allowing accurate estimation of optical flow and fine motions, even during fast movement. 

However, frame-based optical flow algorithms cannot be transferred and used for event cameras directly while still exploiting the advantages of such cameras. Novel and appropriate event-based optical flow algorithms need to be developed to fully leverage event camera potential and produce high precision optical flow with low latency. 

Existing event-based optical flow algorithms can be divided into \textit{batch-based}, \textit{event-by-event} and \textit{spiking neural network} algorithms.
Batch-based algorithms integrate data from the full visual field over a period of time for which the optical flow needs to be estimated. The spatio-temporal patterns are processed within the batch, using all available (spatio-temporal) data simultaneously and therefore achieving a higher accuracy and robustness to common issues, such as the aperture problem. Neural network architectures~\cite{Zhu-RSS-18,9635975,ding2022spatio,lee2020spike,paredes2021back} and contrast maximisation frameworks~\cite{Gallego_2018_CVPR, liu2020globally} fall into this category. Due to the requirement of having to process a large chunk of data before the flow output can be extracted, these algorithms have a higher latency (on the order of standard camera algorithms) and the batch size must be tuned to the motion dynamics~\cite{fischer2022many, gehrig2022high}.
On the other hand, event-by-event optical flow~\cite{6589170,9144436,nagata2021optical,10008035} is computed for each asynchronous event incrementally, with much smaller amounts of data (both spatially and temporally) and can achieve lower latency. Such algorithms do not reach the accuracy of batch-based methods~\cite{shiba2022secrets, Gehrig3dv2021, liu2023tma, zhu2019unsupervised}, as they are not optimised globally over the image plane and are more sensitive to the aperture problem.
A third option is spiking neural networks~(SNNs), that are promising for learning/decoding spatio-temporal information from asynchronous events.
SNNs are adopted in some works~\cite{lee2020spike, 8660483, 9635975, kosta2023adaptive} for optical flow estimation. However, training a spiking network presents challenges, and neuromorphic hardware is required to operate such a network in real-time.

Obtaining event-by-event optical flow with high accuracy and frequency while reducing algorithm complexity and latency is still an open problem. Real-time operation is essential for deployment on live platforms, such as autonomous cars and robots.

In this work, we consider optical flow as a spatio-temporal registration problem, which allows us to mitigate the influence of incorrect flow vectors that are estimated when using a small aperture in an event-by-event algorithm. The estimation accuracy of flow vectors can be improved by extending the current state-of-the-art \textit{triplet matching} (TM) algorithm~\cite{10008035} by changing the processing of the distribution of flow vectors and the treatment of neighbourhood information. Additionally, we introduce efficient processing methods for flow vector estimation and demonstrate that accuracy is not negatively impacted. Based on these methods and combined with a guaranteed real-time technique, we propose a high precision, event-by-event, real-time optical flow algorithm.  The proposed algorithm is validated using open source event-driven datasets. MVSEC~\cite{zhu2018multivehicle} and DSEC~\cite{Gehrig21ral} are used as benchmark to compare our algorithm to the state-of-the-art, while ECD~\cite{mueggler2017event} and M3ED~\cite{Chaney_2023_CVPR} are used for qualitative evaluation. 
Additionally,  DSEC~\cite{Gehrig21ral} and M3ED~\cite{Chaney_2023_CVPR} are used to validate the real-time operation, as the higher resolution and higher event-rate pose challenges to achieve real-time operation, and require lightweight algorithms for tractable processing. Finally, we perform an algorithm comparison on a synthetic object motion dataset to evaluate optical flow in applications that go beyond the autonomous driving domain.

Several distinctive contributions are presented in this work:
\begin{enumerate}
\item Combining multiple triplet matched optical flow observations using spatio-temporal registration to improve accuracy and robustness of event-by-event algorithms while maintaining low-latency~(Section~\ref{spatio_temporal_registration}).
\item A twofold algorithm acceleration approach using a) an approximate solution for spatio-temporal registration~(Section ~\ref{solution-optical-flow}), and b) triplet search over the Surface of Active Events (SAE) instead of the full data stream~(Section ~\ref{fast triplet matching using a SAE}).
\item A real-time implementation that reduces the effect of computation scaling with event rate, with minimal impact on accuracy even for high-rate datasets~(Section ~\ref{sec:real_time_implementation}).
\item Contributions to event-based optical flow evaluation in the form of a moving object dataset~(Section~\ref{sec:accuracy_offline}) and evaluation results considering real-time constraints~(Section~\ref{sec:test_real_time}).
\end{enumerate}

\section{Related work: Event-based Visual Flow}
The related work on event-based visual flow is separated into categories of \textit{event-by-event}, \textit{batch}, and \textit{spiking networks}.

\subsection{Event-by-event}
Different methods have been proposed to perform the raw extraction of flow from the spatio-temporal structure of events. The first event-based optical flow~\cite{benosman2012asynchronous} paper applied Lukas-Kanade~\cite{lucas1981iterative} in neighbouring pixels over short time periods, which was extended to larger neighbourhoods by fitting planes in the x,y,t space~\cite{6589170} or by matching spatio-temporal event patterns to a set of biologically pre-defined filter banks~\cite{brosch2015event}, and also by searching for linearly consistent event triplets that can reject the noise present in dual pixel approaches~\cite{10008035}.

However, without additional constraints, these raw extraction methods are susceptible to the aperture problem and tend to recover only the flow component perpendicular to the local edge structure. Flow priors have been integrated in an Extended Kalman Filter~\cite{9268109}, and in graph-inspired message parsing algorithms~\cite{nagata2023tangentially}, which both showed improved robustness to the aperture problem. Alternatively,~\cite{9144436} took the mean of plane fitting in a dynamically adjusted region, and~\cite{10008035} proposed taking the mean of an aggregation of triplets rather than using them individually, again to provide aperture robustness. However, plane fitting discards away many possible correct true flow observations and also the mean is not the most robust statistical measurement for typical optical flow distributions~\cite{nagata2023tangentially}.

Finally, event-by-event optical flow algorithms have less thoroughly considered realistic real-time constraints. hARMS~\cite{stumpp2022harms} introduced an FPGA accelerated algorithm to reach 1.21 $M$events/s, indicating that acceleration is required - but still an order of magnitude short of modern camera event rates ($>$ 50 $M$events/s). Most other algorithms~\cite{benosman2012asynchronous,6589170,9144436,10008035} report on the range of 10-200 $k$events/s, or not at all~\cite{nagata2023tangentially, brosch2015event,9268109}. Relying on event sparsity is not enough to guarantee real-time processing and the algorithm must scale to high event rates. To do so, it is important to modify the complexity of the part of the algorithm that directly scales with the event-rate.

Compared with existing state-of-the-art approaches, our proposed method differs in several aspects. Specifically, it considers more events for spatial-temporal constraints in \textit{RoIs}, resulting in improved estimation accuracy and enhanced robustness to aperture. The use of the Surface of Active Events~(SAE), instead of the raw events from the camera, prevents the computational complexity from scaling with the event rate. In addition, owing to the proposed acceleration strategy, the overall framework is capable of real-time operation for high resolution modern cameras, while maintaining competitive accuracy.

\begin{figure*}[t]
\centering
    \hspace*{-4.5cm}  
    \begin{subfigure}[t]{.20\linewidth}
        \raisebox{1cm}{  
            \includegraphics[height=3.7cm]{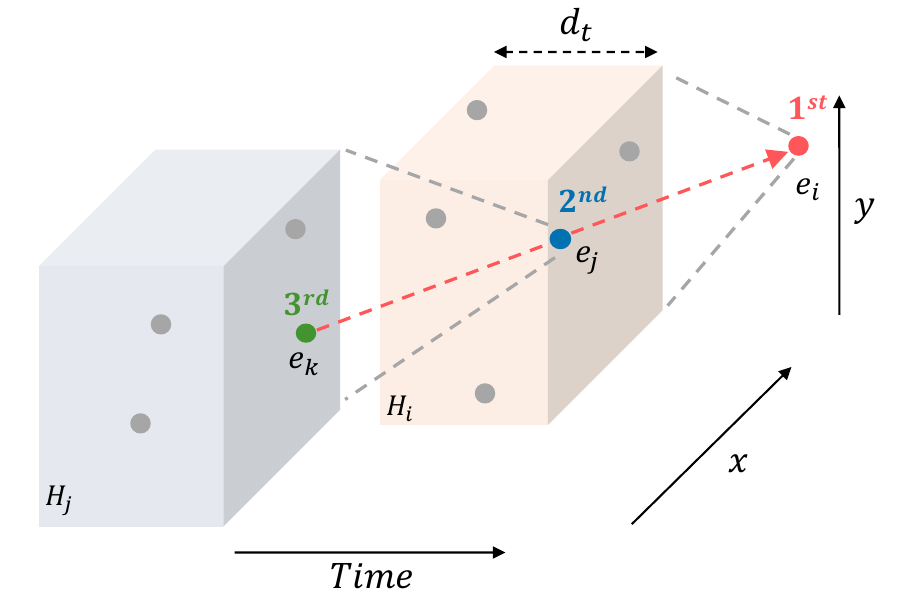}
            }
    \end{subfigure}
    \hspace*{0.08\linewidth}   
    \begin{subfigure}[t]{.5\linewidth}
        \includegraphics[height=6.5cm]{figs/main_figs/STR2.png}
    \end{subfigure}
    \\

 \caption{Optical flow vectors computation: (Left) Triplet searching for events. (Right) Event-based optical flow as a spatio-temporal registration problem. Events are triggered when brightness changes caused by motions of edges or points in the scene. Multiple triplet matches can exist for each event due to small apertures and noise in the spatio-temporal data connected by dash lines in the ligh gray. True optical flow can be estimated by finding the best spatio-temporal registration that matches the most common flow vector. Best spatio-temporal matches are highlighted in \textcolor{my_red}{red}, \textcolor{my_blue}{blue} and \textcolor{my_green}{green} points, which represent the \textcolor{my_red}{$1^{st}$}, \textcolor{my_blue}{$2^{nd}$}, and \textcolor{my_green}{$3^{rd}$} events in the spatio-temporal triplet connection corresponding to the ground-truth flow. The details of the registration~(Sec.\ref{spatio_temporal_registration}) and approximation~(Sec.\ref{solution-optical-flow}) strategy are shown on the right part.}
\label{fig_method}
\end{figure*}

\subsection{Batch}

Algorithmic methods for estimation of optical flow using batch of events have been proposed using contrast maximization~(CM)~\cite{Gallego_2018_CVPR}, which was extended to a multi-scale CM method in~\cite{shiba2022secrets}. Zhu and colleagues~\cite{7989517} designed a feature tracking method for accumulated event-frames, subsequently, a probabilistic model was employed to estimate optical flow. In~\cite{9064948}, Almatrafi and colleagues proposed a \textit{distance-surface} created by events and adopted standard frame-based methods for optical flow calculation. Similarly, Brebion et al.~\cite{9662996} introduced inverse exponential distance transform for accumulated event-frames, and adopted a parallel frame-based optical flow algorithm for real-time estimation.

Deep neural networks have also produced state-of-the-art results for event-based optical flow, and become mainstream~\cite{Zhu-RSS-18, ding2022spatio, paredes2021back, Gehrig3dv2021, liu2023tma, zhu2019unsupervised,ye2020unsupervised}. Early works using deep neural networks for event-based optical flow estimation were inspired by U-Net~\cite{ronneberger2015u}. In these cases, events are accumulated into an event-frame and input to the U-Net deep neural network~\cite{Zhu-RSS-18, zhu2019unsupervised, ye2020unsupervised}. Optical flow encodes spatio-temporal information, it can be decoded by analyzing correlation between consecutive frames/event-frames or pixels. The early work, RAFT~\cite{teed2020raft} was proposed to estimate frame-based optical flow. Later it was extended to E-RAFT~\cite{Gehrig3dv2021} for event-based optical flow task. To make full use of event spatio-temporal information, a spatio-temporal recurrent encoding-decoding neural network architecture was designed in~\cite{ding2022spatio}. A temporal motion aggregation approach was proposed in TMA~\cite{liu2023tma}, which could capture temporal continuity of event data and encode fine-grained motion information, further improving the optical flow accuracy. 

Among the deep learning based methods, supervised learning~\cite{Gehrig3dv2021} requires labeled accurate ground truth data that is usually difficult to obtain and largely unavailable~\cite{zhu2018multivehicle, Gehrig21ral}. The advantage of unsupervised or self-supervised~\cite{ding2022spatio, zhu2019unsupervised, ye2020unsupervised, hagenaars2021self, paredes2021back, Zhu-RSS-18} methods becomes obvious as labeled data is not required, which reduces the data annotation cost and enables learning from available large-scale datasets acquired for other purposes. It is also common for the optical flow task to be trained together with auxiliary tasks, such as photometric reconstruction~\cite{ding2022spatio, paredes2021back, Zhu-RSS-18}, image deblur, ego-motion or motion compensation/recovery~\cite{hagenaars2021self, ye2020unsupervised, zhu2019unsupervised}. Local minima can be avoided by optimising multiple target functions and feeding the result back into the training mechanisms for optical flow.

\subsection{Spiking Networks}
Spiking neural networks are naturally suited for processing asynchronous events and taking advantage of temporal information encoding and sparse representations. In~\cite{lee2020spike}, a hybrid spike CNN framework is proposed for optical flow. Input layers are designed as SNNs in order to encode spatio-temporal information effectively. To avoid the issue of spike signal vanishing, especially in deeper layers, convolutional layers were also integrated into the network. 
In~\cite{8660483}, a novel adaptive neuron model and stable spike-timing-dependent plasticity formulation are created, which facilitate the spike processing and learning in an unsupervised fashion. Moreover, in~\cite{9635975} a novel self-supervised learning framework is proposed for optical flow estimation. It has the capacity to integrate temporal information from small, subsequent slices of events. Because of the well designed self-supervised loss function, the convexity of the network is improved. Additionally, recurrent information has been proven to be useful for encoding spatio-temporal information~\cite{Gehrig3dv2021, liu2023tma}, hence, in \cite{kosta2023adaptive} it is adopted and utilized by a full spiking neural network, which overcomes the spike vanishing problem and captures the temporal information more effectively. However, for real-time operation of spiking networks, specific neuromorphic hardware is required. Without such hardware spiking network simulations can be more computationally heavy than traditional deep networks.

\begin{figure*}[t]
        \centering
        \includegraphics[width=1\linewidth]{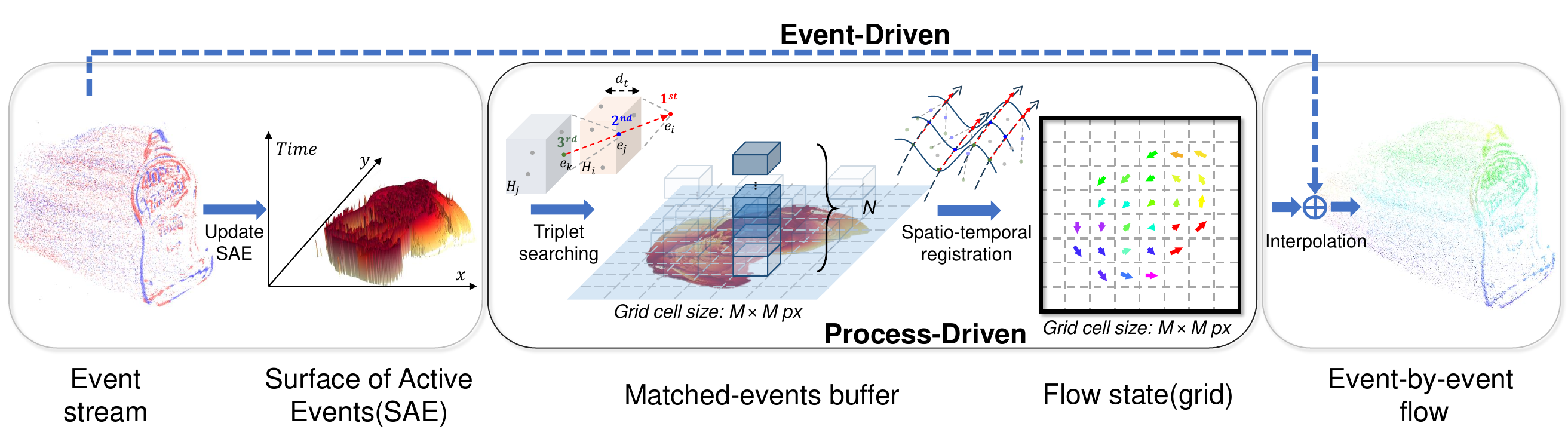}
    \caption{Pipeline of the proposed event-by-event optical flow algorithm. The input events update the Surface of Active Events~(SAE), over which triplet searching is performed to find potential flow vectors. Buffers are arranged in a grid with a cell size of $M \times M$ pixels, which accumulates triplet vectors spatially and temporally. Optical flow is estimated using the proposed spatio-temporal registration within each buffer of depth $N$, after which the buffer is cleared, and the corresponding flow state in the same grid cell of size $M \times M$ pixels is updated. Final optical flow is assigned to each event by sampling the interpolated flow state. Real-time can be achieved by running the pipeline as separate ``Event-Driven" and ``Process-Driven" processes.}
    \label{pipeline_fig}
\end{figure*}

\section{Methods}

The methodology describes the proposed spatio-temporal registration approach, including techniques used for increasing computational efficiency of the registration, and the management of event accumulation. The method for real-time, event-by-event optical flow is also introduced to reducing computational scaling with increasing event-rate. The full pipeline is illustrated in Fig.~\ref{pipeline_fig}.

\subsection{Event Format}
Event cameras can perceive brightness changes caused by changing light, including camera or object motion. If the brightness of a specific pixel increases or decreases beyond a (logarithmic) threshold, then an event will be triggered:
\begin{equation}
    e_k = \{\boldsymbol{x}_k, p_k, t_k\}
\end{equation}
$\boldsymbol{x}_k$ is pixel coordinate, $p_k$ is the polarity$\{-1, +1\}$ and $t_k$ is the timestamp of the triggered event.

\subsection{Problem Definition}\label{problem_definition}

Patterns of events, along both spatial and temporal axes, can be used to estimate the direction and speed of a point/edge under motion. With reference to Fig.~\ref{fig_method}, we define sequential events that are triggered by a moving point in the world reference frame as a group of connected events $S$. The problem becomes that of finding the correct group of events to form $S$ amongst the full set of events in the scene, $E$. If these connected events can be correctly associated, the optical flow can be estimated assuming a constant velocity over a small time gap using any two events in $S$:
\begin{equation}\label{eq2}
   \begin{split}
        \boldsymbol{v}_i = (\boldsymbol{x}_{i}-\boldsymbol{x}_{i-1})/(t_{i}-t_{i-1}),\  e_i, e_{i-1} \in S \;\;\;
    \end{split}
\end{equation}

However, a set of three events along a vector gives a robust optical flow estimate~\cite{10008035} and therefore we follow the method for \textit{triplet matching} to calculate possible flow vectors from the set $S$. From~\cite{10008035}, if given the coming event, $e_i$, the search step finds a candidate $2^{nd}$ event, $e_j$, within its spatio-temporal neighborhood, $H_i$, where
\begin{equation}
    H_i = \{j|t_i-\tau-d_t \leq t_j \leq t_i-\tau \ and\ \Vert \boldsymbol{x}_i-\boldsymbol{x}_j \Vert \leq d_s\}
\end{equation}%
in which $d_t$ is the temporal neighbourhood size, $d_s$ is the spatial neighbourhood size, and $\tau$ is the refractory period of the sensor. A $3^{rd}$ event, $e_k$, must be found within a similar neighborhood of $e_j$, Fig.~\ref{fig_method}. The matched triplets therefore satisfy the spatio-temporal constrain condition: 
\begin{equation}
    \begin{split}
        \boldsymbol{x}_i - \boldsymbol{x}_j = \boldsymbol{x}_j - \boldsymbol{x}_k\\
        \ t_i-t_j=t_j-t_k + \xi
    \end{split}
\end{equation}%
where $\xi$ is a tolerance parameter in the temporal axis.

While triplet matching is a robust method to remove noise and unrealistic flow vectors, regular edge motion produces many incorrect flow vectors that satisfy the constraints, as multiple sets of events $\{e_i, e_j, e_k\}$ can exist on a spatio-temporal plane caused by motion. Many of these vectors represent potentially unobservable motion perpendicular to the true flow vector due to the aperture problem, while others are coincidentally aligned events within noise. \cite{10008035} proposed a Gaussian weighted mean of the flow vectors observed from a single event while we instead propose a spatio-temporal registration solution to find connected events in $S$, performed over a larger spatial area to give a more robust estimate of the true flow vectors.

\subsection{Spatio-temporal Registration}
\label{spatio_temporal_registration}
We define the set of events in a spatio-temporal area, $E = \{e_{1}, e_{2},..., e_{n}\}$, from which a distribution of observed flow vectors can be extracted and spatio-temporal registration used to estimate the final optical flow (see Sec.~\ref{two-step op strategy} for a description on how the spatial set is sampled). As the spatial region is increased beyond a single pixel, the set will contain the motion produced by multiple scene points. Following Lucas Kanade~\cite{lucas1981iterative}, we rely on the local flow assumption that in a small enough neighborhood the motion will be consistent.

For each event in the set $E$, the triplet matching process finds flow vectors defined as $\boldsymbol{v}(\boldsymbol{x}, t)$, calculated by applying Eq.~\ref{eq2} to the first and the third event in each triplet in space and time. The set of found vectors from a single event $e_i$ is defined as $V_i$ while the full set of vectors, $\mathcal{V} = \bigcup_{i=1}^n V_i$, where $n$ is the number of events (with matched triplets) in set $E$. 

Assuming a mostly rigid scene structure, the set of observed vectors in $V_i$ cannot all be correct simultaneously, and the error, $\epsilon_i^\delta$ between the true flow, $\boldsymbol{v}_{\delta}$, and the observed flow from $e_i$ can be compared to only the single closest matching $\boldsymbol{v}_{ic} \in V_i$, i.e.:

\begin{equation}\label{eq:least-square-error}
        \epsilon_i^\delta = \min_{\boldsymbol{v}_{ic}\in V_i}\| \boldsymbol{v}_\delta-\boldsymbol{v}_{ic}\|_1
\end{equation}
where $\boldsymbol{v}_{ic}$ refers to the flow vector corresponding to the \textit{c-th} triplet match associated with event $e_i$.

Ideally, the true flow $\boldsymbol{v}_{\delta}$ can be searched and determined for each event in $E$, such that it minimizes the error, $\epsilon_i^\delta$. Therefore, we define the spatio-temporal registration over the full neighborhood as the problem of finding the flow vector $\boldsymbol{v}_\delta$ that minimizes the \textit{sum} of $\epsilon_i^\delta$ for all $\boldsymbol{v}'_\delta\in \mathcal{V}$:

\begin{equation}\label{eq:least-square}
        \boldsymbol{v}_\delta = \arg\min_{\boldsymbol{v}_\delta' \in \mathcal{V}}\bigg(\sum\limits_{i=1}^{n}\min_{\boldsymbol{v}_{ic}\in V_i}\| \boldsymbol{v}_\delta'-\boldsymbol{v}_{ic}\|_{1} \bigg)
\end{equation}
where the \textit{L1-norm} is chosen, as it is more robust to outliers than an \textit{L2-norm}.

The number of flow vectors scales with the number of events, therefore the computation load for the optimization approach needed to solve Eq.~\ref{eq:least-square} would quickly become prohibitive for real-time operations. To improve on this aspect, we propose an approximation solution.

\subsection{Registration Approximation}
\label{solution-optical-flow}

Instead of iterating all candidate flow vectors in $\mathcal{V}$, we propose an approximation of the optimal solution that balances accuracy and efficiency. The approximation first uses the full distribution of vectors in $\mathcal{V}$ instead of splitting the optimisations into subgroups $V_i$, and secondly proposes to use the median as a solution for the optimisation step.

\subsubsection{Distribution Approximation}

The two-layer optimisation in Eq.~\ref{eq:least-square} introduces many local minima which require ``switching" the closest vector within the internal minimisation. To smooth the optimisation landscape, and also simplify the optimisation function, Eq.~\ref{eq:least-square} can be rewritten as:
\begin{equation}\label{eq:least-square-middle}
        \boldsymbol{v}_\delta = \arg\min_{\boldsymbol{v}_\delta' \in \mathcal{V}'}\bigg(\sum\limits_{i=1}^{n}\| \boldsymbol{v}_\delta'-\boldsymbol{v}_{ic}\|_{1} \bigg)
\end{equation}
Given $\mathcal{V}'$ is the set of  best registered vectors (i.e. one vector for each event $e_i$), a subset of $\mathcal{V}$, and $\mathcal{V}$ are randomly distributed around $\boldsymbol{v}_\delta$, we can approximate Eq.~\ref{eq:least-square} with the optimisation over all sets of events in $\mathcal{V}$, thereby removing the need to find the set $\mathcal{V}'$: 

\begin{equation}\label{eq:least-square-simplified}
        \boldsymbol{v}_\delta = \arg\min_{\boldsymbol{v}_\delta' \in \mathcal{V}}\bigg(\sum\limits_{i=1}^{n}\| \boldsymbol{v}_\delta'-\boldsymbol{v}_{ic}\|_{1} \bigg)
\end{equation}

\subsubsection{Optimisation Approximation}

To efficiently calculate $\boldsymbol{v}_\delta$ from Eq.~\ref{eq:least-square-simplified}, we introduce the following:

\textbf{Lemma:}
Given $a_1, a_2,...,a_n\in\mathbb{R}$, $\arg\min\limits_{x\in \mathbb{R}}\sum_{p=1}^{n}|{x}-a_p|$~=~\textit{median}($a_{p}$) from \cite{li2009new}.

\textbf{Corollary}: The lemma can be extended to 2D vector,
if given $\boldsymbol{a}_1, \boldsymbol{a}_2, ...,\boldsymbol{a}_n \in\mathbb{R}^2 $, the \textit{median}($\boldsymbol{a}_{p}$) is still the solution of $\arg\min\limits_{\boldsymbol{x}\in \mathbb{R}^2}\sum_{p=1}^{n}\|{\boldsymbol{x}}-\boldsymbol{a}_p\|_1$. As $\sum_{p=1}^{n}\|{\boldsymbol{x}}-\boldsymbol{a}_p\|_1 = \sum_{p=1}^{n}\big\|\sum_{i=1}^{2}\|{x_i}-a_{pi}\|_{1}\big\|_1 = \sum_{i=1}^{2}\sum_{p=1}^{n}\|{x_i}-a_{pi}\|_1$ where $i$ represents the $i\text{-}th$ dimension of the vector~\cite{dodge1999multivariate}.

Given the above relationships, we can define the final approximation for the spatio-temporal registration as the median of all event velocity vectors in the volume, i.e.:

\begin{equation}\label{eq:final}
        \boldsymbol{v}_\delta = \textit{median}(\mathcal{V})
\end{equation}

An alternative strategy is to use the mean value as an approximation for the registration. While the mean strategy reflects the average of the overall flow vectors, it is highly sensitive to outliers and bias towards the normal flow along longer edges. In contrast, the median strategy captures the central tendency even when flow vector distributions skewed, providing greater robustness to outliers.

\begin{figure}[t]
\hspace{-0.0cm} 
\includegraphics[width=3.5in]{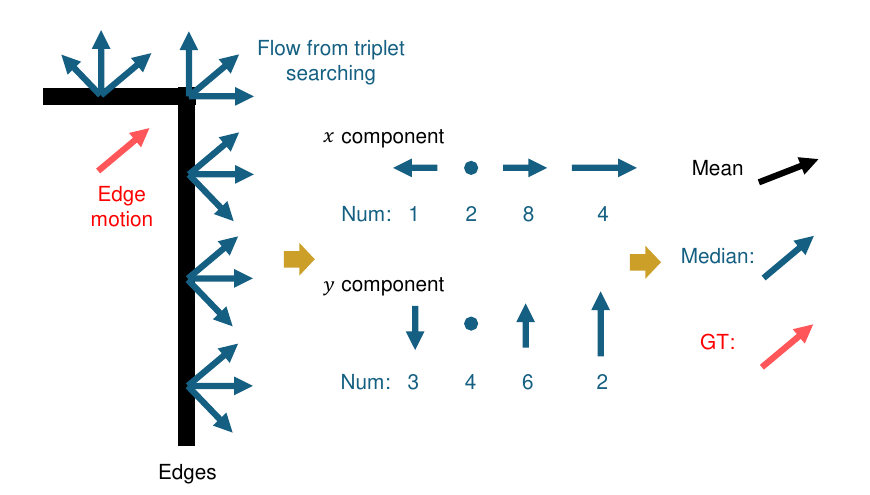}
\caption{A demonstration illustrating the mean value is biased towards the normal flow of the longest edge. The median value is less sensitive to the bias, resulting in a flow more robust to the aperture problem.}
\label{fig:mean_median}
\end{figure}

Both the two-layer registration and the approximation strategy are unable to completely solve the aperture issue. However, the median approximation provides some more robustness compared to the mean as described in Fig.~\ref{fig:mean_median}.

\subsection{Fast Triplet Matching using a Surface of Active Events}
\label{fast triplet matching using a SAE}
We propose the use of the Surface of Active Events~(SAE) for triplet searching to reduce event search time. The triplet matching algorithm from~\cite{10008035} searches for candidate events in spatio-temporal volumes by searching through the temporally ordered lists of events. The SAE organises events spatially recording only the timestamp of the most recent event for each pixel location, see Fig \ref{pipeline_fig}. The SAE gives constant time lookup for triplet candidates, and maintains only a single event per pixel, such that for any vector direction only a single triplet must be tested. Using the SAE, information about multiple events at the same pixel are not used, however these events actually correlate with the \textit{magnitude} of the brightness change (edge contrast) and give less information about \textit{motion}. Previous work has indicated the validity of using the SAE for optical flow estimation~\cite{6589170,9144436, nagata2021optical}, and an ablation study is performed to understand the impact on accuracy in Section~\ref{sec:ablation_study}.

\subsection{Vector Set ($\mathcal{V}$) Accumulation}\label{two-step op strategy}

The proposed optical flow is calculated using a spatio-temporal accumulation of flow vectors to form the set of vectors $\mathcal{V}$. A two-step procedure is performed to update a flow state, as shown in Fig~\ref{pipeline_fig}:

1) Spatial accumulation is achieved by dividing the image plane into grids with a cell size of $M\times M$. Within each grid cell, each pixel with a timestamp $t_i > t_u$ (where $t_u$ is the time of the last update of this  grid cell) forms the event set $E_{ij}$ where $i$ and $j$ are the grid cell indices. The triplet matching algorithm is performed on $E$ and all new triplet vectors are added to the vector set $\mathcal{V}_{ij}$.

2) The flow state, $\boldsymbol{\mathcal{F}}_{ij}$, of each grid cell is updated asynchronously, only once enough information has been accumulated to give a non-trivial distribution, i.e. when the size of $\mathcal{V}_{ij}>N$. The flow state is updated using Eq.~\ref{eq:final} and afterwards $\mathcal{V}_{ij}$ is emptied.

The conditions for when these actions are performed are described in the following sections.

\subsection{Event-by-event Optical Flow Output}\label{ev_op_output}

Event-by-event computation typically restricts the event-throughput (the number of events that can be processed per second) as there are a significant number of operations that need to be completed for each and every event. Therefore real-time event-by-event computation is restricted to very simple algorithms (e.g. creating the SAE). 

We achieve real-time, event-by-event computation as the flow calculation is not performed for each event (it feasibly cannot be), and only updating the SAE then assigning the most recent $\boldsymbol{\mathcal{F}}_{ij}$ to the event.
$\boldsymbol{\mathcal{F}}_{ij}$ is updated as-fast-as-possible simultaneuously in a parallel process, and therefore doesn't interrupt the event-by-event pipeline, shown in Fig.~\ref{pipeline_fig}.

The update rate of $\boldsymbol{\mathcal{F}}_{ij}$ is at a lower frequency than the event rate, however, it is fast due to the acceleration strategies proposed. Therefore the temporal error between event occurrence and flow estimation is minimal and still complies with Lucas-Kanade's~\cite{lucas1981iterative} original stipulation of unchanging flow over small spatio-temporal periods.

At this point a consideration could be made between `batch' processing and `event-by-event' processing. The key characteristic of `batch' processing is that over a certain period of time events are stored and then processed at once (typically fed into a network, or a global optimization) which typically adds tens to hundreds of milliseconds of latency. In addition if the batch is not large enough to capture the scene dynamics estimation will be erroneous. Our algorithm has:
\begin{itemize}
    \item a single output event for each input event, which occurs with microsecond algorithmic latency,
    \item maintains a continuous event history using the SAE (no temporal cut-off at the end of the batch).
\end{itemize}
The small sets of events used to compute the optical flow begin to move our algorithm towards a `hybrid' approach. Optical flow (and actually most visual algorithms), defined by Lucas-Kanade~\cite{lucas1981iterative}, \textit{requires} such spatio-temporal accumulation and assumption of consistency: it cannot be computed using a single event. We propose that we are still achieving as close to event-by-event optical flow as possible to enable real-time operation.

\begin{table*}[t]
    \newcolumntype{Y}{>{\centering\arraybackslash}X}
    \caption{\textsc{Quantitative Evaluation on MVSEC Dataset.}}
    \renewcommand\tabcolsep{2.3pt}
	\centering
    \begin{tabularx}{0.97\textwidth}{Y Y Y Y Y Y Y Y Y Y Y}
        \cline{1 - 3}
        \toprule[1.0pt]
      
        \multirow{2}{*}{\textbf{}} &Sequence
        &
        &\multicolumn{2}{c}{outdoor\underline{~}day1}
         &\multicolumn{2}{c}{indoor\underline{~}flying1}
         &\multicolumn{2}{c}{indoor\underline{~}flying2}
         &\multicolumn{2}{c}{indoor\underline{~}flying3} 
        \\
        &&Type&{AEE} &\%Out3  &AEE &\%Out3 &AEE&\%Out3 &AEE&\%Out3\\
        \hline
        \multicolumn{1}{c}{1-frame interval}  \\
        \hline
        \multirow{3}*{SSL}  
        &\multicolumn{1}{c|}{EV-FlowNet\cite{Zhu-RSS-18}}&B& 0.49 & 0.20 &1.03 &2.22 &1.72 &15.10 &1.53&11.90 \\  
        
        &\multicolumn{1}{c|}{Spike-FlowNet\cite{lee2020spike}}&B& 0.49 & - &0.84 & - &1.28 &- &1.11 &-  \\  
        
        &\multicolumn{1}{c|}{STE-FlowNet\cite{ding2022spatio}}&B &0.42 &\cellcolor{second}\textbf{0.00} &0.57 &0.10  &0.79 &1.60 &0.72 &1.30  \\
    
        \hline
    
        \multirow{3}*{USL}  
        &\multicolumn{1}{c|}{EV-FlowNet\cite{zhu2019unsupervised}}&B& 0.32 &\cellcolor{second}\textbf{0.00} &0.58 &\cellcolor{second}\textbf{0.00} &1.02 &4.00 &0.87&3.00  \\  
        
        &\multicolumn{1}{c|}{ConvGRU-EV-FlowNet\cite{hagenaars2021self}}&B& 0.47 & 0.25 &0.60 & 0.51 &1.17 &8.06 &0.93 &5.64  \\  
        
        &\multicolumn{1}{c|}{FireFlowNet\cite{paredes2021back}}&B &1.06 &6.60 &0.97 &2.60  &1.67 &15.30 &1.43 &11.00  \\
        
        \hline
        
        \multirow{2}*{SL}  
        &\multicolumn{1}{c|}{E-RAFT\cite{Gehrig3dv2021}}
        &B
        &\cellcolor{second}\textbf{0.24}&\cellcolor{second}\textbf{0.00} 
        &1.10 
        &5.72 
        &1.94 
        &30.79 
        &1.66
        &25.20 \\  
        
        &\multicolumn{1}{c|}{TMA\cite{liu2023tma}}
        &B
        &0.25 
        &0.07 
        &1.06 
        &3.63 
        &1.81 
        &27.29 
        &1.58
        &23.26 \\  
    
        \hline

        \multirow{7}*{MB}  
        &\multicolumn{1}{c|}{Brebion et al\cite{9662996}}
        &B
        &0.53 
        &0.20 
        &0.52 
        & 0.10 
        &0.98 
        &5.50 
        &0.71 
        &2.10  \\  

        &\multicolumn{1}{c|}{MultiCM(w/o time aware)\cite{shiba2022secrets}} 
        &B
        &0.30 
        &0.11 
        &\cellcolor{second}\textbf{0.42} 
        &0.09  
        &\cellcolor{second}\textbf{0.60} &\cellcolor{second}\textbf{0.59} &\cellcolor{second}\textbf{0.50} &\cellcolor{second}\textbf{0.29} \\
        \cline{2-11}
        \cline{2-11}
        &\multicolumn{1}{c|}{Nagata et al\cite{nagata2021optical}}
        &E 
        & 0.77 
        & - 
        &0.62 
        & - 
        &\cellcolor{best}\textbf{0.93} 
        &- 
        &0.84
        & - \\  
        &\multicolumn{1}{c|}{Akolkar et al\cite{9144436}}
        &E  
        &2.75 
        & - 
        &1.52
        & -  
        &1.59 
        &- 
        &1.89 
        & -  \\

        &\multicolumn{1}{c|}{Triplet matching\cite{10008035}}&E & 0.90 & 3.10 &1.10 &2.90  &1.70 & 13.40  &- &-  \\
        
        &\multicolumn{1}{c|}{Ours}
        &E 
        &\cellcolor{best}\textbf{0.42} 
        &\cellcolor{best}\textbf{0.27} 
        &\cellcolor{best}\textbf{0.57}
        &0.47 
        &0.94 
        &\cellcolor{best}\textbf{4.26} 
        &\cellcolor{best}\textbf{0.73} 
        &\cellcolor{best}\textbf{2.72}\\

        &\multicolumn{1}{c|}{Ours~(real-time)} 
        &E 
        &0.49 
        &\cellcolor{best}\textbf{0.27}
        &0.65 
        &\cellcolor{best}\textbf{0.18}
        &1.10 
        & 5.12
        &0.89 
        &3.46\\
        \hline
    
        \multicolumn{1}{c}{4-frame interval}  \\    
        \hline
    
        \multirow{4}*{SSL}
        &\multicolumn{1}{c|}{EV-FlowNet\cite{Zhu-RSS-18}}
        &B
        & 1.23 
        & 7.30 
        &2.25 
        &24.70 
        &4.05 
        & 45.30 
        &3.45 
        &39.70  \\  
        &\multicolumn{1}{c|}{Spike-FlowNet\cite{lee2020spike}}
        &B 
        & 1.09 
        &- 
        & 2.24
        & - 
        &3.83 
        & - 
        &3.18 
        & -  \\
    
        &\multicolumn{1}{c|}{STE-FlowNet\cite{ding2022spatio}}
        &B 
        & 0.99 
        &3.90 
        & 1.77 
        &14.70 
        &2.52 
        &\cellcolor{second}\textbf{26.10} 
        &2.23 
        &22.10   \\
        
        \hline
        \multirow{2}*{USL}
        &\multicolumn{1}{c|}{EV-FlowNet\cite{zhu2019unsupervised}}&B
        & 1.30 
        & 9.70 
        &2.18 
        &24.20 
        &3.85 
        & 46.80 
        &3.18 
        &47.80  \\  
        &\multicolumn{1}{c|}{ConvGRU-EV-FlowNet\cite{hagenaars2021self}}&B 
        & 1.09 
        &- 
        & 2.24
        & - 
        &3.83 
        & - 
        &3.18 
        & - \\
        \hline
    
        \multirow{2}*{SL}  
        &\multicolumn{1}{c|}{E-RAFT\cite{Gehrig3dv2021}}
        &B
        &0.72 
        &1.12 
        &2.81 
        &40.25 
        &5.09 
        &64.19 
        &4.46
        &57.11  \\
        
        &\multicolumn{1}{c|}{TMA\cite{liu2023tma}}
        &B
        &\cellcolor{second}\textbf{0.70} &\cellcolor{second}\textbf{1.08} 
        &2.43 
        &29.91 
        &4.32 
        &52.74 
        &3.60 
        &42.02 \\  
    
        \hline
        \multirow{5}*{MB}
        &\multicolumn{1}{c|}{Brebion et al\cite{9662996}}&B&1.47 &11.87 &2.25 & 23.25 & 4.65 &51.18 & 3.48 & 40.07  \\  

        &\multicolumn{1}{c|}{MultiCM(w/o time aware)\cite{shiba2022secrets}}
        &B
        & 1.25 
        & 9.19 
        &\cellcolor{second}\textbf{1.68} &\cellcolor{second}\textbf{12.75} &\cellcolor{second}\textbf{2.49} 
        & 26.31 
        &\cellcolor{second}\textbf{2.06} &\cellcolor{second}\textbf{18.93}   \\
        \cline{2-11}    
       
        \cline{2-11}
        &\multicolumn{1}{c|}{Triplet matching\cite{10008035}}
        &E 
        & 3.60 
        & 49.00 
        &4.10 
        &53.90 
        &6.40 
        & 71.80 
        &- 
        &-  \\

        &\multicolumn{1}{c|}{Ours}&E 
        &\cellcolor{best}\textbf{1.49} 
        &\cellcolor{best}\textbf{10.70} 
        &\cellcolor{best}\textbf{1.99} 
        &\cellcolor{best}\textbf{18.50}  
        &\cellcolor{best}\textbf{3.17} 
        &\cellcolor{best}\textbf{36.45}  
        &\cellcolor{best}\textbf{2.44} 
        &\cellcolor{best}\textbf{23.91}  \\
        
        &\multicolumn{1}{c|}{Ours~(real-time)} &E& 1.83 &15.99 
        &2.29 &25.36
        &3.71 & 47.03
        &2.96 &35.17 \\
        \bottomrule[1.1pt]

    \end{tabularx}

    \label{table:MVSEC}
     {\justifying \noindent Results are reported for event-by-event and batch-based group respectively. In general our method obtains the best results among event-by-event algorithms and shows comparable results when compared to most of the SOTA batch-based algorithms. Different from other algorithms, TEGBP adopts an extra pre-processing filter for raw events. SSL: semi-supervised learning methods, USL: unsupervised learning methods, SL: supervised method and MB: model-based method. B: Batch-based algorithm, E: Event-by-event algorithm.\par}

\end{table*}

\subsection{Real-time Implementation}
\label{sec:real_time_implementation}

Event-by-event, real-time operation is achieved by enforcing constancy of the algorithm complexity with respect to event-rate: we ensure that triplet matching and median calculations are not triggered by events, instead they are performed only as computational resources are available. 
\begin{itemize}
    \item The Event-Driven pipeline consists of only updating the SAE and then sampling the flow state to assign an optical flow value to each event.
    \item The Process-Driven pipeline continually iterates over the SAE, updating buffers and the flow state as required, described in Section~\ref{two-step op strategy}. As the SAE size does not depend on the event rate, this part of the processing is independent on the event rate and ensures that the proposed method scales better with the event-camera resolution, scene clutter and camera motion.
\end{itemize}
In practice these two pipelines, shown in Fig.~\ref{pipeline_fig}, are decoupled and can run simultaneously on a threaded CPU, as proposed in~\cite{glover2021luvharris}. The real-time event throughput is increased due to the lower processing required per-event.

\begin{figure*}[t]
\centering
    \hspace*{-0.2cm}  
     \raisebox{0.2cm}{\rotatebox{90}{\scriptsize{\centering\scalebox{1}{\textbf{outdoor\underline{~}day1}}}}}
    \begin{subfigure}[t]{.18\linewidth}
        \includegraphics[height=2.5cm]{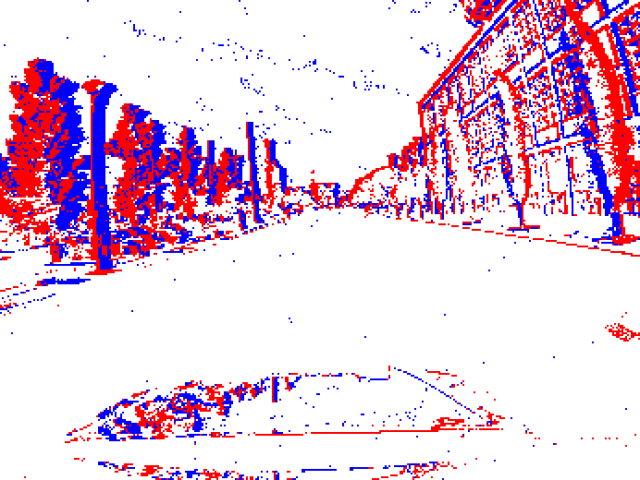}
    \end{subfigure}
    \hspace*{0.0cm}   
    \begin{subfigure}[t]{.18\linewidth}
        \includegraphics[height=2.5cm]{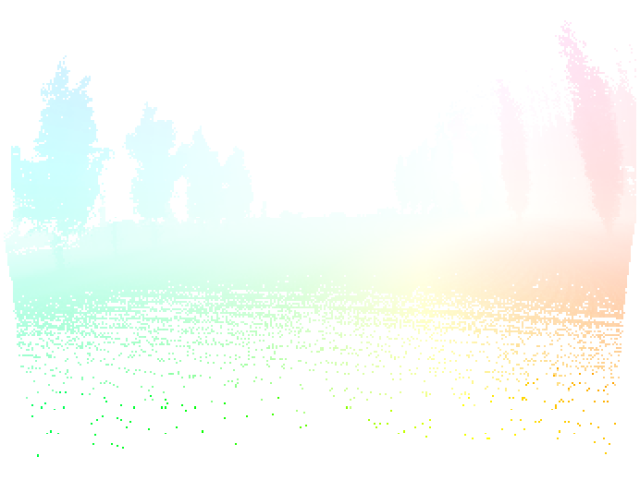}
    \end{subfigure}
    \hspace*{0.0cm}   
    \begin{subfigure}[t]{.18\linewidth}
        \includegraphics[height=2.5cm]{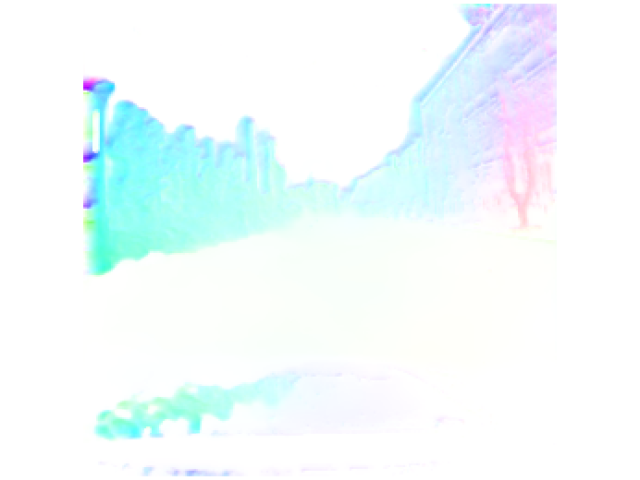}
    \end{subfigure}
    \hspace*{0.0cm}   
    \begin{subfigure}[t]{.18\linewidth}
        \includegraphics[height=2.5cm]{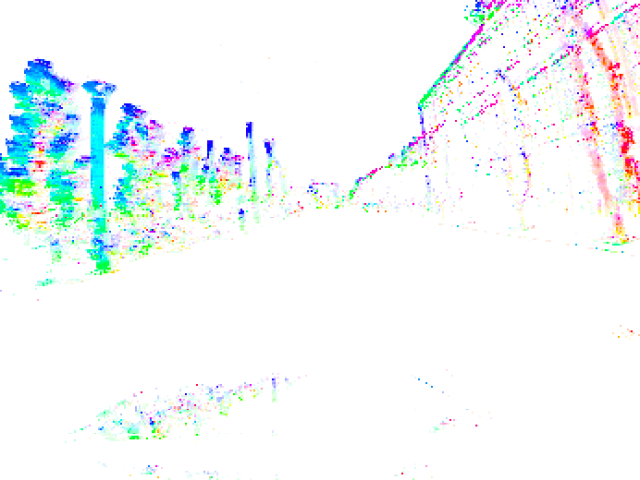}
    \end{subfigure}
    \hspace*{0.0cm}   
    \begin{subfigure}[t]{.18\linewidth}
        \includegraphics[height=2.5cm]{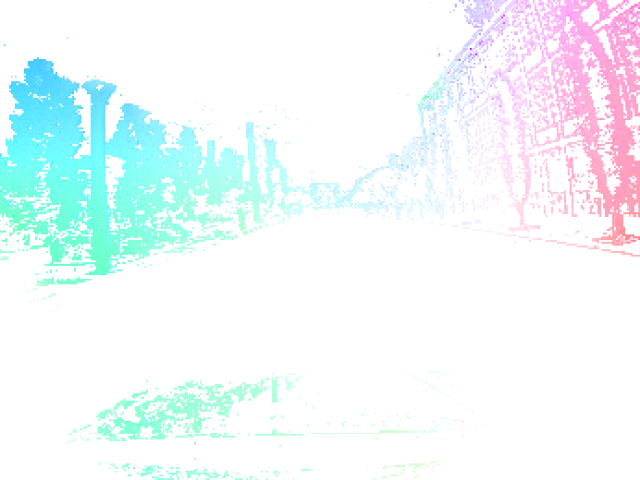}
    \end{subfigure}
    \\
    \hspace*{-0.2cm}  
     \raisebox{0.2cm}{\rotatebox{90}{\scriptsize{\centering\scalebox{1}{\textbf{indoor\underline{~}flying1}}}}}
    \begin{subfigure}[t]{.18\linewidth}
        \includegraphics[height=2.5cm]{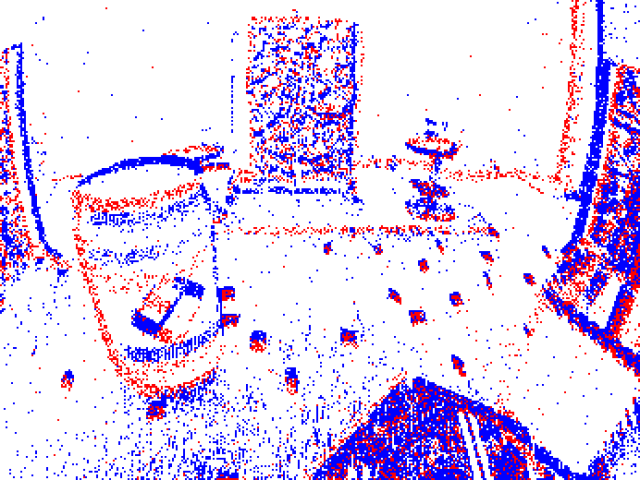}
    \end{subfigure}
    \hspace*{0.0cm}   
    \begin{subfigure}[t]{.18\linewidth}
        \includegraphics[height=2.5cm]{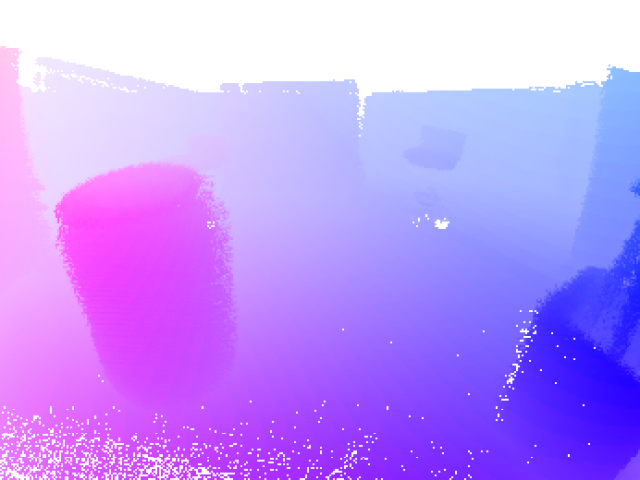}
    \end{subfigure}
    \hspace*{0.0cm}   
    \begin{subfigure}[t]{.18\linewidth}
        \includegraphics[height=2.5cm]{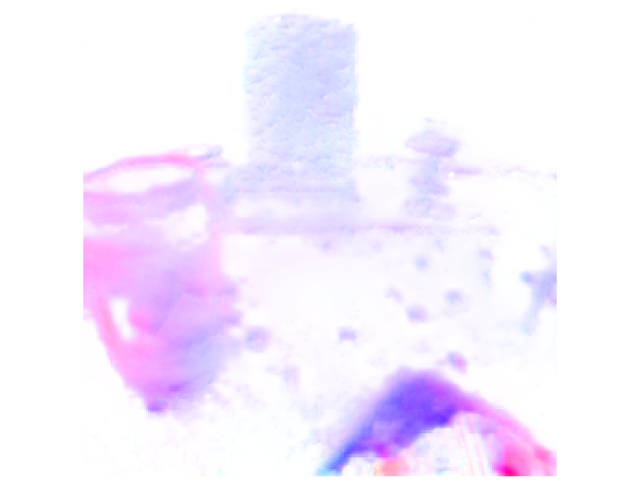}
    \end{subfigure}
    \hspace*{0.0cm}   
    \begin{subfigure}[t]{.18\linewidth}
        \includegraphics[height=2.5cm]{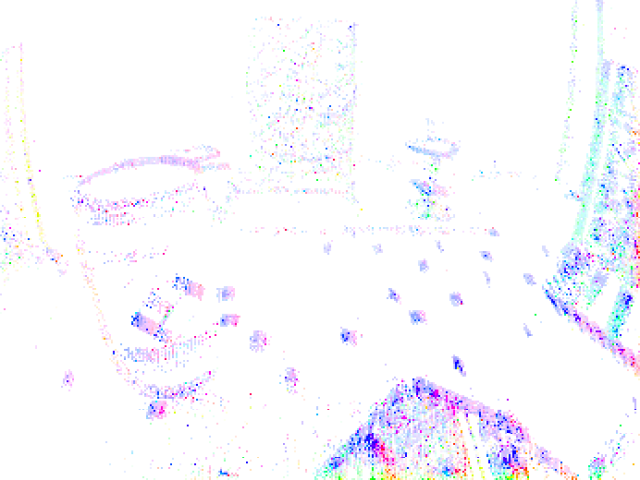}
    \end{subfigure}
    \hspace*{0.0cm}   
    \begin{subfigure}[t]{.18\linewidth}
        \includegraphics[height=2.5cm]{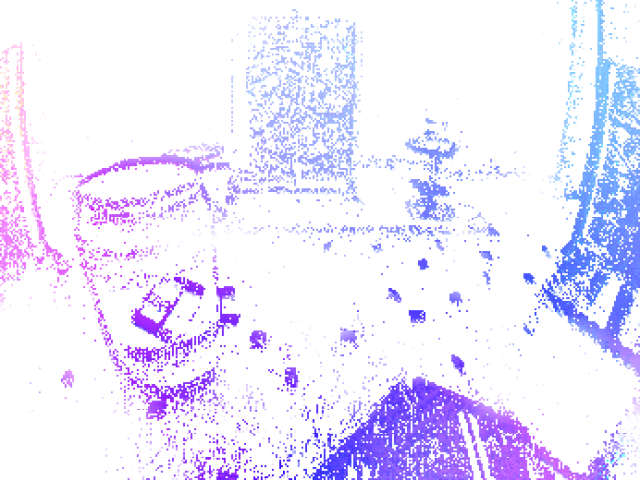}
    \end{subfigure}
    \\
    \hspace*{-0.2cm}  
     \raisebox{0.2cm}{\rotatebox{90}{\scriptsize{\centering\scalebox{1}{\textbf{indoor\underline{~}flying2}}}}}
    \begin{subfigure}[t]{.18\linewidth}
        \includegraphics[height=2.5cm]{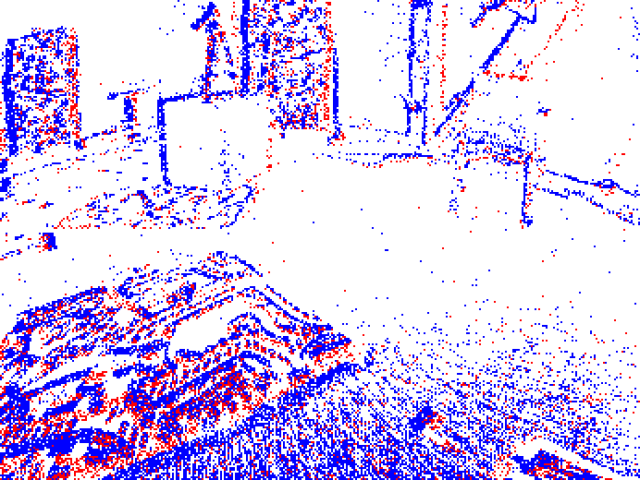}
    \end{subfigure}
    \hspace*{0.0cm}   
    \begin{subfigure}[t]{.18\linewidth}
        \includegraphics[height=2.5cm]{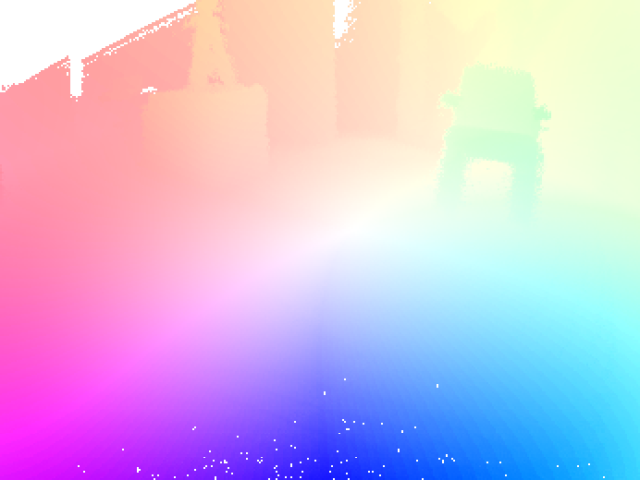}
    \end{subfigure}
    \hspace*{0.0cm}   
    \begin{subfigure}[t]{.18\linewidth}
        \includegraphics[height=2.5cm]{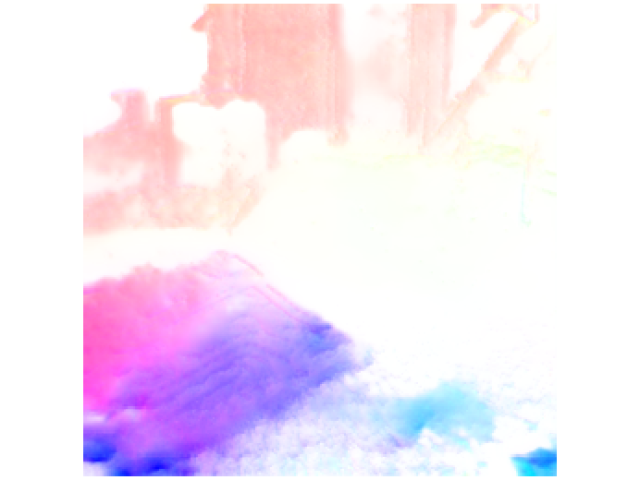}
    \end{subfigure}
    \hspace*{0.0cm}   
    \begin{subfigure}[t]{.18\linewidth}
        \includegraphics[height=2.5cm]{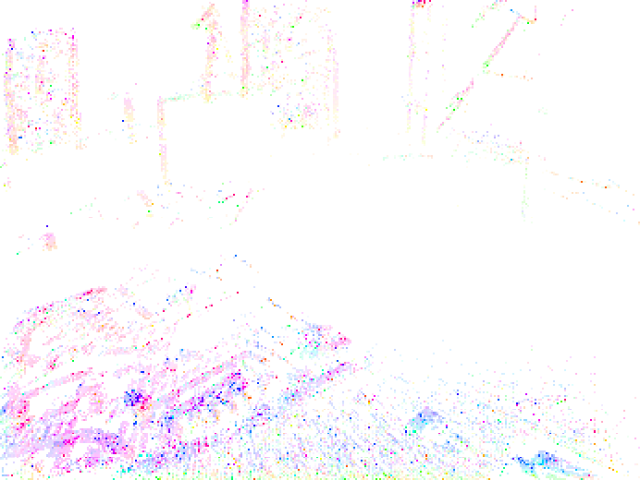}
    \end{subfigure}
    \hspace*{0.0cm}   
    \begin{subfigure}[t]{.18\linewidth}
        \includegraphics[height=2.5cm]{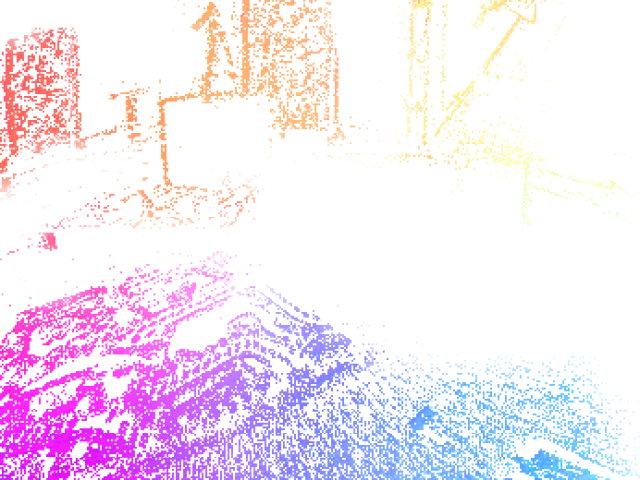}
    \end{subfigure}
    \\
    \hspace*{-0.2cm}  
     \raisebox{0.2cm}{\rotatebox{90}{\scriptsize{\centering\scalebox{1}{\textbf{indoor\underline{~}flying3}}}}}
    \begin{subfigure}[t]{.18\linewidth}
        \includegraphics[height=2.5cm]{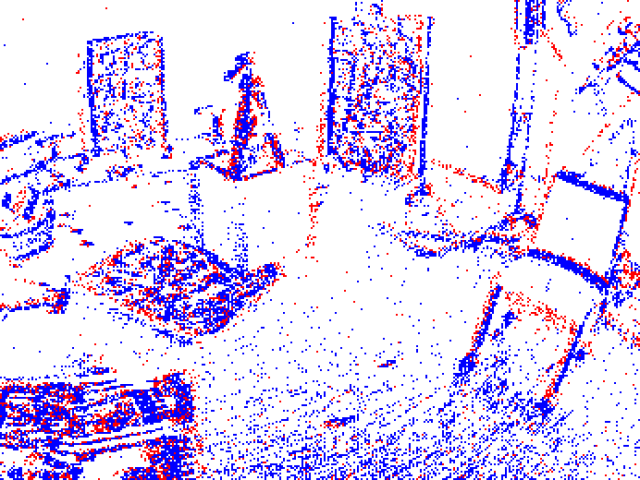}
        \caption{Events}
    \end{subfigure}
    \hspace*{0.0cm}   
    \begin{subfigure}[t]{.18\linewidth}
        \includegraphics[height=2.5cm]{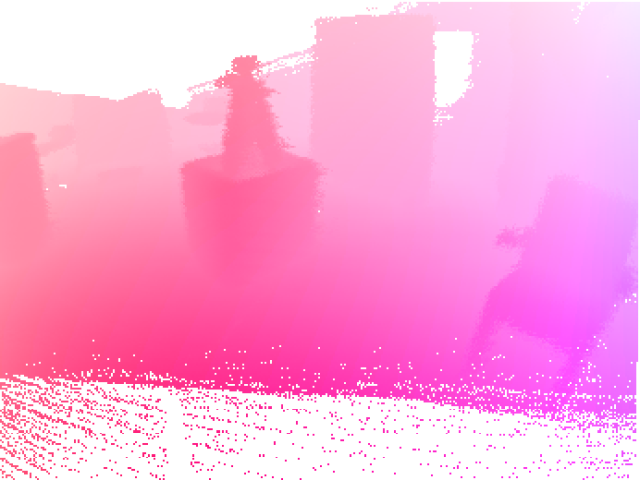}
        \caption{Ground truth}
    \end{subfigure}
    \hspace*{0.0cm}   
    \begin{subfigure}[t]{.18\linewidth}
        \includegraphics[height=2.5cm]{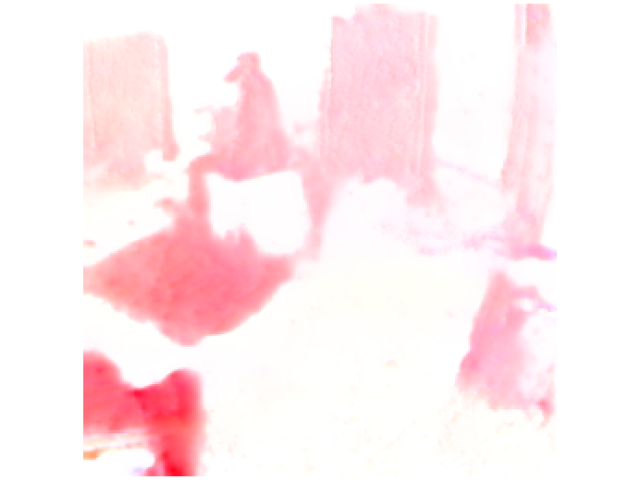}
        \caption{EV-FlowNet}
    \end{subfigure}
    \hspace*{0.0cm}   
    \begin{subfigure}[t]{.18\linewidth}
        \includegraphics[height=2.5cm]{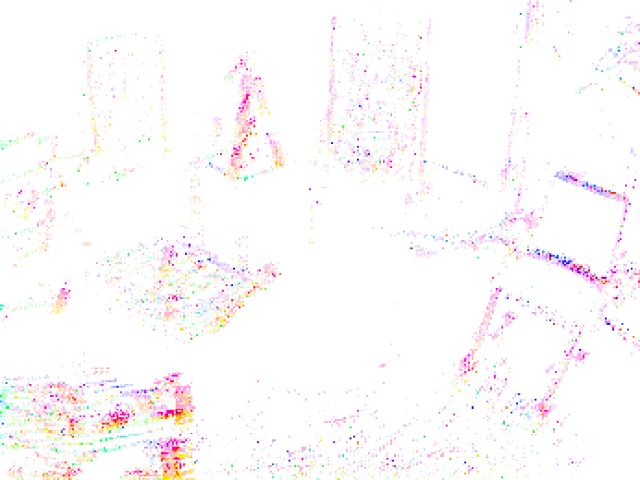}
        \caption{TM}
    \end{subfigure}
    \hspace*{0.0cm}   
    \begin{subfigure}[t]{.18\linewidth}
        \includegraphics[height=2.5cm]{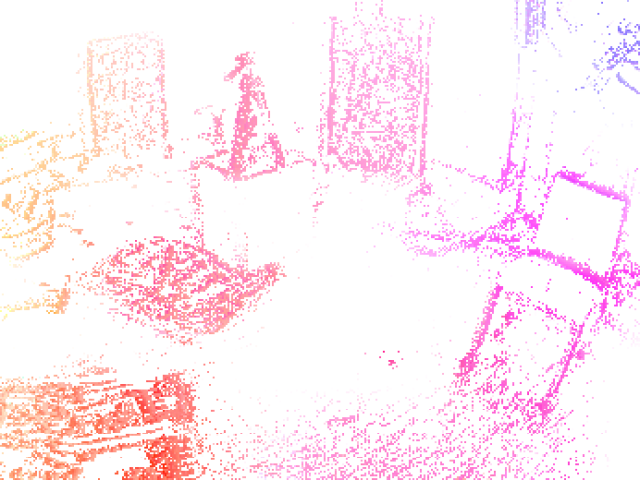}
        \caption{Ours}
    \end{subfigure}
\caption{Qualitative examples from MVSEC with a 4-frame interval. EV-FlowNet outputs are cropped at a resolution of $256\times256$, which are also used for quantitative evaluation. In contrast, both Triplet matching and Ours preserve the original camera resolution.}
\label{fig:MVSEC}
\end{figure*}

\section{Experiments}\label{experiment}
We report accuracy metrics for offline and real-time implementations, compared with state-of-the-art algorithms on public datasets. We also compare the runtime of the real-time implementation against the runtime of state-of-the-art algorithms. In the experiments, following~\cite{10008035} we set spatial-temporal neighborhood size $d_s = \sqrt{2}$, $d_t = 100~ms$ and $\xi = 3~ms$. The event triplet buffer size $N$ is set as 10.

\subsection{Datasets}
\label{sec:Datasets}
To validate the effectiveness of the proposed method, we evaluate it quantitatively and qualitatively on four public real-world driving, legged robot walking, and drone flying datasets, MVSEC~\cite{zhu2018multivehicle}, DSEC~\cite{Gehrig21ral}, ECD~\cite{mueggler2017event} and M3ED~\cite{Chaney_2023_CVPR}. In addition, to evaluate optical flow outside of the domain of autonomous navigation, comparisons are also made on a novel synthetic object motion dataset.

The MVSEC dataset includes outdoor car driving for both day and night, as well as an indoor drone flying scenario. It was collected using an event camera with 260$\times$346 resolution. Ground-truth flow was calculated from lidar data. Similar to MVSEC, DSEC is also a driving dataset including day and night driving sequences with lidar ground truth, using a camera resolution of 480$\times$640. The higher resolution of DSEC results in a much higher event-rate compared to MVSEC. Additionally, the range of car velocities, and hence pixel displacements, is also larger and more challenging. Since DSEC is for dense optical flow estimation and ground truth of test sequence is not provided, we use a subset of training sequences with ground truth available for experimental comparison of DSEC. The ECD dataset was collected with dynamic and active-pixel vision sensor~(DAVIS) with a spatial resolution of 180$\times$240 pixels. It was designed for high-speed robotics, which could help to validate the effectiveness of our method with higher speed of pixel motions. 
The M3ED dataset includes car driving, legged robot walking and drone flying sequences. It was collected using a higher-resolution camera~(720$\times$1280), allowing for verifying the generalization of our method to higher-resolution event data. Neither ECD nor M3ED datasets provide ground-truth optical flow, therefore, accuracy is evaluated qualitatively, but contribute to assessing the robustness of real-time operation of the proposed algorithm for increasing event-rates.

The object motion dataset is a synthetic dataset generated using the unreal simulation engine to produce frames at high rate (500Hz) that are converted into events by the ESIM event camera simulator~\cite{rebecq2018esim}. The brightness changes are measured in the \textit{log} formula, the tolerance is set as 0.3 for event triggering, and the refractory period is set as 0.001~s. We choose 4 objects from YCB object set~\cite{calli2015benchmarking} with notable shape and texture differences between them. Each data sequence consists of a single object moving randomly in 6-DoF with velocity variation. Ground truth is directly available from the simulator. 

\subsection{Optical Flow Format}
\label{sec: evaluation setting}
Since the ground-truth optical flow of MVSEC, DSEC and object motion datasets are provided as pixel displacement instead of pixel velocity, and compared batch-based algorithms estimate optical flow as pixel displacement directly. Therefore, to run experiments and make comparisons, converting from pixel velocity to pixel displacement~(velocity times $\Delta{t}$) is required for event-by-event optical flow algorithms. Such a strategy is somewhat of a dis-service for event-by-event evaluation, as it reduces the temporal resolution of the algorithm to that of batch size rather than the event-rate.

\subsection{Accuracy (offline)}
\label{sec:accuracy_offline}
Accuracy is measured using an offline implementation of the algorithm~(without using the proposed real-time implementation) to isolate the optical flow extraction method proposed from real-time considerations and also to maintain a consistent comparison to state-of-the-art. In the following, we refer to this as ``Ours". The metric used for evaluation is the same as reported in~\cite{Zhu-RSS-18}. Average Endpoint Error~(AEE), Standard deviation of endpoint errors~(Std), the percentage of outliers pixels with endpoint error above \textit{n} pixels (\%Out1, \%Out3 and \%Out5) and Mean Angular Error~(MAE) are reported. Also, similarly to \cite{Zhu-RSS-18}, metrics are measured only when the pixel has both estimated optical flow and ground-truth flow. For a fair comparison, identical event window sizes as in state-of-the-art are used, 1-frame interval and 4-frame interval for MVSEC, 100~ms for DSEC, 47~ms for ECD, 40~ms for M3ED and 10~ms for the object motion dataset, which are designed for batch-based algorithms. The exact duration of 1-frame interval of MVSEC dataset is determined by the actual time gap between two consecutive ground-truth optical flow frames. It varies among different sequences, ranging within $\sim$20/30 ms.

All compared methods are divided into groups \colorbox{best}{\textbf{event-by-event~(E)}} and \colorbox{second}{\textbf{batch-based~(B)}}. The best result within each group is highlighted in the quantitative evaluations.

\subsubsection{MVSEC}
\label{sec:Test_MVSEC}

Fig.~\ref{fig:MVSEC} shows qualitative results for different snapshots of raw events, Ground truth, EV-FlowNet~\cite{Zhu-RSS-18}, Triplet matching~(TM)~\cite{10008035} and the proposed algorithms. Our result is very similar to EV-FlowNet, but much better than TM. 

Table~\ref{table:MVSEC} shows quantitative results. Our algorithm achieves the best accuracy compared to event-by-event methods for 1-frame interval event window for both AEE and \%Out3 metrics. Nagata\cite{nagata2021optical} achieves slightly better performance on indoor\underline{~}flying2 for AEE, however our algorithm does not produce a significantly larger error. The 4-frame interval result has only been previously reported for the Triplet matching (TM) algorithm~\cite{10008035}, and in a direct comparison our algorithm achieves significantly lower error. The larger interval size is more challenging as the pixel displacement is almost 4 times larger.

When compared to batch-based methods, our method obtains comparable results in terms of AEE and \%Out3 for the 1-frame interval. The gap widens for the 4-frame interval test, in which case the batch-based algorithms receive more data from which to infer from (but also experience a higher latency). On the contrary, event-by-event algorithms do not improve accuracy for increasing the batch-size.

\begin{table*}[t]
    \caption{\textsc{Quantitative Evaluation on DSEC Dataset.}}
    \renewcommand\tabcolsep{2.3pt}
	\centering
    \scriptsize

    \renewcommand{\arraystretch}{1.1} 
    \begin{tabular}{c c c c c c c c c c c c c c c c c} 
    \cline{1 - 3}
    \toprule[1.1pt]
  
    \multirow{1}{*} &Methods &\multicolumn{3}{c}{thun\underline{~}00\underline{~}a} &\multicolumn{3}{c}{zurich\underline{~}city\underline{~}01\underline{~}a} &\multicolumn{3}{c}{zurich\underline{~}city\underline{~}02\underline{~}a} &\multicolumn{3}{c}\ {zurich\underline{~}city\underline{~}08\underline{~}a}\quad 
    &\multicolumn{3}{c}{zurich\underline{~}city\underline{~}11\underline{~}a}\\
    Type & 
    &AEE(Std)&\%Out3&MAE\ \qquad 
    &AEE(Std)&\%Out3&MAE\qquad 
    &AEE(Std)&\%Out3&MAE\qquad  
    &AEE(Std)&\%Out3 &MAE 
    &AEE(Std)&\%Out3 &MAE\\
    \hline

    B &\multicolumn{1}{c|}{EV-FlowNet\cite{Zhu-RSS-18}}
    & 5.60(8.29) 
    &34.34
    &17.80
    &6.20(8.72)  
    &46.02 
    &23.24
    &15.51(19.56)  
    &83.32&39.12
    &6.42(8.56)
    &48.58 
    &\cellcolor{second}\textbf{16.10}
    &3.21(4.71)
    &25.87
    &13.59
    \\  

    B &\multicolumn{1}{c|}{Brebion et al\cite{9662996}}& 5.99(6.40) &  44.68  &12.25
    &5.20(5.75)  
    &49.47 
    &10.06
    &14.75(6.13)  
    &84.72
    &34.28
    &6.29(6.58)
    &54.46
    &-
    &3.52(3.47)
    &34.47
    &8.91
    \\  

    B &\multicolumn{1}{c|}{MultiCM~(w/o time aware)\cite{shiba2022secrets}}&\cellcolor{second}{\textbf{2.39(3.39)}}  
    &\cellcolor{second}{\textbf{18.14}}  
    &\cellcolor{second}{\textbf{9.37}}   
    &\cellcolor{second}{\textbf{3.73(6.43)}} 
    &\cellcolor{second}{\textbf{25.76}} 
    &\cellcolor{second}{\textbf{11.85}}
    &\cellcolor{second}{\textbf{5.82(5.46)}} 
    &\cellcolor{second}{\textbf{62.62}}
    &\cellcolor{second}{\textbf{25.79}} 
    &\cellcolor{second}{\textbf{3.09(3.45)}}
    &\cellcolor{second}{\textbf{32.34}}
    &16.43
    &\cellcolor{second}{\textbf{1.96(2.52)}}
    &\cellcolor{second}{\textbf{14.62}}
    &\cellcolor{second}{\textbf{9.29}}
    \\  
    
    \hline

    E&\multicolumn{1}{c|}{Akolkar et al~(ARMS)\cite{9144436}} & 5.31(-)  & 60.0  &-&\  6.32(-) &23.8  &-&\ 8.98(-)  &78.7  &- &\ 6.22(-)  &64.4 &- &\ 4.57(-)  &51.4
    &-
    \\
    
    E&\multicolumn{1}{c|}{TEGBP\cite{nagata2023tangentially}} & 4.26(-)  
    & 45.5  
    &-
    &5.61(-) 
    &\cellcolor{best}\textbf{23.2} 
    &-&8.70(-)  
    &\cellcolor{best}\textbf{72.6} 
    &-
    & 5.08(-) 
    &49.5 
    &-
    &3.27(-) 
    &32.2
    &-
    \\

    E&\multicolumn{1}{c|}{Ours} 
    &\cellcolor{best}{\textbf{3.36(3.17)}} 
    &\cellcolor{best}{\textbf{38.56}}  
    &\cellcolor{best}{\textbf{10.47}}
    &5.12(5.66)  
    &43.57 
    &12.16
    &8.78(5.31)  
    &74.24 
    &\cellcolor{best}{\textbf{14.04}}
    &3.88(4.08)
    &42.50
    &9.56
    &2.54(3.06)
    &24.22
    &8.60

    \\
    E&\multicolumn{1}{c|}{Ours~(real-time)} 
    &3.56(3.34)  
    &39.32 
    &13.06 
    &\cellcolor{best}{\textbf{4.43(5.35)}} 
    &41.67  
    &\cellcolor{best}{\textbf{11.97}}
    &\cellcolor{best}{\textbf{8.35(5.17)}} 
    &79.65
    &16.23
    &\cellcolor{best}{\textbf{3.76(3.87)}}
    &\cellcolor{best}{\textbf{41.00}}
    &\cellcolor{best}{\textbf{8.37}}
    &\cellcolor{best}{\textbf{2.54(2.49)}} 
    &\cellcolor{best}{\textbf{23.75}}
    &\cellcolor{best}{\textbf{8.20}}\\

    \bottomrule[1.1pt]

    \end{tabular}
    \label{table:DSEC}
    
    {\vspace{0.2cm}\justifying \noindent \footnotesize TEGBP and the testing version of Akolkar's algorithm adopt an extra pre-processing filter for raw events. Result for Akolkar comes from~\cite{nagata2023tangentially}. B: Batch-based algorithm, E: Event-by-event algorithm. \par}

\end{table*}

\begin{figure*}[h!]
\centering
    \hspace*{-0.2cm} 
    \raisebox{0.5cm}{\rotatebox{90}{\scriptsize{\centering\scalebox{1}{\textbf{thun\_00\_a}}}}}
    \begin{subfigure}[t]{.18\linewidth}
        \includegraphics[height=2.5cm]{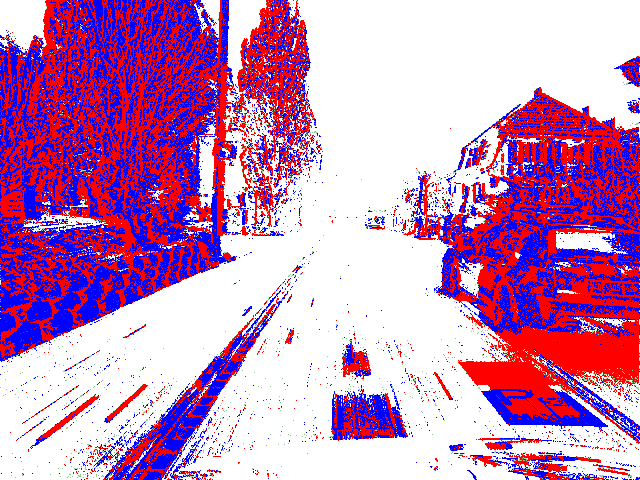}
    \end{subfigure}
    \hspace*{0.0cm}   
    \begin{subfigure}[t]{.18\linewidth}
        \includegraphics[height=2.5cm]{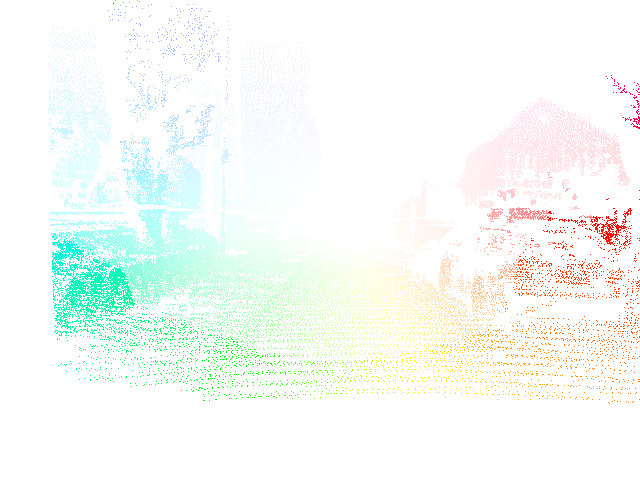}
    \end{subfigure}
    \hspace*{0.0cm}   
    \begin{subfigure}[t]{.18\linewidth}
        \includegraphics[height=2.5cm]{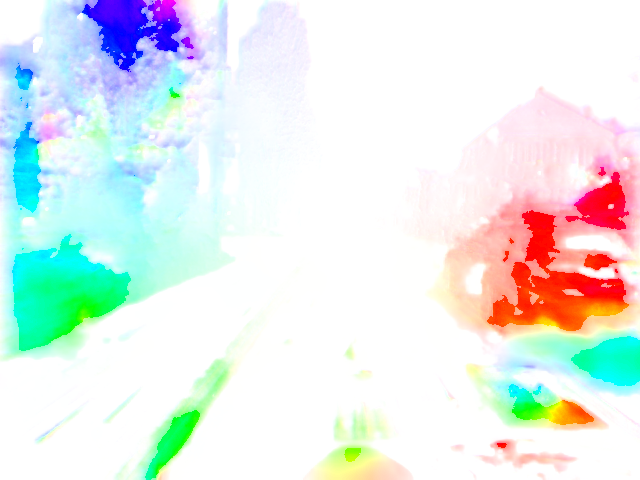}
    \end{subfigure}
    \hspace*{0.0cm}   
    \begin{subfigure}[t]{.18\linewidth}
        \includegraphics[height=2.5cm]{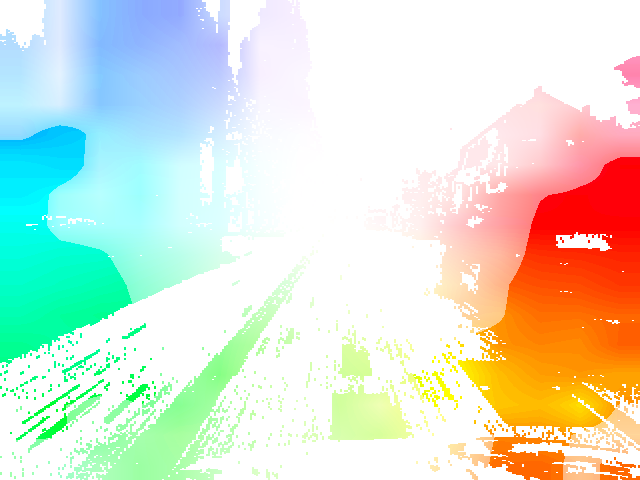}
    \end{subfigure}
    \hspace*{0.0cm}   
    \begin{subfigure}[t]{.18\linewidth}
        \includegraphics[height=2.5cm]{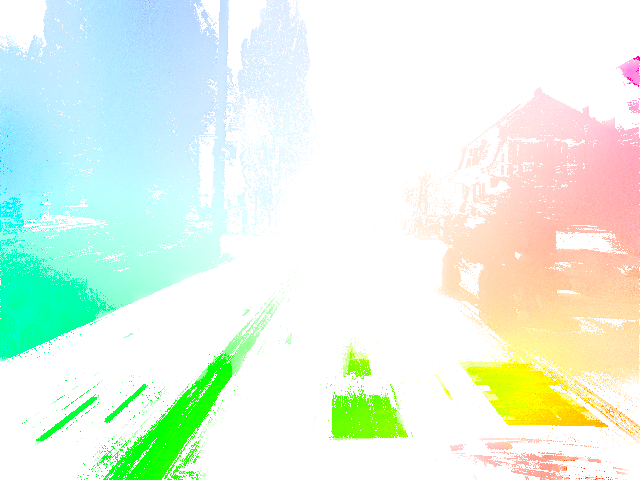}
    \end{subfigure}

    \hspace*{-0.2cm}  
     \raisebox{0.5cm}{\rotatebox{90}{\scriptsize{\centering\scalebox{1}{\textbf{zurich\_01\_a}}}}}
    \begin{subfigure}[t]{.18\linewidth}
        \includegraphics[height=2.5cm]{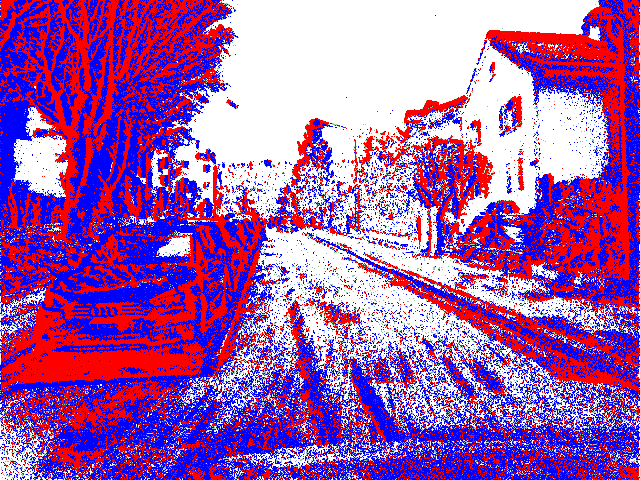}
    \end{subfigure}
    \hspace*{0.0cm}   
    \begin{subfigure}[t]{.18\linewidth}
        \includegraphics[height=2.5cm]{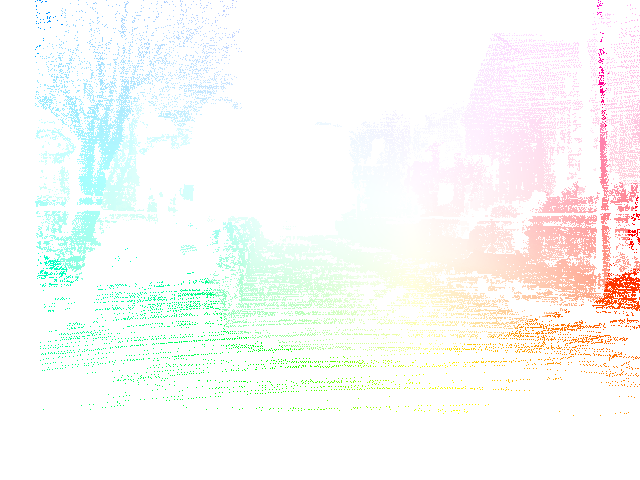}
    \end{subfigure}
    \hspace*{0.0cm}   
    \begin{subfigure}[t]{.18\linewidth}
        \includegraphics[height=2.5cm]{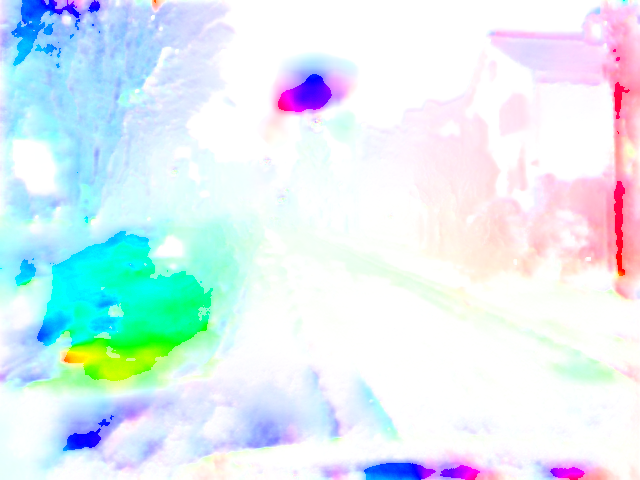}
    \end{subfigure}
    \hspace*{0.0cm}   
    \begin{subfigure}[t]{.18\linewidth}
        \includegraphics[height=2.5cm]{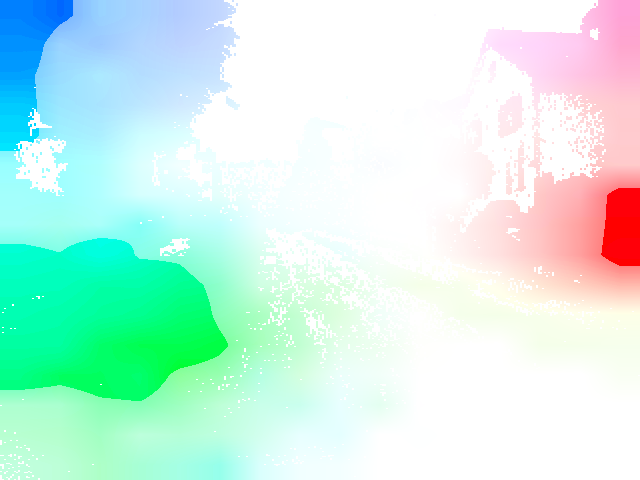}
    \end{subfigure}
    \hspace*{0.0cm}   
    \begin{subfigure}[t]{.18\linewidth}
        \includegraphics[height=2.5cm]{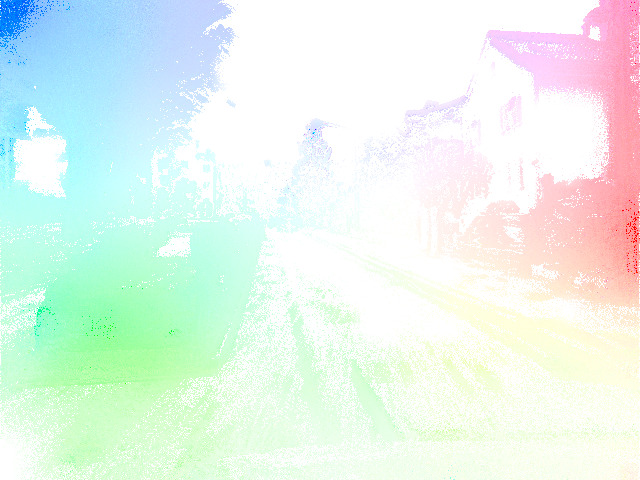}
    \end{subfigure}


    \hspace*{-0.2cm}  
     \raisebox{0.5cm}{\rotatebox{90}{\scriptsize{\centering\scalebox{1}{\textbf{zurich\_02\_a}}}}}
    \begin{subfigure}[t]{.18\linewidth}
        \includegraphics[height=2.5cm]{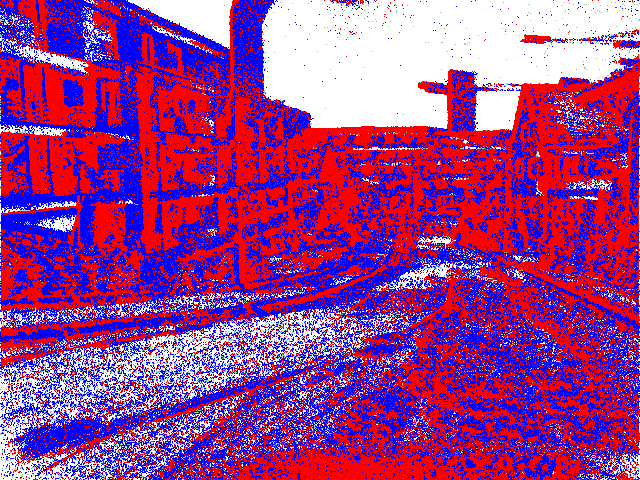}
    \end{subfigure}
    \hspace*{0.0cm}   
    \begin{subfigure}[t]{.18\linewidth}
        \includegraphics[height=2.5cm]{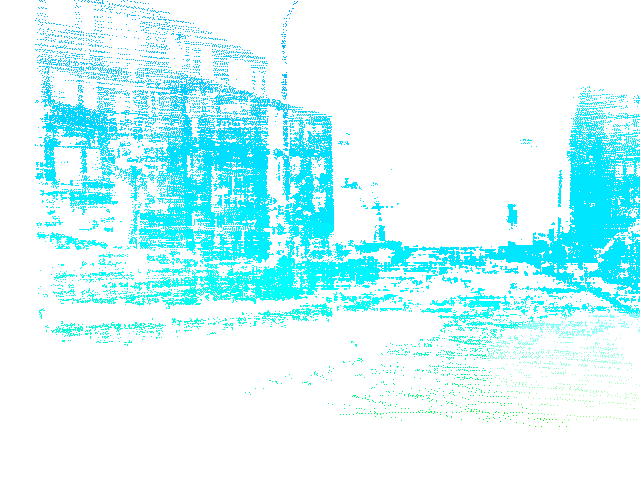}
    \end{subfigure}
    \hspace*{0.0cm}   
    \begin{subfigure}[t]{.18\linewidth}
        \includegraphics[height=2.5cm]{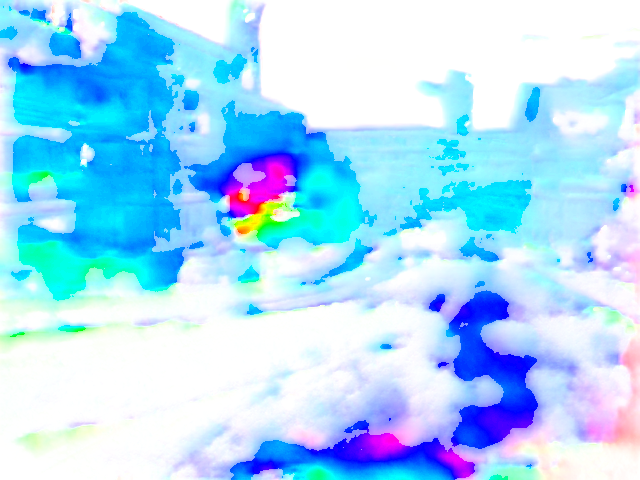}
    \end{subfigure}
    \hspace*{0.0cm}   
    \begin{subfigure}[t]{.18\linewidth}
        \includegraphics[height=2.5cm]{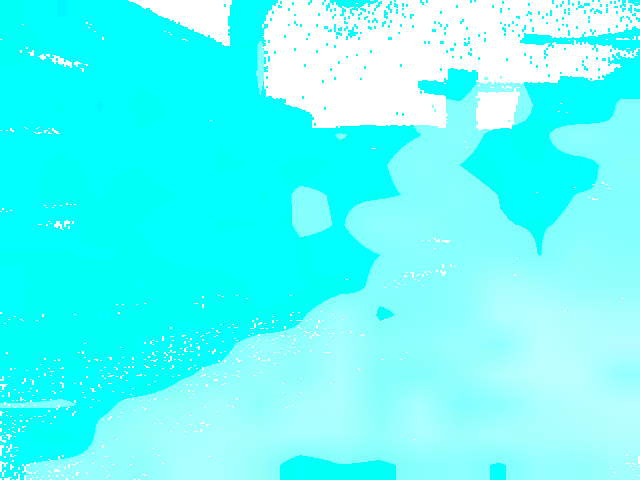}
    \end{subfigure}
    \hspace*{0.0cm}   
    \begin{subfigure}[t]{.18\linewidth}
        \includegraphics[height=2.5cm]{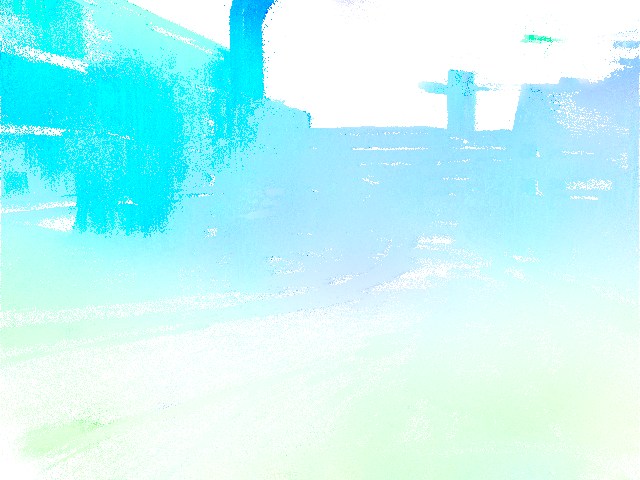}
    \end{subfigure}

    \hspace*{-0.2cm}  
     \raisebox{0.5cm}{\rotatebox{90}{\scriptsize{\centering\scalebox{1}{\textbf{zurich\_08\_a}}}}}
    \begin{subfigure}[t]{.18\linewidth}
        \includegraphics[height=2.5cm]{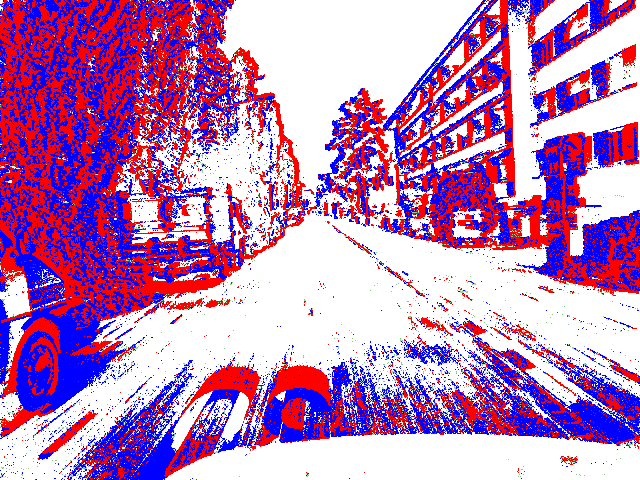}
    \end{subfigure}
    \hspace*{0.0cm}   
    \begin{subfigure}[t]{.18\linewidth}
        \includegraphics[height=2.5cm]{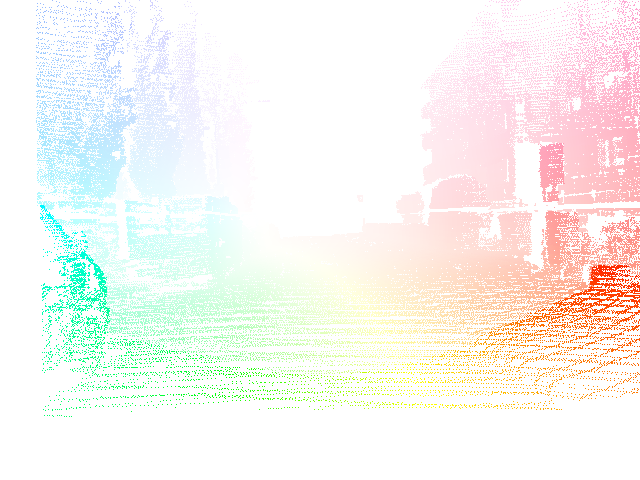}
    \end{subfigure}
    \hspace*{0.0cm}   
    \begin{subfigure}[t]{.18\linewidth}
        \includegraphics[height=2.5cm]{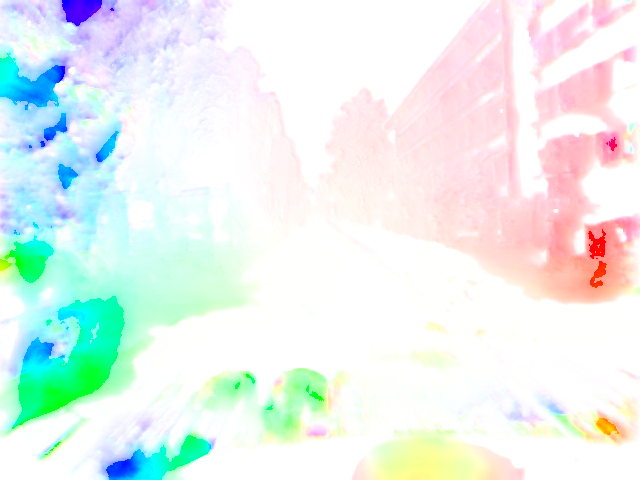}
    \end{subfigure}
    \hspace*{0.0cm}   
    \begin{subfigure}[t]{.18\linewidth}
        \includegraphics[height=2.5cm]{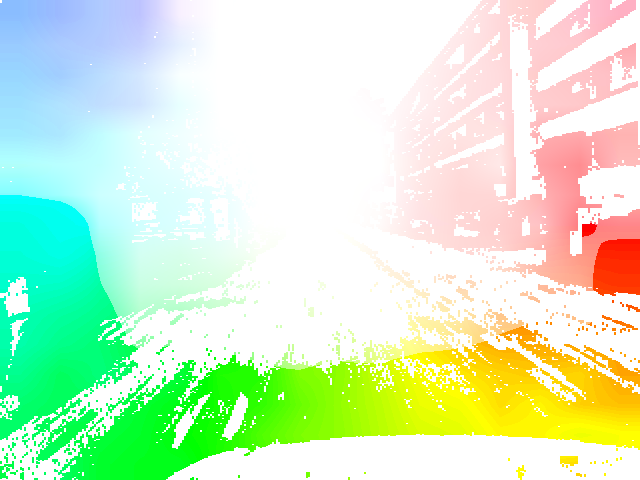}
    \end{subfigure}
    \hspace*{0.0cm}   
    \begin{subfigure}[t]{.18\linewidth}
        \includegraphics[height=2.5cm]{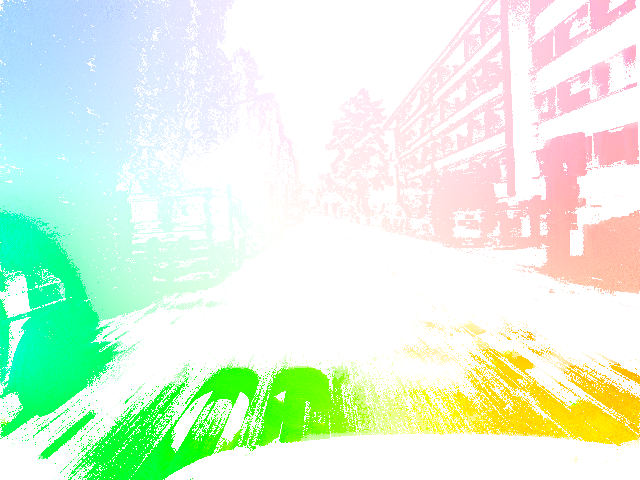}
    \end{subfigure}

    \hspace*{-0.2cm}  
     \raisebox{0.25cm}{\rotatebox{90}{\scriptsize{\centering\scalebox{1}{\textbf{zurich\_city\_11\_a}}}}}
    \begin{subfigure}[t]{.18\linewidth}
        \includegraphics[height=2.5cm]{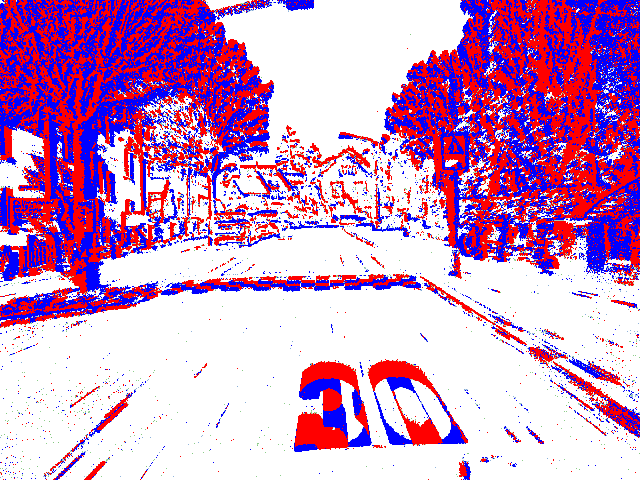}
        \caption{Events}
    \end{subfigure}
    \hspace*{0.0cm}   
    \begin{subfigure}[t]{.18\linewidth}
        \includegraphics[height=2.5cm]{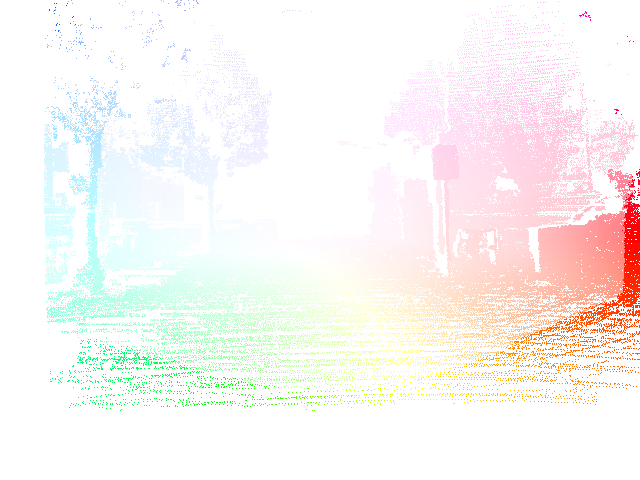}
        \caption{Ground truth}
    \end{subfigure}
    \hspace*{0.0cm}   
    \begin{subfigure}[t]{.18\linewidth}
        \includegraphics[height=2.5cm]{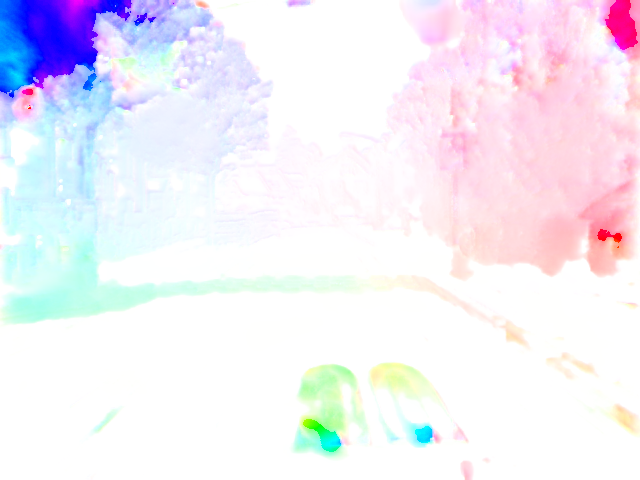}
        \caption{EV-FlowNet}
    \end{subfigure}
    \hspace*{0.0cm}   
    \begin{subfigure}[t]{.18\linewidth}
        \includegraphics[height=2.5cm]{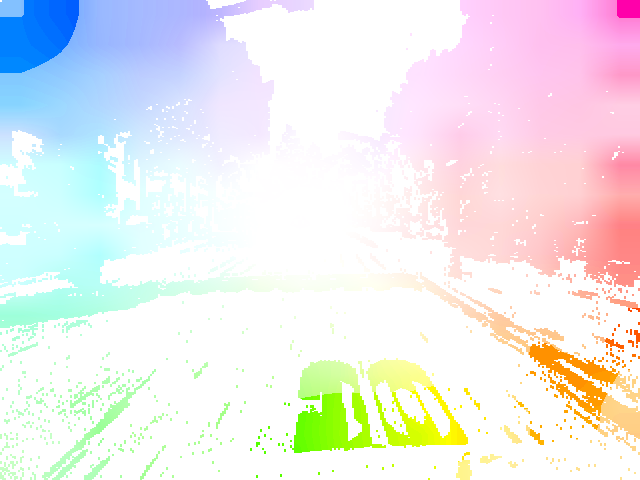}
        \caption{MultiCM}
    \end{subfigure}
    \hspace*{0.0cm}   
    \begin{subfigure}[t]{.18\linewidth}
        \includegraphics[height=2.5cm]{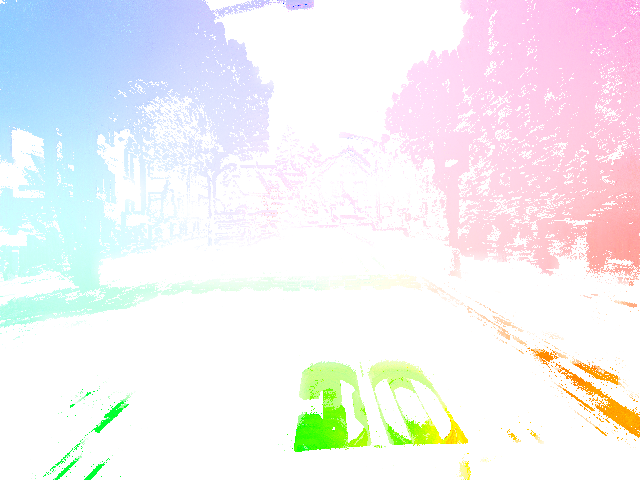}
        \caption{Ours}
    \end{subfigure}

\caption{Qualitative examples of DSEC. Results of EV-FlowNet, MultiCM and Ours are visualized. }
\label{fig:DSEC}
\end{figure*}

\begin{table*}[t]
    \caption{\textsc{Evaluation on Object Motion Sequences.}}
    \renewcommand\tabcolsep{2.3pt}
	\centering
    \begin{tabularx}{0.97\textwidth}{Y Y Y Y Y Y Y Y Y Y Y Y}
    \cline{1 - 3}
    \toprule[1.0pt]
  
    \multirow{1}{*} &Methods &\multicolumn{5}{c}{Mustard bottle} &\multicolumn{5}{c}{Cracker box}\\
    Type&&AEE(Std)&\%Out1&\%Out3&\%Out5&MAE &AEE(Std)&\%Out1&\%Out3&\%Out5
    &MAE \\
    \hline
    \multirow{4}*{B} 
    &\multicolumn{1}{c|}{EV-FlowNet\cite{Zhu-RSS-18}}
    &3.17(1.93) 
    &87.84   
    & 43.92 
    &17.40 
    &22.27
    &3.63(2.16) 
    &89.71 
    &48.40 
    &23.40 
    &28.34
    \\  
    &\multicolumn{1}{c|}{E-RAFT\cite{Gehrig3dv2021}} 
    &2.84(1.76) 
    &86.74  
    &37.33 
    &11.13
    &25.63
    &\cellcolor{second}{\textbf{2.25(1.57)}} 
    &\cellcolor{second}{\textbf{74.76}}
    &\cellcolor{second}{\textbf{23.65}}
    &\cellcolor{second}{\textbf{7.73}} 
    &\cellcolor{second}{\textbf{18.75}}
    \\

    &\multicolumn{1}{c|}{Brebion et al\cite{9662996}} 
    &\cellcolor{second}\textbf{2.20(1.66)} 
    &\cellcolor{second}\textbf{68.43} 
    &\cellcolor{second}\textbf{26.16} 
    &\cellcolor{second}\textbf{8.57}
    &\cellcolor{second}\textbf{11.08}
    &3.25(2.12)
    &{81.77} 
    &{40.04} 
    &{19.57} 
    &21.47
    \\
    
    &\multicolumn{1}{c|}{MultiCM~(w/o time aware)\cite{shiba2022secrets}} 
    &2.60(1.47) 
    &80.64
    &34.82
    &10.10
    &23.16 
    &5.10(2.29)
    &92.60 
    &64.15
    &41.21
    &33.52\\    
    \hline
    
    \multirow{3}*{E}
    &\multicolumn{1}{c|}{Triplet matching\cite{10008035}}
    & 8.77(8.45) 
    & 98.17 
    & 85.17 
    &65.55 
    &38.97 
    &11.04(8.48) 
    &98.66 
    &89.06 &74.65 &41.55\\
    
    &\multicolumn{1}{c|}{Ours} 
    &\cellcolor{best}{\textbf{2.82(1.49)}} 
    &\cellcolor{best}{\textbf{88.21}}
    &\cellcolor{best}{\textbf{38.38}}
    &\cellcolor{best}{\textbf{10.65}}
    &\cellcolor{best}{\textbf{20.27}}
    &\cellcolor{best}{\textbf{3.00(1.71)}}
    &\cellcolor{best}{\textbf{84.47}}
    &\cellcolor{best}{\textbf{39.57}}
    &\cellcolor{best}{\textbf{16.74}} 
    &\cellcolor{best}{\textbf{17.75}}
    \\
    &\multicolumn{1}{c|}{Ours~(real-time)} &3.67(1.97) & 92.11 & 54.66  &22.28 
    &24.48 &3.77(2.18) &86.37 &49.66 &26.63 
    &19.60
    \\
    \hline
    \\
    \multirow{1}{*} &\textbf{ } &\multicolumn{5}{c}{Tomato soup can} &\multicolumn{5}{c}{Potted meat can}\\
    \hline
    
    \multirow{4}*{B}     
    &\multicolumn{1}{c|}{EV-FlowNet\cite{Zhu-RSS-18}}
    &2.52(1.34) 
    &86.77   
    &31.55 
    &6.24 
    &\textbf{15.94}
    &1.30(0.69) 
    &60.03 
    &3.19
    &0.14 
    &41.97
    \\  
    &\multicolumn{1}{c|}{E-RAFT\cite{Gehrig3dv2021}} 
    & 1.71(0.95) &71.74 &11.81 
    &\cellcolor{second}{\textbf{1.27}}
    &23.53
    &1.36{0.63} &63.46 &3.77 
    &0.12 
    &41.81
    \\

    &\multicolumn{1}{c|}{Brebion et al\cite{9662996}} 
    &1.97(1.01) 
    &75.62
    &19.70
    &2.48
    &\cellcolor{second}\textbf{15.05}
    &\cellcolor{second}\textbf{0.95(0.53)}
    &\cellcolor{second}\textbf{37.77} 
    &\cellcolor{second}\textbf{1.23} 
    &\cellcolor{second}\textbf{0.01} 
    &\cellcolor{second}\textbf{24.80}
    \\
    
    &\multicolumn{1}{c|}{MultiCM~(w/o time aware)\cite{shiba2022secrets}} 
    &\cellcolor{second}{\textbf{1.53(1.08)}}
    &\cellcolor{second}{\textbf{56.99}}
    &\cellcolor{second}{\textbf{11.15}}
    &2.81 
    &17.87
    &1.33(0.72)
    &53.81
    &6.84
    &0.97
    &36.74\\
        
    \hline
    \multirow{3}*{E}
    &\multicolumn{1}{c|}{Triplet matching\cite{10008035}}
    &8.83(8.44) 
    & 97.76 
    &82.38 
    &61.29 
    &38.35 
    &4.67(3.07)   
    &95.40 
    &66.96  
    &35.93 
    &45.43\\

    &\multicolumn{1}{c|}{Ours} 
    &\cellcolor{best}{\textbf{2.15(1.13)}}
    &\cellcolor{best}{\textbf{81.08}}
    &\cellcolor{best}{\textbf{23.34}}
    &\cellcolor{best}{\textbf{2.93}}
    &17.27
    &1.31(0.69) &59.89 &3.62 &0.07 
    &36.81
    \\
    &\multicolumn{1}{c|}{Ours~(real-time)} 
    &2.52(1.22) 
    &84.66 
    &33.71 
    &6.09 
    &\cellcolor{best}{\textbf{15.73}}
    &\cellcolor{best}{\textbf{1.07(0.60)}} 
    &\cellcolor{best}{\textbf{44.56}}
    &\cellcolor{best}{\textbf{2.26}}
    &\cellcolor{best}{\textbf{0.04}} 
    &\cellcolor{best}{\textbf{28.79}} 
    \\
    \bottomrule[1.1pt]
    \end{tabularx}
    
    \label{table:Object}

    {\vspace{0.2cm}\justifying \noindent \footnotesize Evaluation on Object motion sequences. The time interval for evaluation is 10ms. B:~Batch-based algorithm, E:~Event-by-event algorithm. \par}
    
\end{table*}

\begin{figure*}[t]
\centering
    \vspace{5mm}
    \hspace*{0.0cm}
     \raisebox{0.0cm}{\rotatebox{90}{\scriptsize{\centering\scalebox{1}{\textbf{Mustard bottle}}}}}
    \begin{subfigure}[t]{.15\linewidth}
        \includegraphics[height=1.5cm]{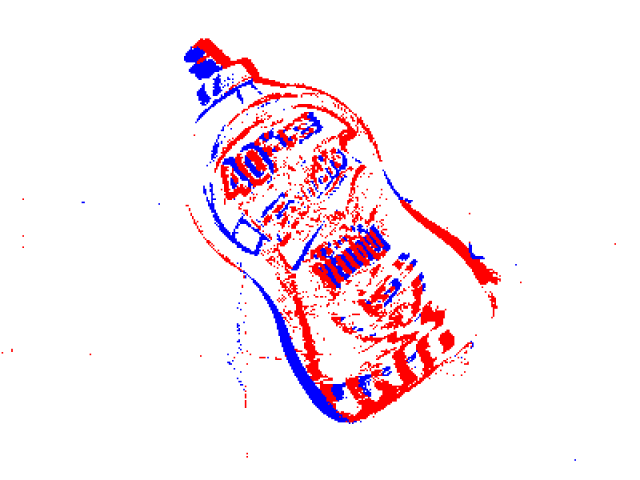}
    \end{subfigure}
    \hspace*{0.0cm}   
    \begin{subfigure}[t]{.15\linewidth}
        \includegraphics[height=1.5cm]{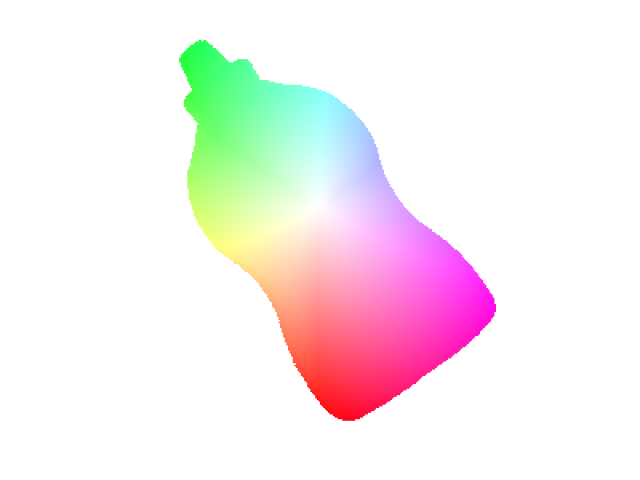}
    \end{subfigure}
    \hspace*{0.0cm}   
    \begin{subfigure}[t]{.15\linewidth}
        \includegraphics[height=1.5cm]{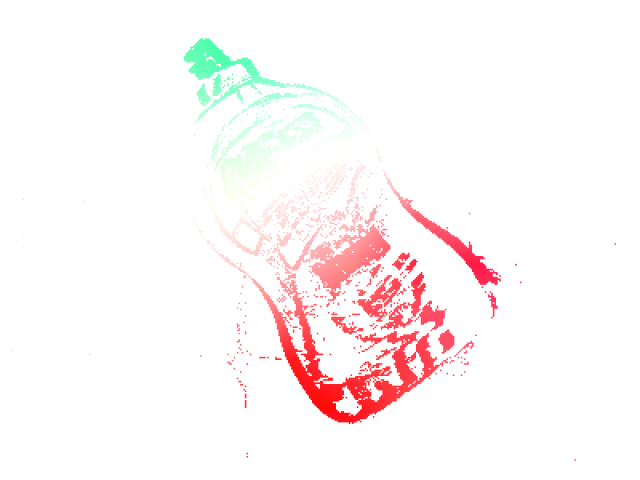}
    \end{subfigure}
    \hspace*{0.0cm}   
    \begin{subfigure}[t]{.15\linewidth}
        \includegraphics[height=1.5cm]{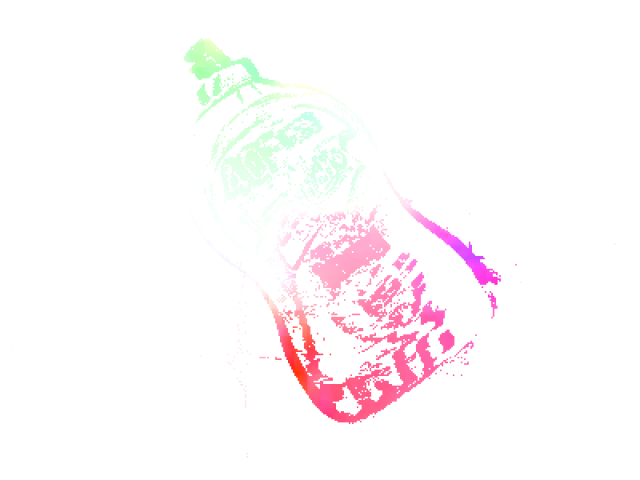}
    \end{subfigure}
    \hspace*{0.0cm}   
    \begin{subfigure}[t]{.15\linewidth}
        \includegraphics[height=1.5cm]{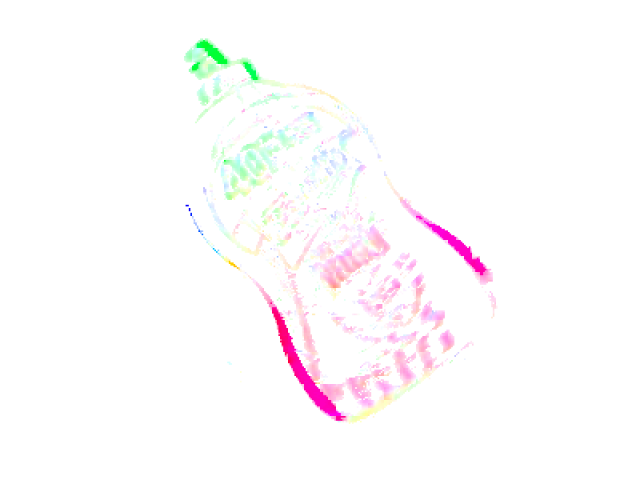}
    \end{subfigure}
    \hspace*{0.0cm}   
    \begin{subfigure}[t]{.15\linewidth}
        \includegraphics[height=1.5cm]{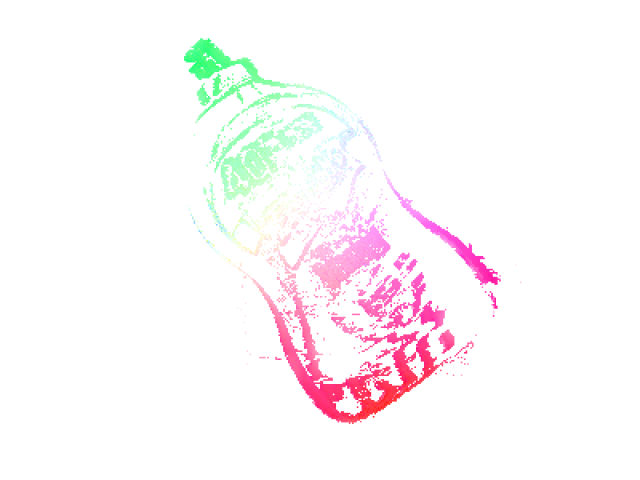}
    \end{subfigure}
    \\[5mm]
    \hspace*{0.0cm}
     \raisebox{0.0cm}{\rotatebox{90}{\scriptsize{\centering\scalebox{1}{\textbf{Cracker box}}}}}
    \begin{subfigure}[t]{.15\linewidth}
        \includegraphics[height=1.5cm]{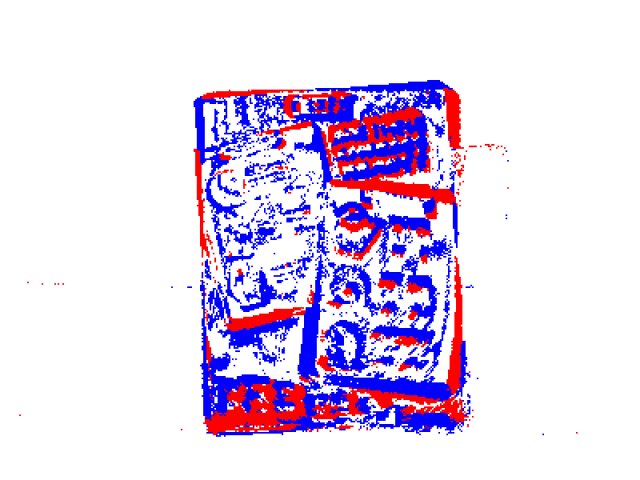}
    \end{subfigure}
    \hspace*{0.0cm}   
    \begin{subfigure}[t]{.15\linewidth}
        \includegraphics[height=1.5cm]{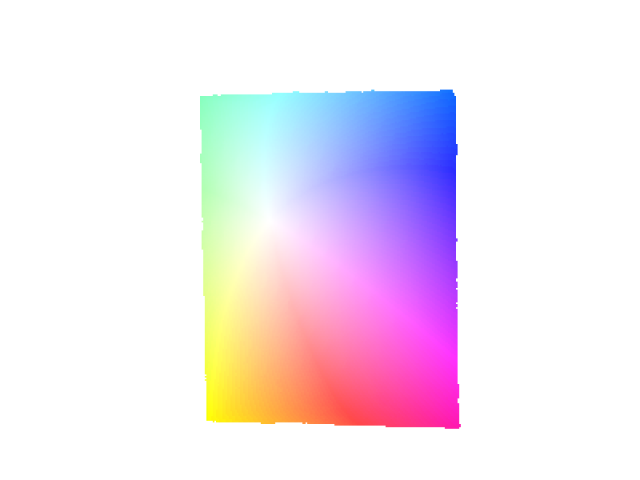}
    \end{subfigure}
    \hspace*{0.0cm}   
    \begin{subfigure}[t]{.15\linewidth}
        \includegraphics[height=1.5cm]{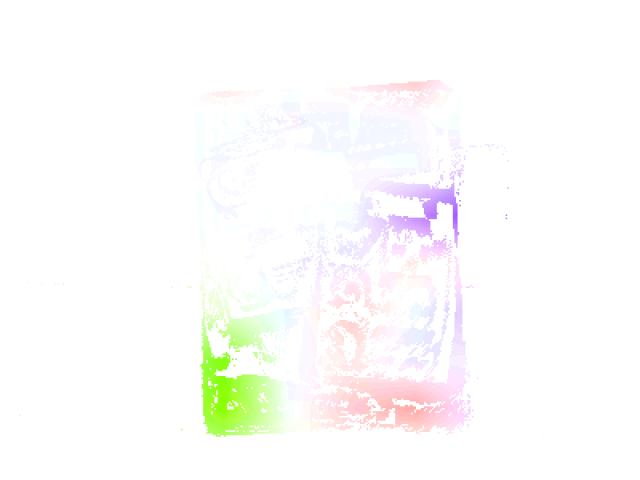}
    \end{subfigure}
    \hspace*{0.0cm}   
    \begin{subfigure}[t]{.15\linewidth}
        \includegraphics[height=1.5cm]{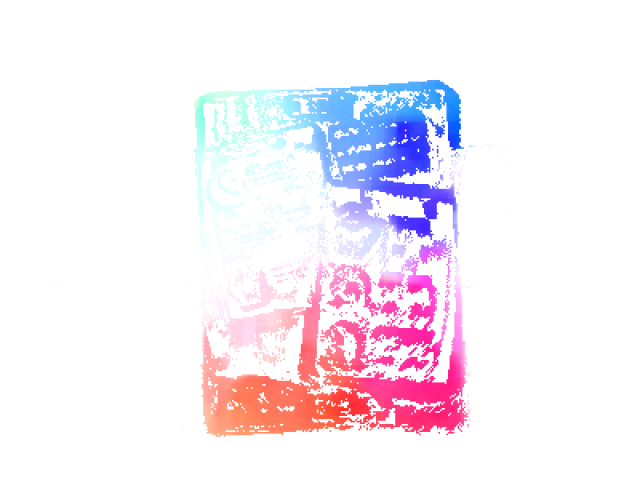}
    \end{subfigure}
    \hspace*{0.0cm}   
    \begin{subfigure}[t]{.15\linewidth}
        \includegraphics[height=1.5cm]{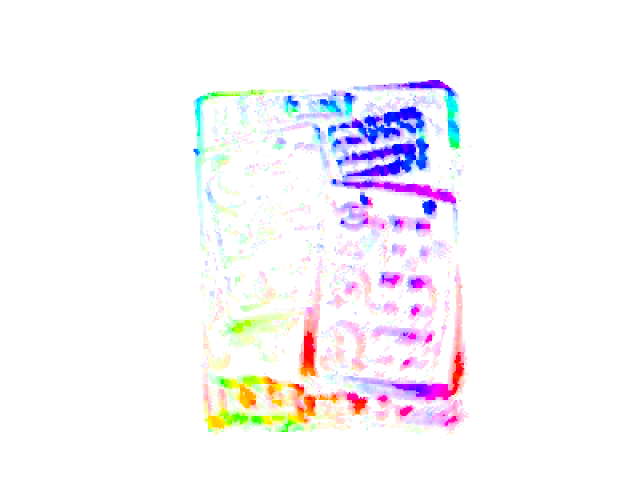}
    \end{subfigure}
    \hspace*{0.0cm}   
    \begin{subfigure}[t]{.15\linewidth}
        \includegraphics[height=1.5cm]{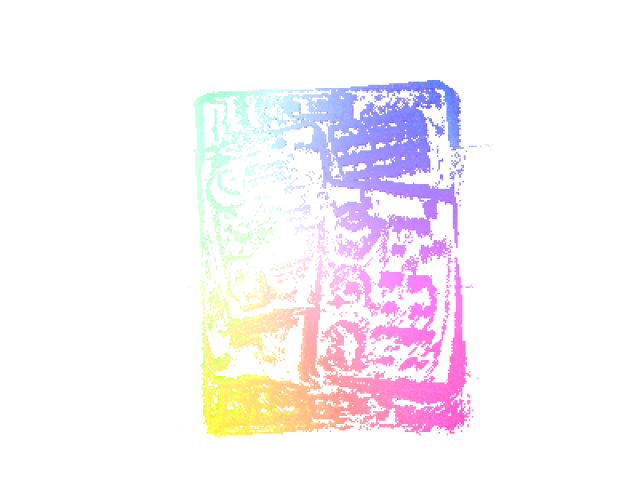}
    \end{subfigure}
    \\[5mm]
    \hspace*{0.0cm}
    \rotatebox{90}{\scriptsize{\centering\scalebox{1}{\textbf{Tomato soup can}}}}
    \begin{subfigure}[t]{.15\linewidth}
        \includegraphics[height=1.5cm]{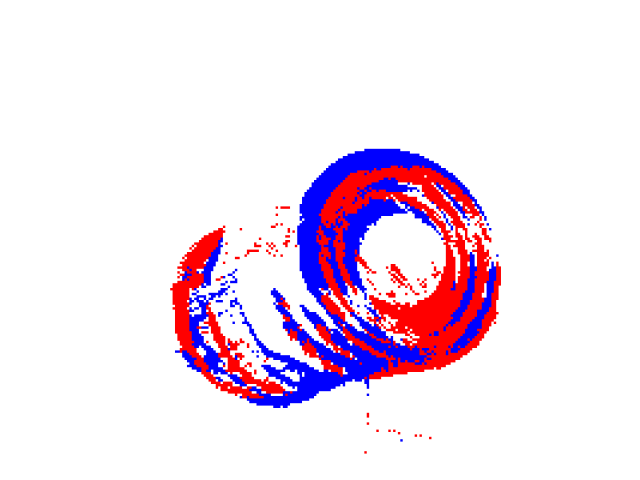}
    \end{subfigure}
    \hspace*{0.0cm}   
    \begin{subfigure}[t]{.15\linewidth}
        \includegraphics[height=1.5cm]{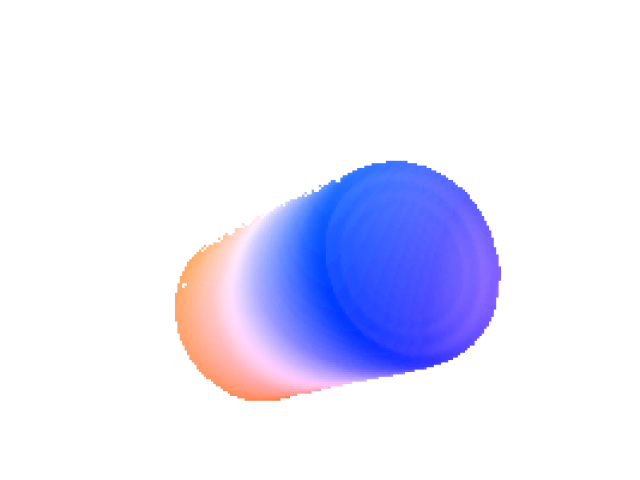}
    \end{subfigure}
    \hspace*{0.0cm}   
    \begin{subfigure}[t]{.15\linewidth}
        \includegraphics[height=1.5cm]{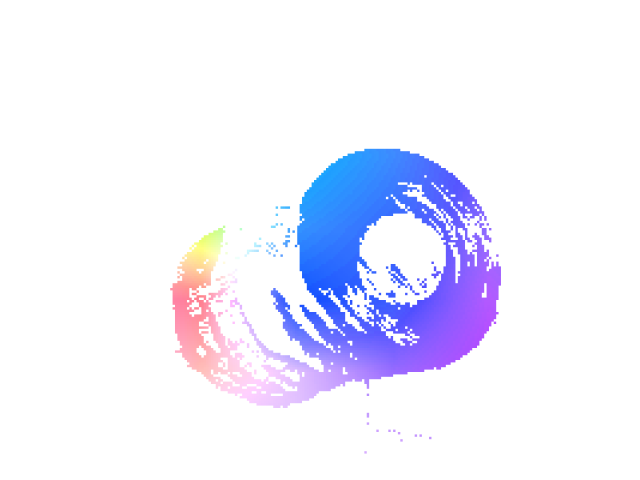}
    \end{subfigure}
    \hspace*{0.0cm}   
    \begin{subfigure}[t]{.15\linewidth}
        \includegraphics[height=1.5cm]{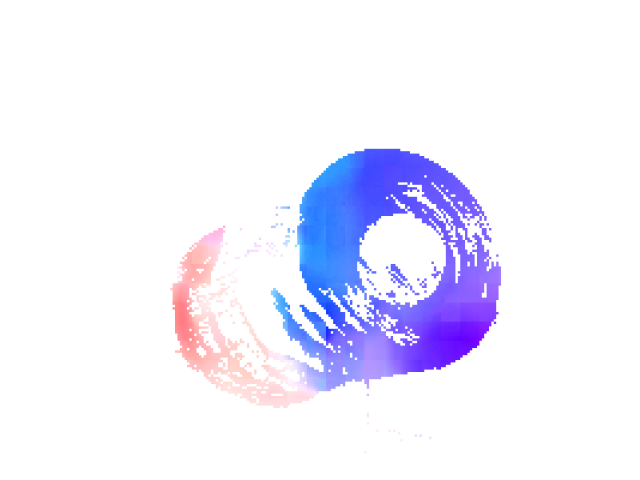}
    \end{subfigure}
    \hspace*{0.0cm}   
    \begin{subfigure}[t]{.15\linewidth}
        \includegraphics[height=1.5cm]{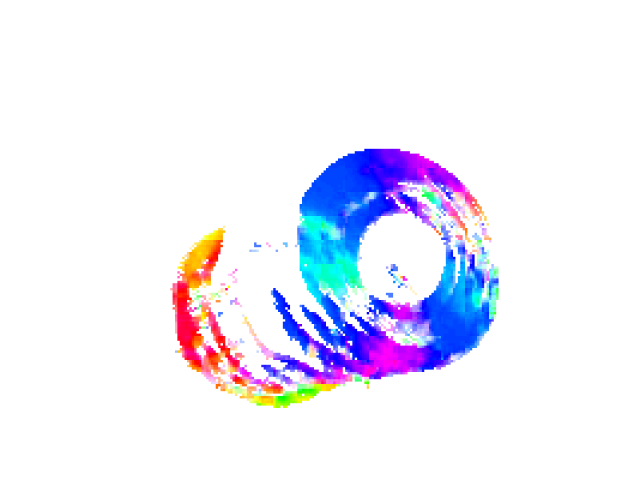}
    \end{subfigure}
    \hspace*{0.0cm}   
    \begin{subfigure}[t]{.15\linewidth}
        \includegraphics[height=1.5cm]{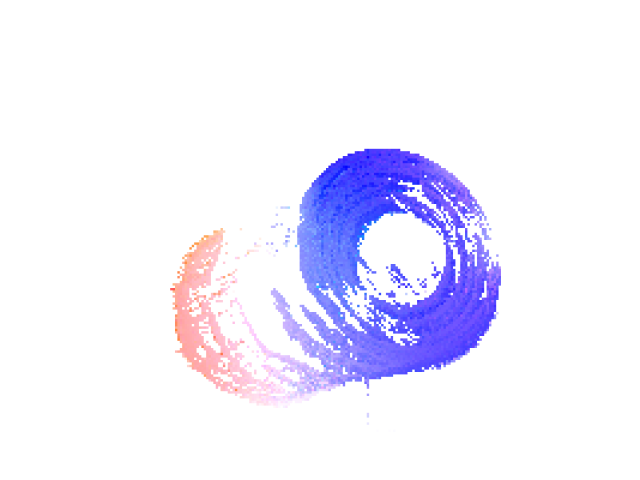}
    \end{subfigure}
    \\[5mm]
    \hspace*{0.0cm}
    \rotatebox{90}{\scriptsize{\centering\scalebox{1}{\textbf{Potted meat can}}}}
    \begin{subfigure}[t]{.15\linewidth}
        \includegraphics[height=1.5cm]{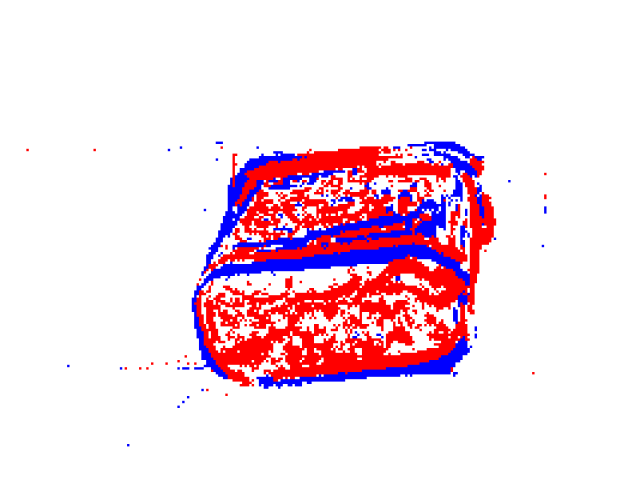}
        \caption{Events}
    \end{subfigure}
    \hspace*{0.0cm}   
    \begin{subfigure}[t]{.15\linewidth}
        \includegraphics[height=1.5cm]{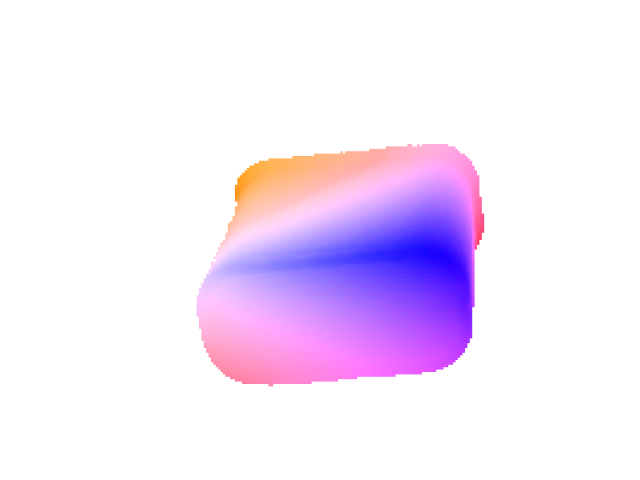}
        \caption{Ground truth}
    \end{subfigure}
    \hspace*{0.0cm}   
    \begin{subfigure}[t]{.15\linewidth}
        \includegraphics[height=1.5cm]{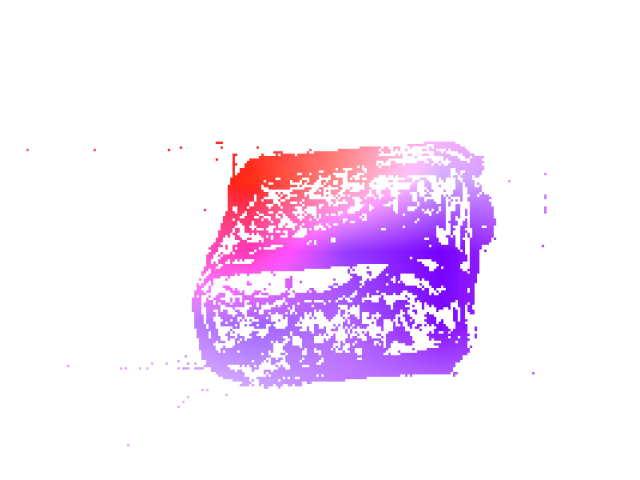}
        \caption{MultiCM}
    \end{subfigure}
    \hspace*{0.0cm}   
    \begin{subfigure}[t]{.15\linewidth}
        \includegraphics[height=1.5cm]{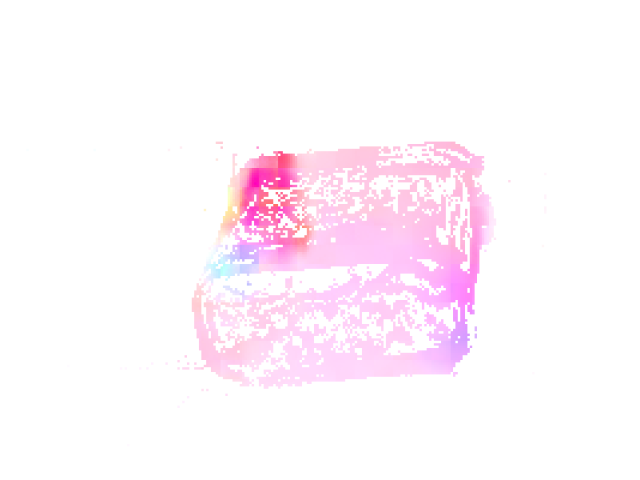}
        \caption{E-RAFT}
    \end{subfigure}
    \hspace*{0.0cm}   
    \begin{subfigure}[t]{.15\linewidth}
        \includegraphics[height=1.5cm]{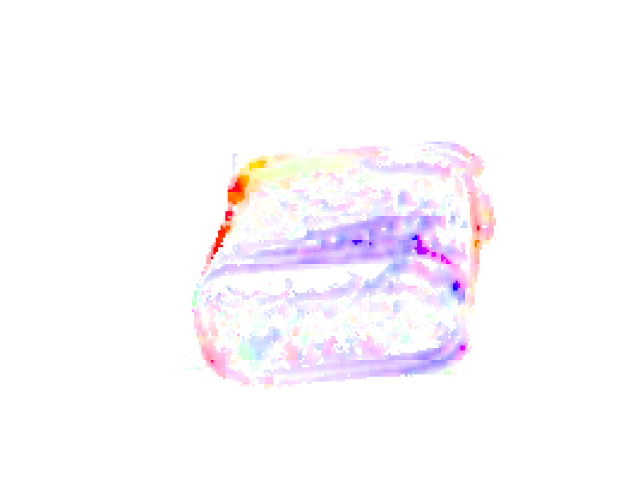}
        \caption{TM}
    \end{subfigure}
    \hspace*{0.0cm}   
    \begin{subfigure}[t]{.15\linewidth}
        \includegraphics[height=1.5cm]{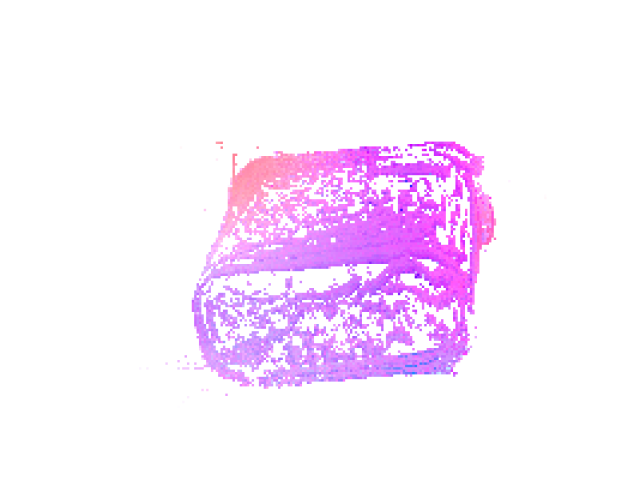}
        \caption{Ours}
    \end{subfigure}

\caption{Qualitative examples of Object sequences. Instead of showing dense optical flow output, a mask is adopted to visualize optical flow for E-RAFT. TM:Triplet matching.}
\label{fig:Object}
\end{figure*}
\subsubsection{DSEC}
\label{sec:Test_DSEC}
Algorithms that require training are taken ``as-is" (e.g., without fine tuning or re-training on the secondary DSEC car driving dataset), as we expect them to generalise to other use cases if they are to be practically useful in vision, autonomous driving, or robotics. DSEC has been proposed only recently, not all algorithms have been evaluated using this dataset. In addition, due to the huge increase in event-rate and total processing required, not all algorithms were feasible to run on DSEC due to computation times, especially for event-by-event algorithms.

Quantitative and qualitative results are shown in Table~\ref{table:DSEC} and Fig.~\ref{fig:DSEC}, respectively. Compared to event-by-event  algorithms, our method shows better result in terms of AEE and \%Out3 for \text{thun\underline{~}00\underline{~}a}, \text{zurich\underline{~}city\underline{~}08\underline{~}a} and \text{zurich\underline{~}city\underline{~}11\underline{~}a}, and has a smaller AEE for \text{zurich\underline{~}city\underline{~}01\underline{~}a}. For zurich\underline{~}city\underline{~}02\underline{~}a 
our results are very similar to TEGBP~\cite{nagata2023tangentially}. To make the testing possible, reported results of ARMS~\cite{9144436} and TEGBP~\cite{nagata2023tangentially}  are obtained by adopting an extra pre-processing filter that removes some events from raw data, which is not used in our algorithm. However, in general our algorithm demonstrates better performance for most of evaluation sequences.

The data-driven method EV-FlowNet~\cite{Zhu-RSS-18} trained on MVSEC is considered, without fine-tuning on DSEC.
Our method outperforms the batch-based EV-FlowNet for all testing sequences in terms of AEE, Std, \%Out3 and MAE, except \%Out3 for \text{thun\underline{~}00\underline{~}a}. Results show the advantage of our method and MultiCM, especially given that they do not require training. However, MultiCM adopts a batch approach and relies on contrast maximization with multi-scale strategy, and it takes several hundreds of iterations before the final optical flow is produced for each event-batch. Additionally, if the number of events in a batch is not enough, or the iteration step number is reduced, optical flow accuracy is affected. Our method often achieves the best result for MAE. Brebion et al algorithm~\cite{9662996} is a real-time, batch-based method. However, its inverse exponential distance transform map becomes less discriminative in dense event scenarios, leading to significantly lower accuracy.

The time interval for evaluating DSEC sequences is 100~ms. It is relatively large and will increase latency for batch-based algorithms, but also accuracy, as more information is available for optical flow estimation. In contrast, event-by-event algorithms will not gain any accuracy benefit and instead extrapolate the instantaneous flow over a larger period of time, introducing more error.

\begin{table}
    \captionof{table}{\textsc{Accuracy Comparison of Real-Time and Offline Versions Across Multiple Datasets.}}

    \renewcommand\tabcolsep{2.3pt}
	\centering

    \scriptsize
    \begin{tabularx}{0.45\textwidth}{c c Y Y Y Y Y}
        \cline{1 - 3}
        \toprule[1.0pt]
      
        MVSEC
        &
        \\
        &AEE(Std)&&\%Out3&&MAE \\

        \hline
        \multicolumn{1}{c}{1-frame interval}  \\
        \hline
        \multicolumn{1}{c|}{Ours~(non-real-time)}
        &\cellcolor{best}\textbf{0.67(0.40)} 
        &&\cellcolor{best}\textbf{1.93} && 16.39 
        \\

        \multicolumn{1}{c|}{Ours~(real-time)} &0.78(0.50) &&2.26 &&\cellcolor{best}\textbf{14.36}
        \\

        \hline
        \multicolumn{1}{c}{4-frame interval} \\    
        \hline
        \multicolumn{1}{c|}{Ours~(non-real-time)} 
        &\cellcolor{best}\textbf{2.27(1.46)} 
        &&\cellcolor{best}\textbf{22.39} 
        &&\cellcolor{best}\textbf{14.35}       \\

        \multicolumn{1}{c|}{Ours~(real-time)} &2.70(1.74) &&30.89 &&15.43 
        \\

        \bottomrule[1.1pt]

    \end{tabularx}

    \bigskip

    \begin{tabularx}{0.45\textwidth}{c c Y Y Y Y Y}

    \cline{1 - 3}
    \toprule[1.1pt]
  
    DSEC&&\\
    &AEE(Std)& &\%Out3& &MAE \\

    \hline
    \multicolumn{1}{c|}{\quad \quad \quad  Ours~(non-real-time) \quad \quad \quad  } 
    &4.74(4.65) 
    &&\cellcolor{best}\textbf{44.62}
    &&\cellcolor{best}\textbf{10.97} \\

    \multicolumn{1}{c|}{Ours~(real-time)} 
    &\cellcolor{best}\textbf{4.53(4.04)}  
    && 45.08
    && 11.57 \\

    \bottomrule[1.1pt]
    \end{tabularx}

    \bigskip

    \begin{tabularx}{0.45\textwidth}{c c Y Y Y Y Y }
    \cline{1 - 3}
    \toprule[1.0pt]
  
    Object Motion& \\
    &AEE(Std)&\%Out1&\%Out3&\%Out5&MAE 
    \\
    \hline
    
    \multicolumn{1}{c|}{\quad \quad \quad  Ours~(non-real-time) \quad \quad \quad} 
    &\cellcolor{best}\textbf{2.32(1.26)} 
    & 78.41 
    &\cellcolor{best}\textbf{26.23}
    &\cellcolor{best}\textbf{7.60}
    & 23.02 
    \\

    \multicolumn{1}{c|}{Ours~(real-time)} 
    & 2.76(1.49) 
    &\cellcolor{best}\textbf{76.93} 
    & 35.07  
    & 13.76 
    &\cellcolor{best}\textbf{22.15}
    \\
    
    \bottomrule[1.1pt]
    \end{tabularx}
    \label{table:real-time quantitative}

\end{table}

\subsubsection{Object Motion}
\label{sec:Test_object}
To test the applicability of our method on non-driving datasets, we evaluate it using objects moving randomly in front of a static camera. Due to the fact that velocities are not fixed, object sizes are different, and distances to the camera are also different, the distribution of the event-rate of the dataset is significantly different from MVSEC and DSEC. In addition, the combination of possible flows is different, for example optical flow from roll around the z-axis is non-existent in most car-based datasets.  

In this experiment, our algorithm is compared to four seminal batch-based algorithms, EV-FlowNet~\cite{Zhu-RSS-18}, E-RAFT~\cite{Gehrig3dv2021}, MultiCM~\cite{shiba2022secrets}, Brebion et al~\cite{9662996}, and an event-by-event algorithm~(Triplet matching~\cite{10008035}). EV-FlowNet is trained on the MVSEC dataset, and E-RAFT is trained on the DSEC dataset. 
Similarly to the experiments in Section.~\ref{sec:Test_MVSEC},~\ref{sec:Test_DSEC}, we used a fixed temporal window, set to 10~ms to account for the high speed of the objects. The available ground truth is at 500~FPS.

Table~\ref{table:Object} shows that the best results amongst the batch-based methods varies depending on different objects. We believe that this effect is due to the variance of event rate as the size and velocity of the object changes within and across samples. We notice a drop in performance of EV-FlowNet and E-RAFT as both are data-driven methods that have been trained on automotive sequences, with some limited range of event rate and types of motion, and therefore do not generalize well to the change in application. 
Brebion et al method achieves better performance on Mustard bottle and Potted meat can. Combined with the results on DSEC dataset, these experiments seem to suggest that the inverse exponential distance transform map is more discriminative for clear and sparsely distributed events than for dense event streams.

Our method only relies on spatio-temporal relationship of events, therefore, it achieves stable results for both camera motion or object motion scenarios.

With respect to the event-by-event Triplet matching algorithm, our method shows much better results in terms of AEE, Std, \%Out and MAE, showing the effectiveness of using information from a small neighborhood. Qualitative results are also shown in Fig. \ref{fig:Object}.

\subsubsection{ECD}
\begin{figure*}[t]
\centering
    \hspace*{0.0cm}
     \raisebox{0.2cm}{\rotatebox{90}{\scriptsize{\centering\scalebox{1}{\textbf{shapes\underline{~}rotation}}}}}
    \begin{subfigure}[t]{.18\linewidth}
        \includegraphics[height=2.5cm]{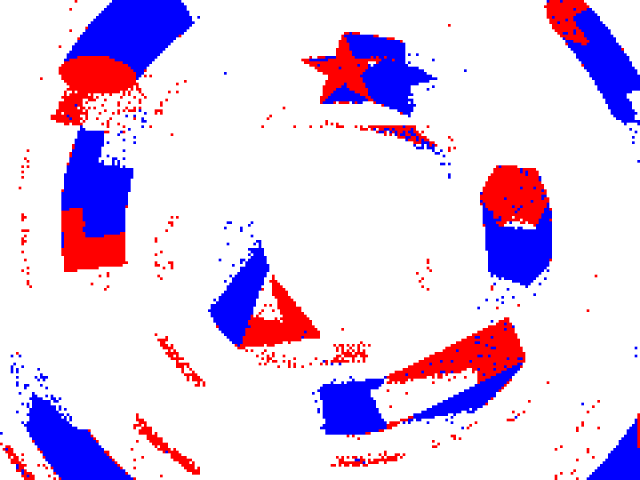}
    \end{subfigure}
    \hspace*{0.5cm}   
    \begin{subfigure}[t]{.18\linewidth}
        \includegraphics[height=2.5cm]{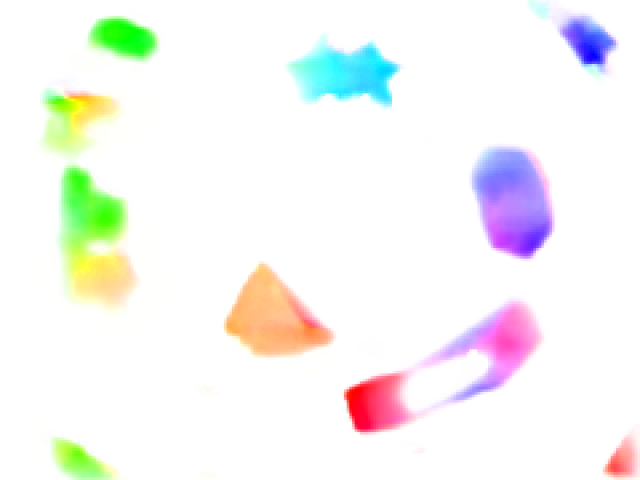}
    \end{subfigure}
    \hspace*{0.5cm}   
    \begin{subfigure}[t]{.18\linewidth}
        \includegraphics[height=2.5cm]{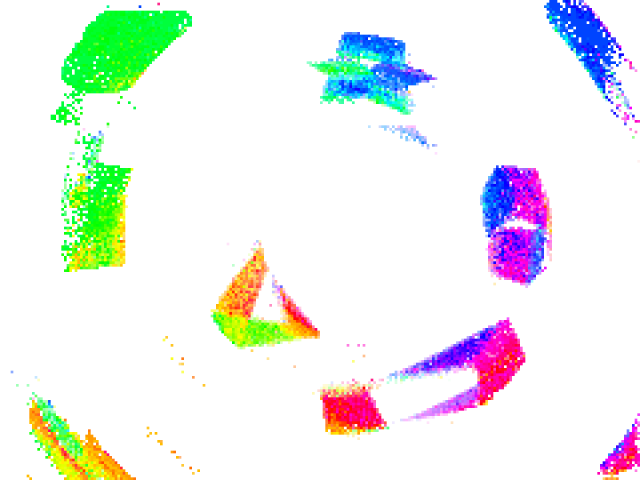}
    \end{subfigure}
    \hspace*{0.5cm}   
    \begin{subfigure}[t]{.18\linewidth}
        \includegraphics[height=2.5cm]{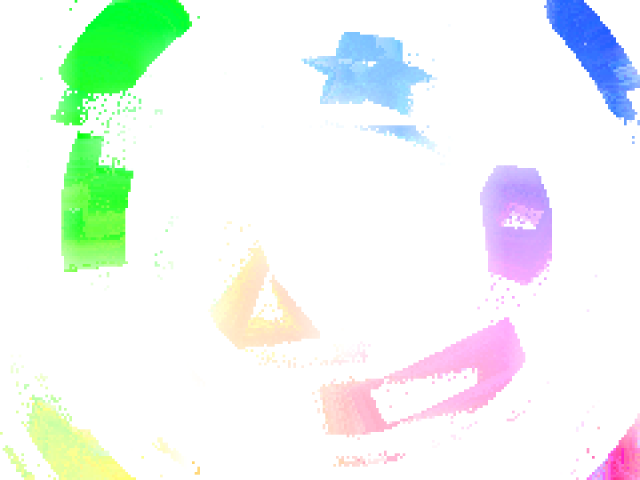}
    \end{subfigure}
   
    \hspace*{0.0cm}
     \raisebox{0.4cm}{\rotatebox{90}{\scriptsize{\centering\scalebox{1}{\textbf{boxes\underline{~}6dof}}}}}
    \begin{subfigure}[t]{.18\linewidth}
        \includegraphics[height=2.5cm]{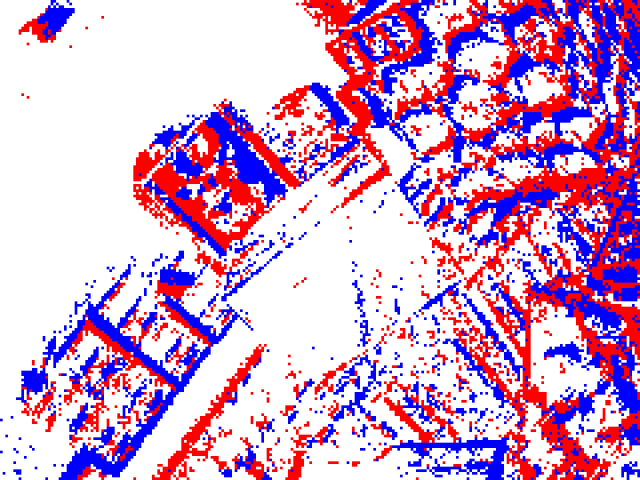}
    \end{subfigure}
    \hspace*{0.5cm}   
    \begin{subfigure}[t]{.18\linewidth}
        \includegraphics[height=2.5cm]{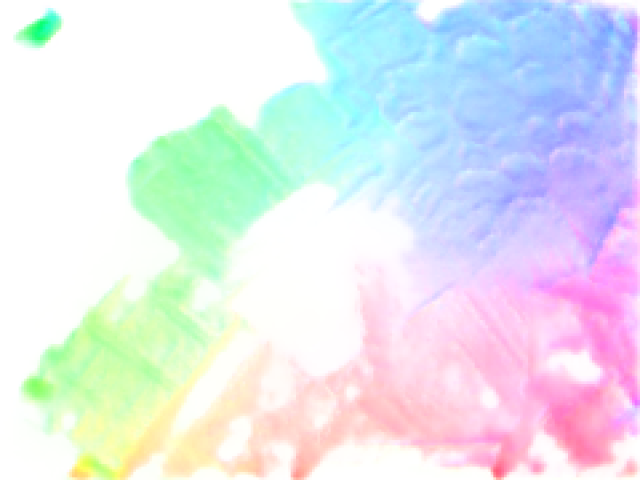}
    \end{subfigure}
    \hspace*{0.5cm}   
    \begin{subfigure}[t]{.18\linewidth}
        \includegraphics[height=2.5cm]{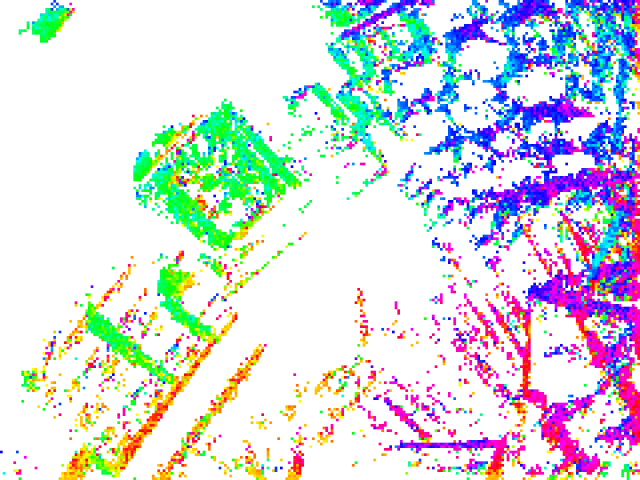}
    \end{subfigure}
    \hspace*{0.5cm}   
    \begin{subfigure}[t]{.18\linewidth}
        \includegraphics[height=2.5cm]{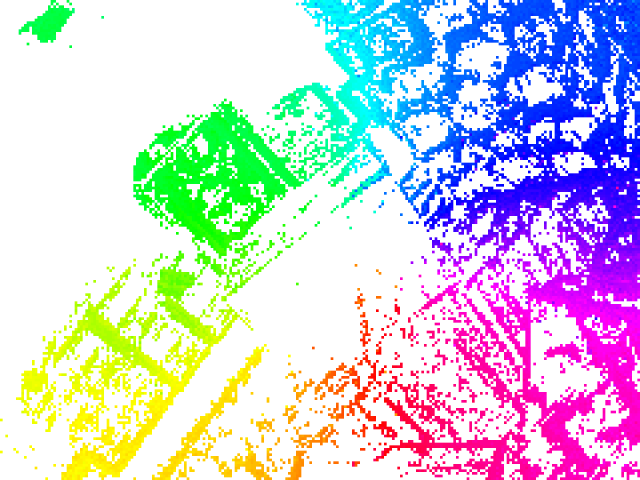}
    \end{subfigure}
    
    \hspace*{0.0cm}
     \raisebox{0.4cm}{\rotatebox{90}{\scriptsize{\centering\scalebox{1}{\textbf{dynamic\underline{~}6dof}}}}}
    \begin{subfigure}[t]{.18\linewidth}
        \includegraphics[height=2.5cm]{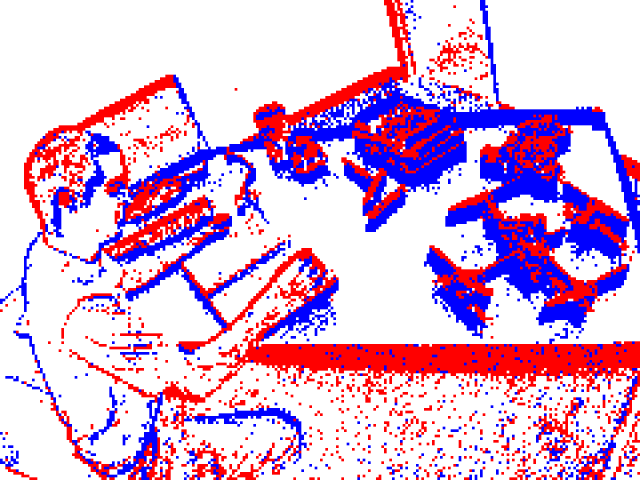}
    \end{subfigure}
    \hspace*{0.5cm}   
    \begin{subfigure}[t]{.18\linewidth}
        \includegraphics[height=2.5cm]{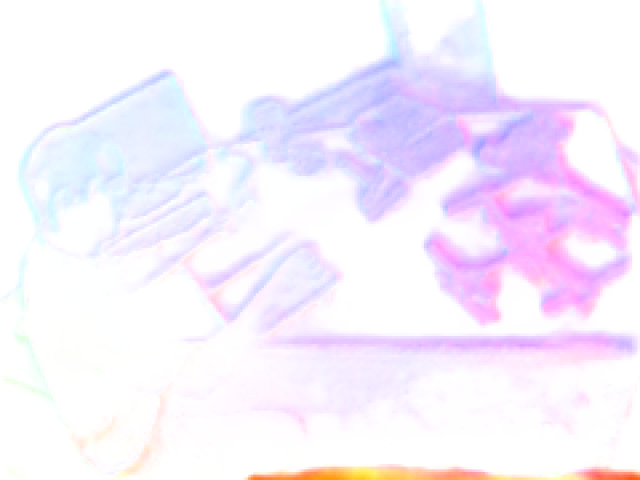}
    \end{subfigure}
    \hspace*{0.5cm}   
    \begin{subfigure}[t]{.18\linewidth}
        \includegraphics[height=2.5cm]{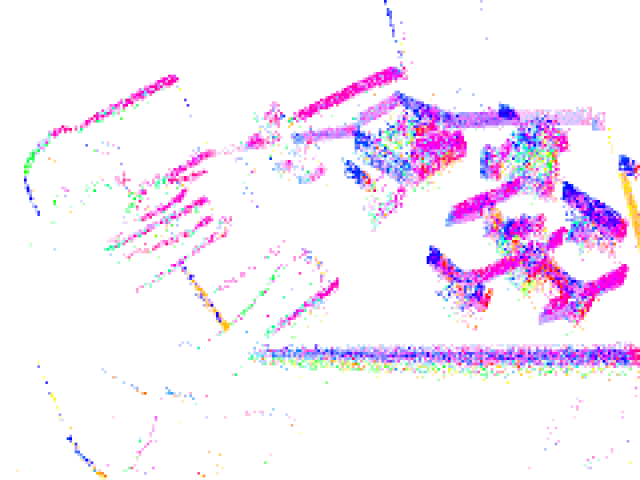}
    \end{subfigure}
    \hspace*{0.5cm}   
    \begin{subfigure}[t]{.18\linewidth}
        \includegraphics[height=2.5cm]{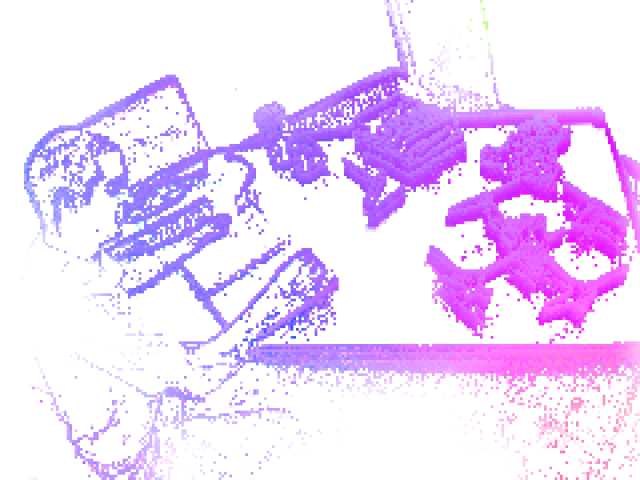}
    \end{subfigure}

    \hspace*{0.0cm}
     \raisebox{0.4cm}{\rotatebox{90}{\scriptsize{\centering\scalebox{1}{\textbf{poster\underline{~}6dof}}}}}
    \begin{subfigure}[t]{.18\linewidth}
        \includegraphics[height=2.5cm]{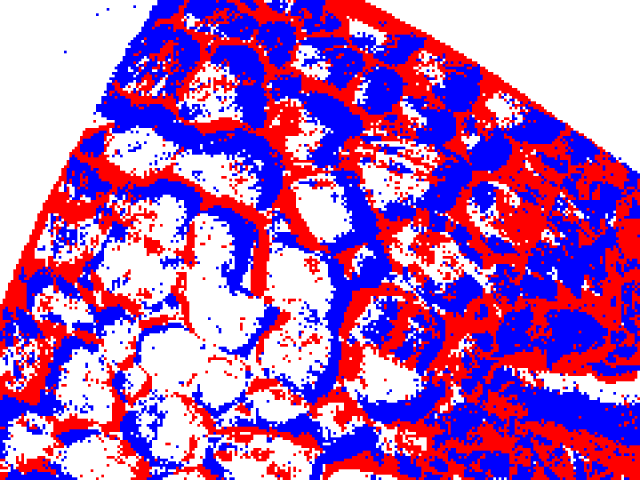}
        \caption{Events}
    \end{subfigure}
    \hspace*{0.5cm}   
    \begin{subfigure}[t]{.18\linewidth}
        \includegraphics[height=2.5cm]{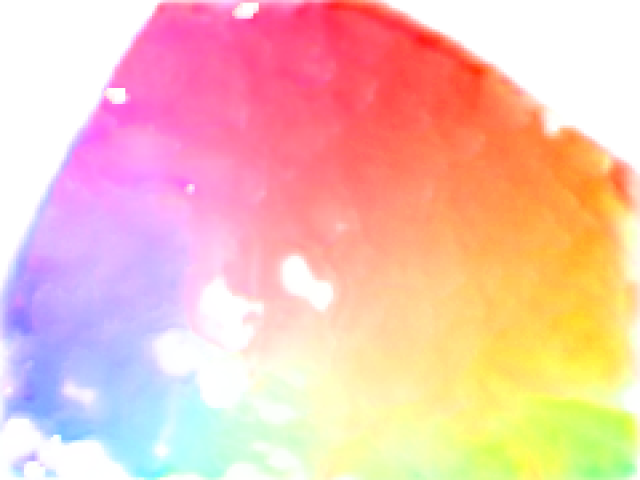}
        \caption{EV-FlowNet}
    \end{subfigure}
    \hspace*{0.5cm}   
    \begin{subfigure}[t]{.18\linewidth}
        \includegraphics[height=2.5cm]{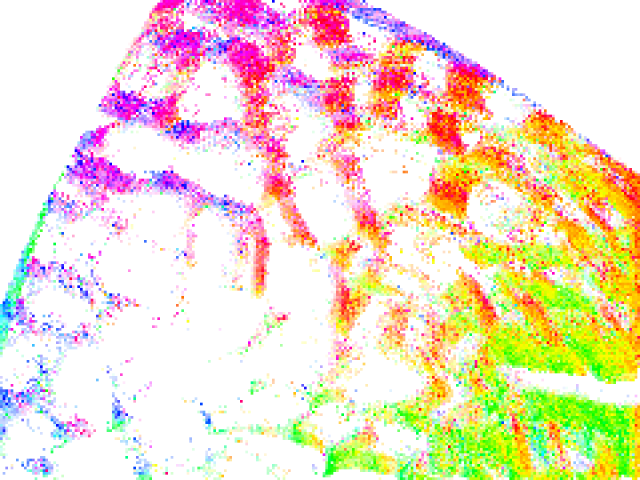}
        \caption{TM}
    \end{subfigure}
    \hspace*{0.5cm}   
    \begin{subfigure}[t]{.18\linewidth}
        \begin{overpic}[width=\linewidth]{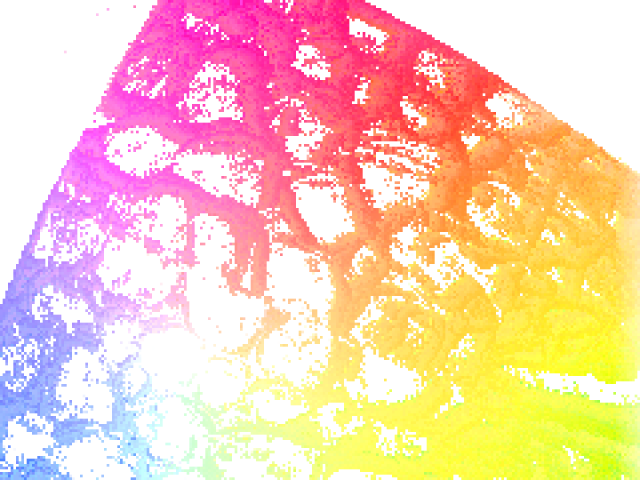}
            \put(84,0){%
                \includegraphics[width=0.15\linewidth]{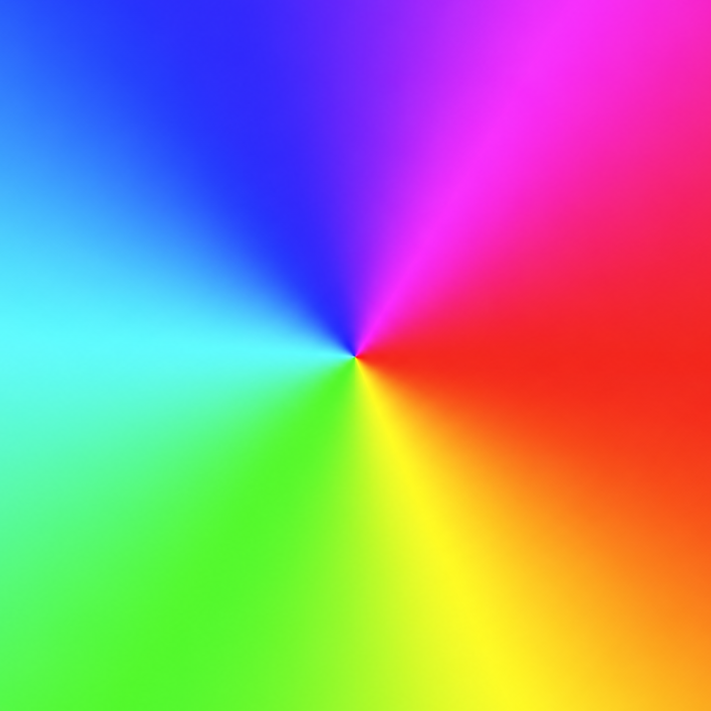}
            }
        \end{overpic}
        \caption{Ours}
    \end{subfigure}

\caption{Qualitative visualization of ECD sequences. The majority of optical flow comes from camera motion, therefore, in the absence of ground truth, we should expect the optical flow to vary smoothly across the image plane.}
\label{fig:ECD}
\end{figure*}

To further evaluate the effectiveness of our method on different datasets, we visualize qualitative comparisons with EV-FlowNet and Triplet matching on ECD data sequences in Fig.~\ref{fig:ECD}. In the absence of ground truth, we show our method produces clear optical flow color and maintains find-grained structures.

\subsubsection{M3ED}
\begin{figure*}[t]
    \hspace*{0.0cm}
     \raisebox{0.2cm}{\rotatebox{90}{\scriptsize{\centering\scalebox{1}{\textbf{penno\underline{~}small\underline{~}loop}}}}}
    \begin{subfigure}[t]{.18\linewidth}
        \includegraphics[height=2.2cm]{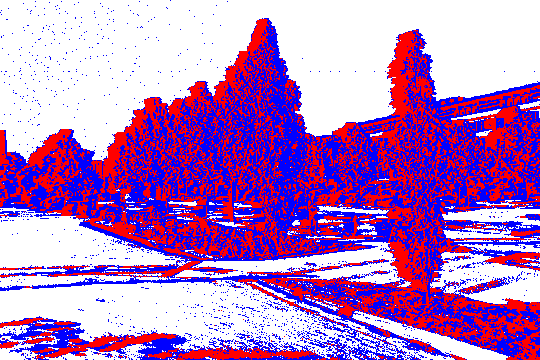}
    \end{subfigure}
    \hspace*{0.0cm}   
    \begin{subfigure}[t]{.18\linewidth}
        \includegraphics[height=2.2cm]{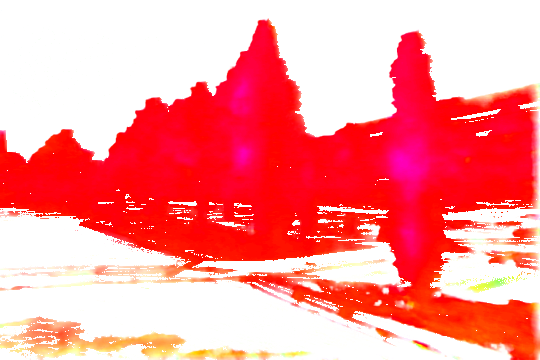}
    \end{subfigure}
    \hspace*{0.0cm}   
    \begin{subfigure}[t]{.18\linewidth}
        \includegraphics[height=2.2cm]{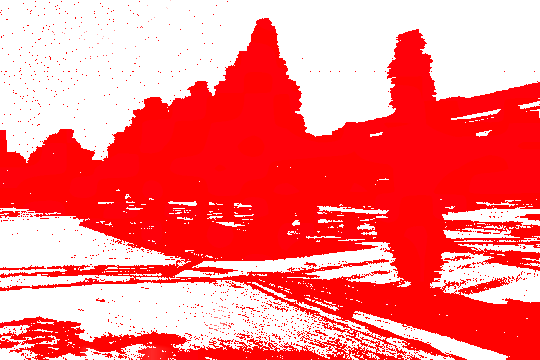}
    \end{subfigure}
    \hspace*{0.0cm}   
    \begin{subfigure}[t]{.18\linewidth}
        \includegraphics[height=2.2cm]{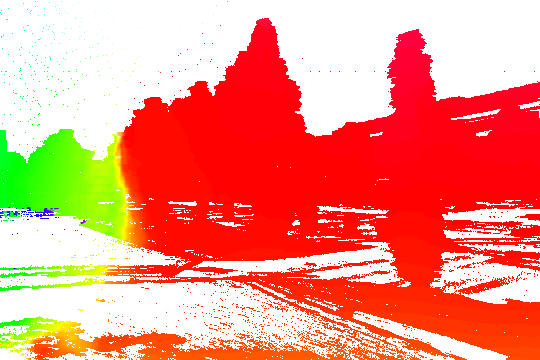}
    \end{subfigure}
    \hspace*{0.0cm}   
    \begin{subfigure}[t]{.18\linewidth}
        \includegraphics[height=2.2cm]{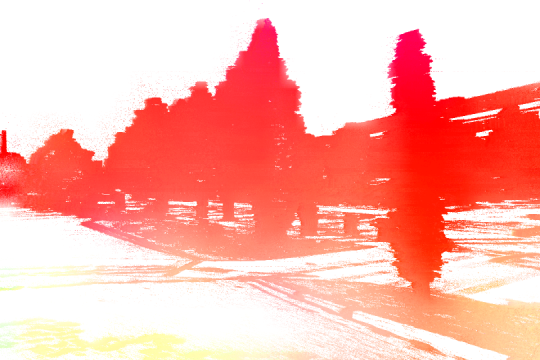}
    \end{subfigure}

    \hspace*{0.0cm}
     \raisebox{0.3cm}{\rotatebox{90}{\scriptsize{\centering\scalebox{1}{\textbf{indoor\underline{~}flight\underline{~}1}}}}}
    \begin{subfigure}[t]{.18\linewidth}
        \includegraphics[height=2.2cm]{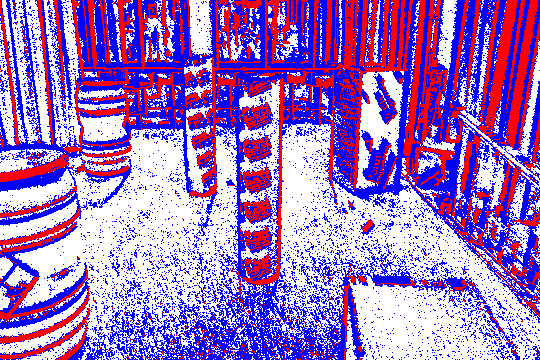}
    \end{subfigure}
    \hspace*{0.0cm}   
    \begin{subfigure}[t]{.18\linewidth}
        \includegraphics[height=2.2cm]{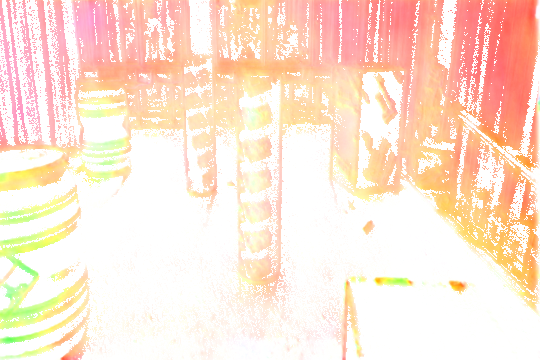}
    \end{subfigure}
    \hspace*{0.0cm}   
    \begin{subfigure}[t]{.18\linewidth}
        \includegraphics[height=2.2cm]{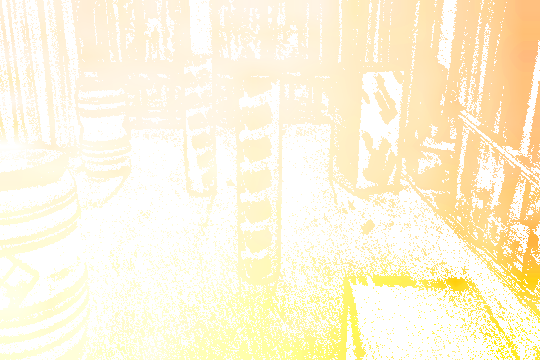}
    \end{subfigure}
    \hspace*{0.0cm}   
    \begin{subfigure}[t]{.18\linewidth}
        \includegraphics[height=2.2cm]{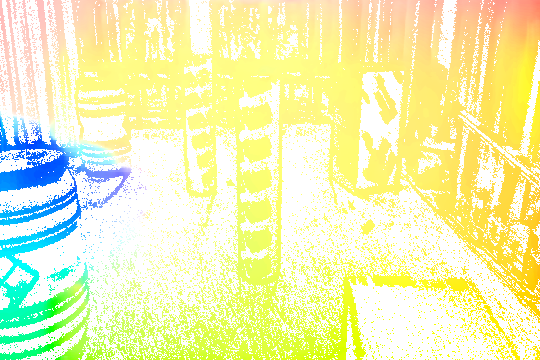}
    \end{subfigure}
    \hspace*{0.0cm}   
    \begin{subfigure}[t]{.18\linewidth}
        \includegraphics[height=2.2cm]{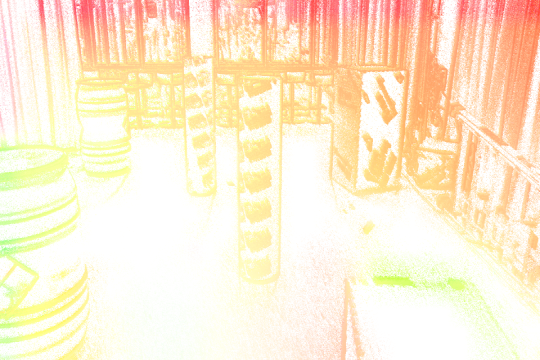}
    \end{subfigure}
    
    \hspace*{0.0cm}
     \raisebox{0.0cm}{\rotatebox{90}{\scriptsize{\centering\scalebox{1}{\textbf{indoor\underline{~}building\underline{~}loop}}}}}
    \begin{subfigure}[t]{.18\linewidth}
        \includegraphics[height=2.2cm]{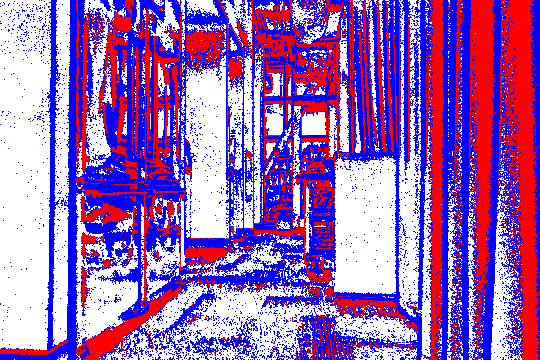}
        \caption{Events}
    \end{subfigure}
    \hspace*{0.cm}   
    \begin{subfigure}[t]{.18\linewidth}
        \includegraphics[height=2.2cm]{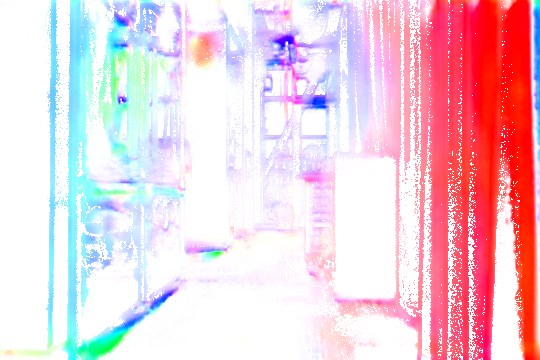}
        \caption{EV-FlowNet}
    \end{subfigure}
    \hspace*{0.cm}   
    \begin{subfigure}[t]{.18\linewidth}
        \includegraphics[height=2.2cm]{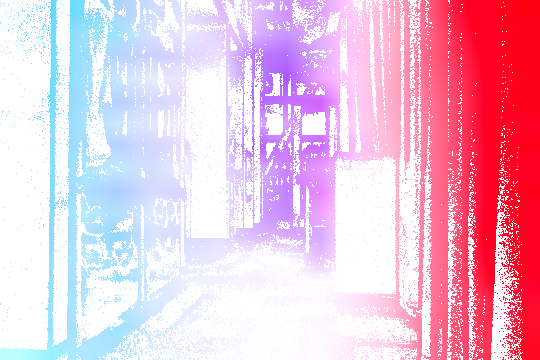}
        \caption{MultiCM}
    \end{subfigure}
    \hspace*{0.cm}   
    \begin{subfigure}[t]{.18\linewidth}
        \includegraphics[height=2.2cm]{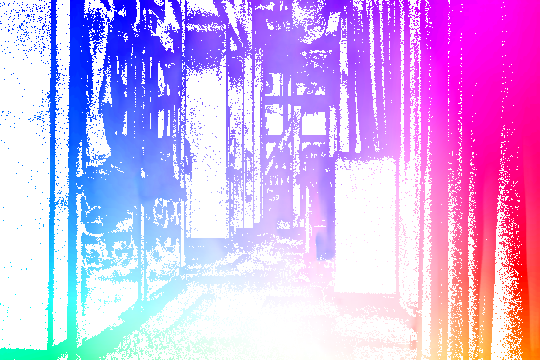}
        \caption{E-RAFT}
    \end{subfigure}
    \hspace*{0.cm}   
    \begin{subfigure}[t]{.18\linewidth}
        \begin{overpic}[height=2.2cm]{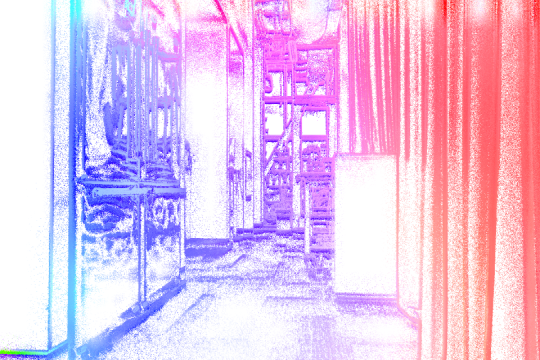}
            \put(84,0){%
                \includegraphics[width=0.15\linewidth]{figs/main_figs/color_wheel.png}
            }
        \end{overpic}
        \caption{Ours}
    \end{subfigure}

\caption{Qualitative visualization of M3ED sequences. In the absence of ground truth, only qualitative observations can be made: the top row corresponds to the camera rotating to the left, we therefore expect the plots to show the same color everywhere in the scene; the bottom two rows correspond to forward motion of the camera, we therefore expect the center to have a different color with respect to the surround.}
\label{fig:M3ED}
\end{figure*}

The proposed method generalizes to recent high-resolution event cameras. In Fig.~\ref{fig:M3ED} we show qualitative results on M3ED dataset of the car driving in urban day~(penno\_small\_loop), falcon flights indoor~(indoor\_flight\_1) and spot walks indoor~(indoor\_building\_loop). The estimated flow is stable and appears realistic across various environments and different scenarios. Due to the high-temporal resolution of event-by-event estimation, we manage to preserve the high-frequency, subtle motions of the Spot robot during its walking. In contrast, batch-based methods fail to preserve these fine motion details.

\subsection{Performance under Ego-Motion and Independent Object Motion}

\begin{figure*}[t]
\centering
    \hspace*{0.0cm}
    \raisebox{0.9cm}{\rotatebox{90}{\textbf{$t_1$}}}
    \begin{subfigure}[t]{.18\linewidth}
        \includegraphics[height=2.2cm]{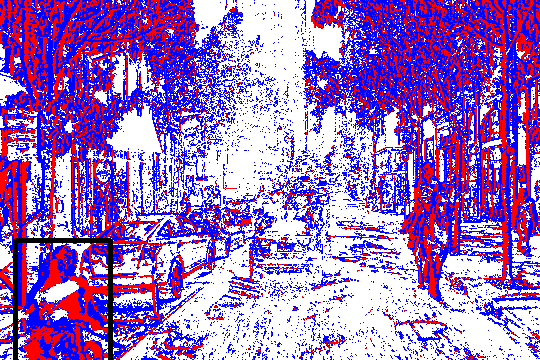}
    \end{subfigure}
    \hspace*{0.0cm}   
    \begin{subfigure}[t]{.18\linewidth}
        \includegraphics[height=2.2cm]{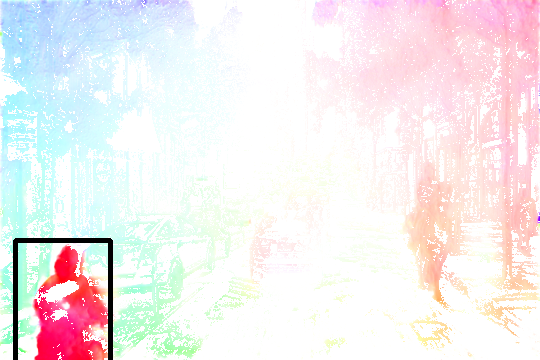}
    \end{subfigure}
    \hspace*{0.0cm}   
    \begin{subfigure}[t]{.18\linewidth}
        \includegraphics[height=2.2cm]{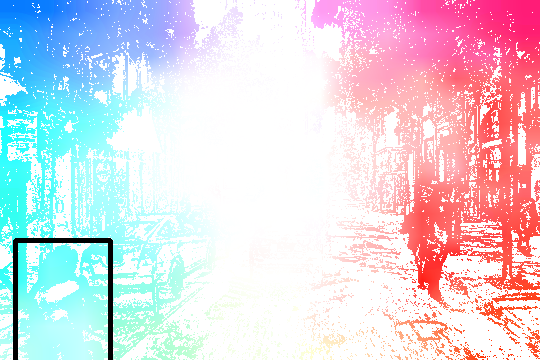}
    \end{subfigure}
    \hspace*{0.0cm}   
    \begin{subfigure}[t]{.18\linewidth}
        \includegraphics[height=2.2cm]{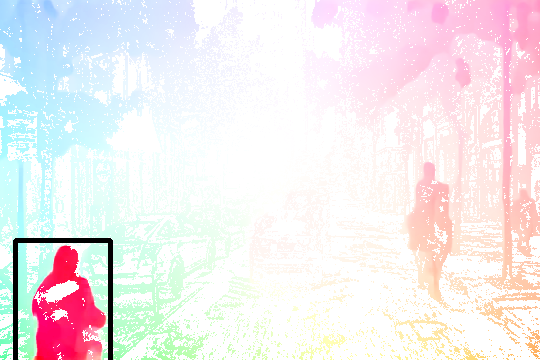}
    \end{subfigure}
    \hspace*{0.0cm}   
    \begin{subfigure}[t]{.18\linewidth}
        \includegraphics[height=2.2cm]{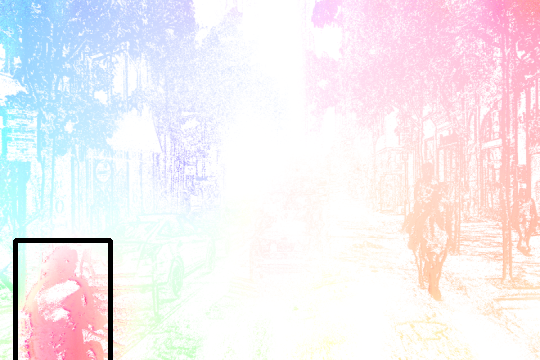}
    \end{subfigure}
   
    \hspace*{0.0cm}
    \raisebox{0.9cm}{\rotatebox{90}{\textbf{$t_2$}}}
    \begin{subfigure}[t]{.18\linewidth}
        \includegraphics[height=2.2cm]{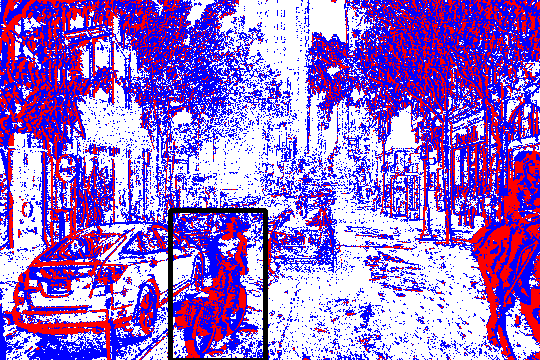}
    \end{subfigure}
    \hspace*{0.0cm}   
    \begin{subfigure}[t]{.18\linewidth}
        \includegraphics[height=2.2cm]{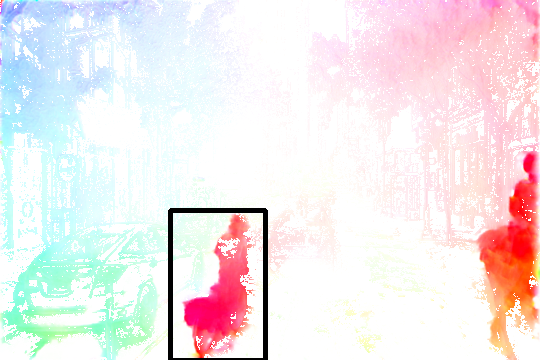}
    \end{subfigure}
    \hspace*{0.0cm}   
    \begin{subfigure}[t]{.18\linewidth}
        \includegraphics[height=2.2cm]{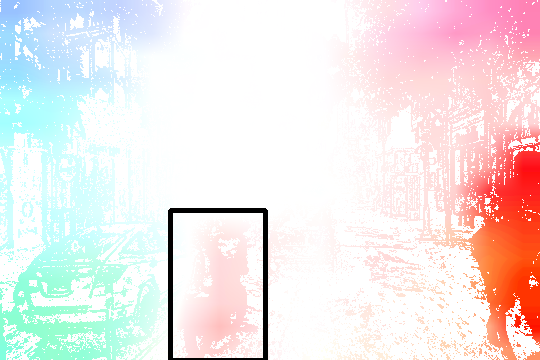}
    \end{subfigure}
    \hspace*{0.0cm}   
    \begin{subfigure}[t]{.18\linewidth}
        \includegraphics[height=2.2cm]{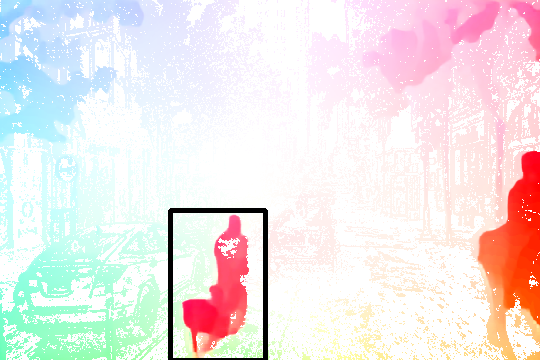}
    \end{subfigure}
    \hspace*{0.0cm}   
    \begin{subfigure}[t]{.18\linewidth}
        \includegraphics[height=2.2cm]{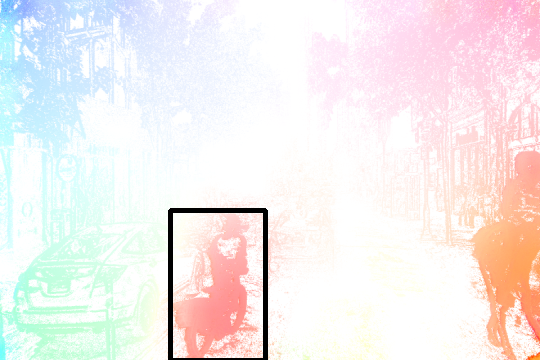}
    \end{subfigure}
    
    \hspace*{0.0cm}
    \raisebox{0.9cm}{\rotatebox{90}{\textbf{$t_3$}}}
    \begin{subfigure}[t]{.18\linewidth}
        \includegraphics[height=2.2cm]{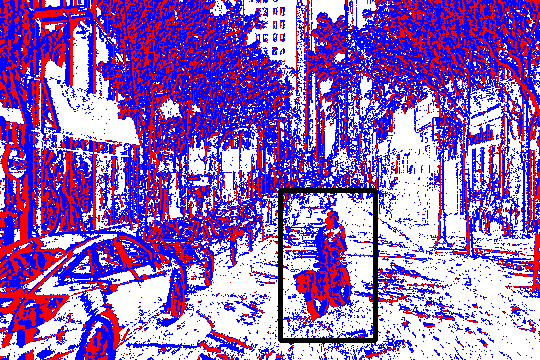}
    \end{subfigure}
    \hspace*{0.cm}   
    \begin{subfigure}[t]{.18\linewidth}
        \includegraphics[height=2.2cm]{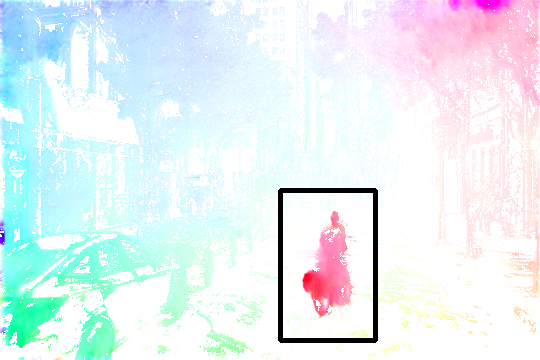}
    \end{subfigure}
    \hspace*{0.cm}   
    \begin{subfigure}[t]{.18\linewidth}
        \includegraphics[height=2.2cm]{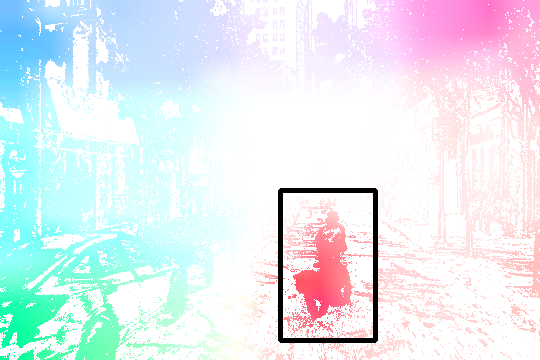}
    \end{subfigure}
    \hspace*{0.cm}   
    \begin{subfigure}[t]{.18\linewidth}
        \includegraphics[height=2.2cm]{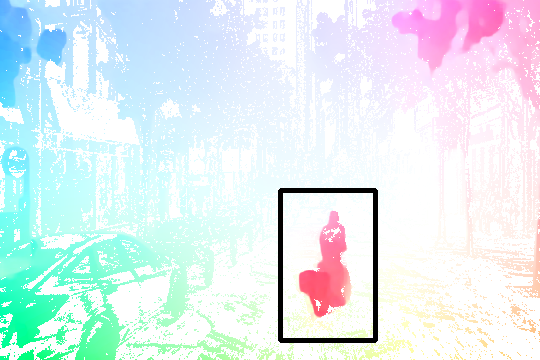}
    \end{subfigure}
    \hspace*{0.cm}   
    \begin{subfigure}[t]{.18\linewidth}
        \includegraphics[height=2.2cm]{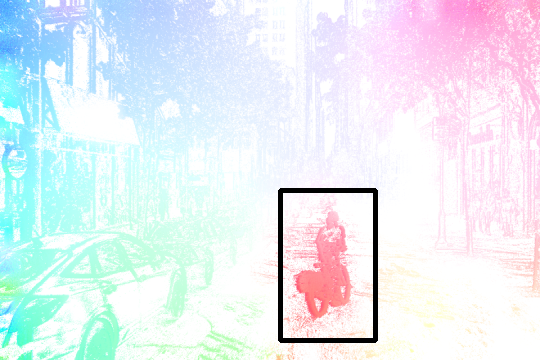}
    \end{subfigure}
    
    \hspace*{0.0cm}
    \raisebox{0.9cm}{\rotatebox{90}{\textbf{$t_4$}}}
    \begin{subfigure}[t]{.18\linewidth}
        \includegraphics[height=2.2cm]{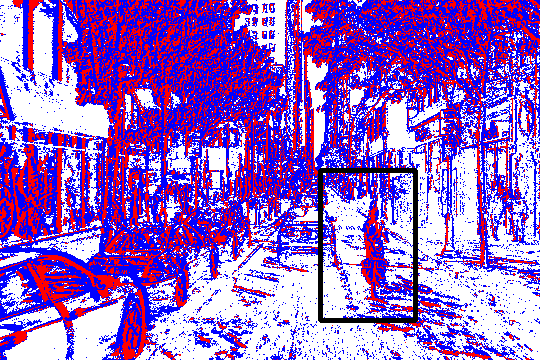}
        \caption{Events}
    \end{subfigure}
    \hspace*{0.cm}   
    \begin{subfigure}[t]{.18\linewidth}
        \includegraphics[height=2.2cm]{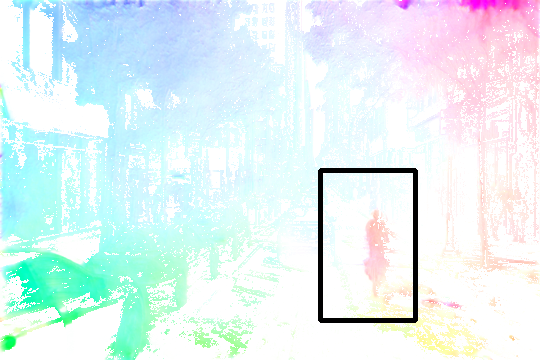}
        \caption{EV-FlowNet}
    \end{subfigure}
    \hspace*{0.cm}   
    \begin{subfigure}[t]{.18\linewidth}
        \includegraphics[height=2.2cm]{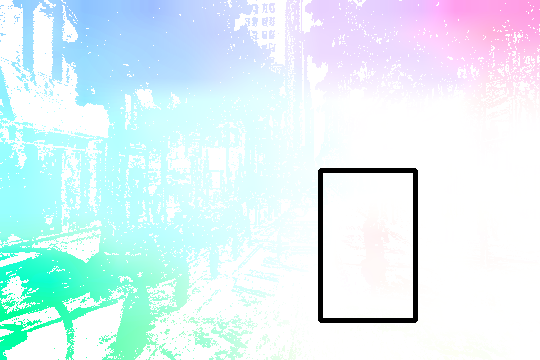}
        \caption{MultiCM}
    \end{subfigure}
    \hspace*{0.cm}   
    \begin{subfigure}[t]{.18\linewidth}
        \includegraphics[height=2.2cm]{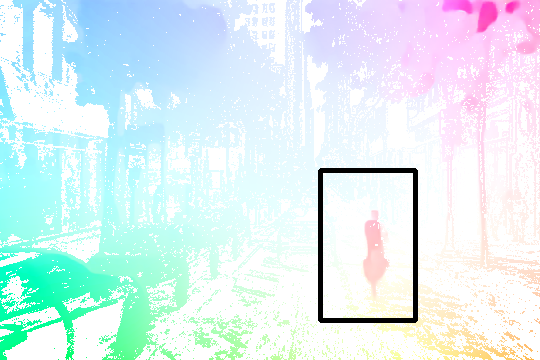}
        \caption{E-RAFT}
    \end{subfigure}
    \hspace*{0.cm}   
    \begin{subfigure}[t]{.18\linewidth}
        \begin{overpic}[height=2.2cm]{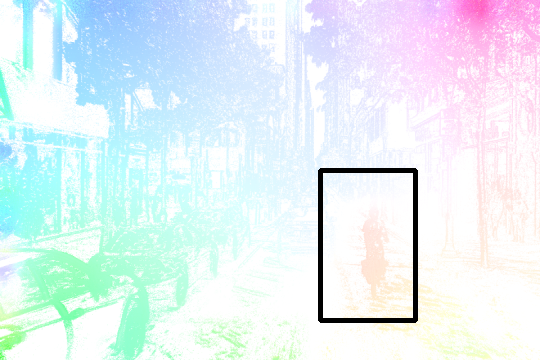}
            \put(84,0){%
                \includegraphics[width=0.15\linewidth]{figs/main_figs/color_wheel.png}
            }
        \end{overpic}
        \caption{Ours}
    \end{subfigure}
\caption{Qualitative comparison with state-of-the-art methods under ego-motion and independent object motions.
Test samples are from the sequence \textit{horse} of M3ED dataset. In these samples, the camera is moving while a cyclist crosses the field of view.}
\label{fig:ego_imo}
\end{figure*}

Fig.~\ref{fig:ego_imo} presents a qualitative comparison with EV-FlowNet~\cite{Zhu-RSS-18},  E-RAFT~\cite{Gehrig3dv2021} and MultiCM~\cite{shiba2022secrets} in a challenging scenario containing both ego-motion and independent object motion from the ME3D dataset. Our method is able to effectively handle the simultaneous presence of camera motion and dynamic objects throughout the temporal sequence. Our method estimates pixel motion directly from the spatio-temporal relationship of events and is insensitive to the source of motion. However, the borders between two objects with different flow directions are affected by the size of the spatial smoothing. The results suggest that with the default parameters sufficient object segmentation is observed.
Learning-based methods EV-FlowNet~\cite{Zhu-RSS-18} and E-RAFT~\cite{Gehrig3dv2021} also demonstrate the ability to cope with both ego-motion and independent object motion, while maintaining consistent results, and generate sharper estimation around the object boundaries. In contrast, MultiCM~\cite{shiba2022secrets} fails to correctly capture the independent object motion at timestamp $t_1$, leading to noticeable estimation errors. Overall, the evaluation indicate that the proposed method can effectively adapt to complex real-world scenarios involving multiple motion sources and maintain stable performance under challenging dynamic conditions as it does not require tuning of the batch parameter (as it does not use a batch) nor does it require training.

\begin{table*}[h]
    \caption{\textsc{Real-Time Performance Evaluation of Multiple Algorithms Across Different Datasets.}}

    \renewcommand\tabcolsep{2.3pt}
	\centering
    \scriptsize
    \resizebox{17.2cm}{!}{
    \begin{tabular}{c c c c c c c c c c c c c c c c}
    \cline{1 - 3}
    \toprule[1.1pt]
    
     &\multicolumn{2}{c}{Data sequence}

     &&&\multicolumn{1}{c}{ECD}
     &\multicolumn{1}{c}{MVSEC}
     &\multicolumn{1}{c}{DSEC}
     &\multicolumn{1}{c}{Object Sequence}
     &\multicolumn{1}{c}{M3ED}
    \\
    
    \hline
    &\multicolumn{2}{c}{Camera resolution} &&&$180\times240$ &$260\times346$ &$480\times640$ &$480\times640$ &$720\times1280$\\
    \hline
    
    &\multicolumn{2}{c}{Batch-Size Setting} &&&47ms &20$\sim$30ms &100ms &10ms &40ms\\
    \hline

    Type &&Method & Real-time &GPU & & &\multicolumn{1}{c}{Time factor\textuparrow}\\
    
    \hline    
    \multirow{4}*{B} 
    &&{EV-FlowNet\cite{Zhu-RSS-18}}&\usym{2717}&\usym{2713}  
    &\num{1602.4e-4}
    &\num{1102.6e-4}
    &\num{787.7e-4} 
    &\num{80.7e-4}
    &\num{1084.7e-4} \\

    &&{E-RAFT\cite{Gehrig3dv2021}}&\usym{2717}&\usym{2713}   
    & -
    & -  
    & - 
    &\num{246.1e-4}
    &\num{178.7e-4}\\

    &&{Brebion et al\cite{9662996}}&\usym{2713}&\usym{2713}    
    &\cellcolor{second}\textbf{8.0}
    &\cellcolor{second}\textbf{4.3} 
    &\cellcolor{second}\textbf{1.7}
    &\cellcolor{second}\textbf{1.1}
    &\cellcolor{second}\textbf{0.5}\\

    &&{MultiCM(w/o time aware)\cite{shiba2022secrets}}&\usym{2717}&\usym{2713}    
    & -
    &\num{4.9e-4} 
    &\num{1.4e-4}  
    &\num{0.1e-4}
    &\num{2.2e-4}\\
    \hline

    \multirow{3}*{E} 
    &&{Triplet matching\cite{10008035}}&\usym{2717} &\usym{2717}  
    &\num{121.4e-4}$^*$ 
    &\num{385.3e-4}$^*$  
    & - 
    &\num{38.3e-4}$^*$
    & -\\

    &&{Ours~(non-real-time)}&\usym{2717} &\usym{2717}  
    &\num{336.7e-4}
    &\num{536.5e-4}
    &\num{3.6e-4} 
    &\num{12.2e-4}
    &\num{0.4e-4}\\
    
    &&{Ours~(real-time)}&\usym{2713} &\usym{2717}  
    &\cellcolor{best}\textbf{1.7}
    &\cellcolor{best}\textbf{1.3} 
    &\cellcolor{best}\textbf{1.3} 
    &\cellcolor{best}\textbf{1.2}
    &\cellcolor{best}\textbf{1.0}\\

    \bottomrule[1.1pt]

    \end{tabular}}
    \\
    {\vspace{0.2cm}\justifying \noindent \footnotesize The time factor is defined as the ratio of processing time to the data sequence length (check Sec.~\ref{sec: runtime comparison against SOTA}). Larger time factor values indicate faster processing and better real-time performance. GPU: Nvidia GTX 1650Ti, CPU: Intel i7-10750H 2.6GHz. * Calculate from author reported runtime. Batch-size is used for batch-based algorithms but not for Triplet matching and Ours. \par}    
    \label{table:real_time_computaion}
\end{table*}

\subsection{Real-time Analysis}
\label{sec:test_real_time}
To perform the real-time analysis the Ours~(real-time) algorithm is compared to Ours~(non-real-time) and the accuracy is summarized in Table~\ref{table:real-time quantitative}. In most metrics Ours~(non-real-time) achieves slightly lower error, but the difference is often negligible and therefore has a worthwhile tradeoff to ensure real-time operation. Interestingly, Ours~(real-time) sometimes achieves a lower error, further indicating that the accuracy of the algorithms is not significant for the datasets tested. 

Ours~(real-time) builds the SAE with all events, but skips the triplet searching for some events due to insufficient compute available. Additionally, the rate at which the flow state is updated can be automatically reduced for the same reason.
Moreover, the Event-Driven and the Process-Driven pipelines are running in parallel.
In contrast, Ours~(non-real-time) runs the Event-Driven and the Process-Driven sequentially even if it introduces latency.

\subsubsection{Runtime comparison against SOTA} \label{sec: runtime comparison against SOTA}

Real-time performance comparisons are more challenging and not all algorithms are able to complete the evaluation with the event window setting mentioned above, e.g. $\sim$20/30~ms for MVSEC and 100~ms for DSEC. In this experiment, for reference, we compare Ours~(real-time), Ours~(non-real-time) with performance of several SOTA algorithms, chosen as they are representative among existing algorithms and could be implemented on identical hardware. All real-time experiments are made on a commercial laptop equipped with an Intel i7-10750H 2.6GHz CPU and an Nvidia GTX 1650Ti GPU.

Real-time performance is measured with the time factor, defined as the ratio of dataset sequence length to processing time. Computation runs in real time when the time factor is larger than 1.  The average time factor of different algorithms is reported in Table~\ref{table:real_time_computaion} and Fig.~\ref{MVSEC_T_AC}.
The time factor of Ours~(real-time) is greater than or equal to 1 for all testing sequences that run only on CPU. The event-by-event algorithm Triplet matching~\cite{10008035} only uses CPU but processing the sequence requires a duration dozens to hundreds of times longer than the length of the data sequence itself. Batch-based methods EV-FlowNet~\cite{Zhu-RSS-18}, E-RAFT~\cite{Gehrig3dv2021} and MultiCM method~\cite{shiba2022secrets}~(implemented in python) use the GPU, but still takes the process duration tens to thousands of times longer with respect to the sequence length. The time factor of each algorithm varies across the datasets due to differences in the number of events and event-window settings. MultiCM has the lowest time factor value among all compared algorithms, indicating the slowest processing speed, as it requires multiple optimisation iterations for each batch in the dataset. Brebion et al algorithm~\cite{9662996} has the largest time factor among all batch-based algorithms, and it is able to run in real-time on all testing dataset except for M3ED. It accumulates and converts events into inverse exponential distance maps, then estimates optical flow using a frame-based optical flow API. Its computational cost depends on the number of events, the resolutions of the distance map, and the batch size as the latter determines the distance map rate. M3ED dataset has a higher resolution and contains a larger number of events, consequently, optical flow estimation requires significantly more computation time.

Compared with Ours~(non-real-time),
our proposed real-time strategy is able to make our algorithm run in real-time, at the same time it balances estimation accuracy and low latency, maintaining the advantage of event-cameras. The real-time strategy makes our algorithm more practical as well as more widely applicable.

\subsection{Ablation Study}
\label{sec:ablation_study}
\begin{figure*}[t]
        \centering
        \includegraphics[width=0.89\linewidth]{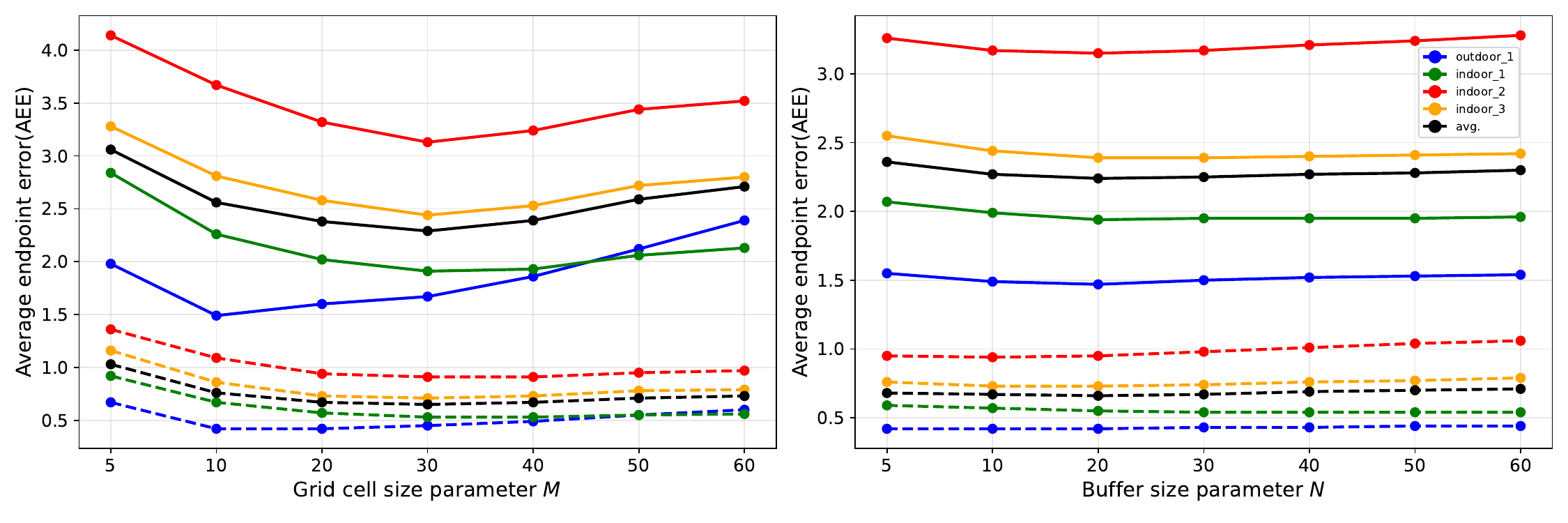}
    \caption{Sensitivity analysis of the grid cell~$M \times M$ and the buffer size~$N$.
    The grid cell size is set to 20 for all trials of buffer size~$N$ analysis, and the buffer size~$N$ is set to 10 for the grid size~$M$ analysis. The solid lines are for the 4-frame interval and the dash lines are for the 1-frame interval. The performance is evaluated using the Average Endpoint Error~(AEE).}
    \label{ablation:curve}
\end{figure*}

The ablation study evaluated the impact of the registration approximation, the mean vs. the median as an approximation, and the use of the SAE instead of the full spatio-temporal volume, with results reported in Table~\ref{table:ablation_multiple_settings}. In addition, the parameters for grid cell size ($M\times M$) and buffer size ($N$) were evaluated, and results are shown in Fig.~\ref{ablation:curve}. The ablation study was carried out on the MVSEC dataset and the AEE metric was used for the comparison.

The approximation of the registration achieved a close result to the full registration with minimal difference between Ours vs. w/o Approximation. 
The approximation achieved a lower error than the full registration on several data sequences. To calculate the approximation, the median of the x and y component were found separately and then recombined to produce the final flow vector. When performing the full registration, the vector error can be calculated taking both components together. Therefore, calculating from components may produce a more accurate flow. Additionally, the median approximation is more robust to outliers, which may also affect the full registration output. The approximations produced a $10\times$ faster compute time compared to the full registration algorithm.

Using the mean instead of the median consistently produced the highest error supporting the methodology proposed in this work as illustrated in Fig.~\ref{fig:mean_median}.

Despite the expectation that SAE would increase error as there are less events from which to find correct triplet matches, the error actually decreased when using SAE. A possible explanation is that the increased number of events within the spatio-temporal region also increases the false positive triplet matches by randomly aligned events. As the SAE method overwrites old events, new events produce a drastic change of timestamp, outside of matching criteria and therefore less opportunities of random events falling into the criteria can exist using the SAE.

As visualized in Fig.~\ref{ablation:curve}, a grid cell size overly small (5 $\times$ 5 pixels) or too large (60 $\times$ 60 pixels) produces high error, as the distributions are not well defined in such regions. On the MVSEC dataset a good trade off is seen with a grid cell size of 30 $\times$ 30 pixels on both 1-frame interval and 4-frame interval settings. However, grid cell size between 20 $\times$ 20 - 40 $\times$ 40  pixels all achieve relatively low error. A larger grid cell size can produce smooth flow but would then be less accurate in regions of discrete change in flow vectors, e.g. as produced by moving objects.

Triplet buffer size $N$ controls how many triplet samples are used for calculating the final flow in each grid cell. A large $N$ ensures that sufficient triplets are captured, resulting in stable flow estimation; however, it can introduce some small delay. A smaller $N$ allows the flow buffer to be updated more often, but the final flow can be more influenced by noise. However, Fig.~\ref{ablation:curve} shows that there exists only a small variance as $N$ increases with a value of 20 achieving the lowest average value for both 1-frame interval and 4-frame interval settings. Therefore, the greater consideration for $N$ should be given to process time requirements, as opposed to tuning for accuracy.

\begin{table}[h]
    \caption{\textsc{Ablation Study of Different Design Choices.}}

    \renewcommand\tabcolsep{2.3pt}
	\centering
    \scriptsize
    \begin{tabular}{c c c c c c c}
    \cline{1 - 3}
    \toprule[1.1pt]
  
    &Sequence &\multicolumn{1}{c}{outdoor\_1}&\multicolumn{1}{c}{indoor\_1}
    &\multicolumn{1}{c}{indoor\_2}
    &\multicolumn{1}{c}{indoor\_3}\\
    \multirow{1}{*}{1-frame interval} 
    \\

    \hline
  
    &\multicolumn{1}{c|}{w/o Approximation}
    &0.53 
    &0.63 
    &\cellcolor{best}\textbf{0.92} 
    &0.78 \\  

    &\multicolumn{1}{c|}{w/o Median (using Mean)}
    &0.70 
    &1.05 
    &1.31
    &1.14 \\

    &\multicolumn{1}{c|}{w/o SAE}
    &0.46
    &\cellcolor{best}\textbf{0.56} 
    &1.06 
    &0.84 \\

    &\multicolumn{1}{c|}{Ours} 
    &\cellcolor{best}\textbf{0.42}  
    & 0.57 
    & 0.94 
    &\cellcolor{best}\textbf{0.73} \\
    \hline

    \multirow{1}{*}{4-frame interval} & & &\\
    \hline
    &\multicolumn{1}{c|}{w/o Approximation}
    & 1.64
    & 2.12 
    &\cellcolor{best}\textbf{3.04}
    & 2.49 \\ 

    &\multicolumn{1}{c|}{w/o Median (using Mean)}
    &2.24 
    &3.26 
    &4.42
    &3.76 \\  

    &\multicolumn{1}{c|}{w/o SAE}
    & 1.70 &2.04  &3.47 &2.71 \\

    &\multicolumn{1}{c|}{Ours} 
    &\cellcolor{best}\textbf{1.49} 
    &\cellcolor{best}\textbf{1.99} 
    &3.17 
    &\cellcolor{best}\textbf{2.44} \\
    
    \bottomrule[1.1pt]
    \end{tabular}
    \label{table:ablation_multiple_settings}

     {\vspace{0.2cm}\justifying \noindent \footnotesize 
     Approximation, Median, Mean and SAE different strategies are evaluated in the ablation study.
     The same grid cell size parameter 20 and the event buffer size 10 are set for all tests. SAE is adopted for "Ours", "Mean" and "Median". Results are reported in terms of average endpoint error~(AEE), where lower values indicates better performance. \par}
\end{table}

\section{Limitations}
\begin{figure}[t]
  \centering
  \begin{subfigure}[t]{0.23\linewidth}
    \centering
    \includegraphics[width=\linewidth]{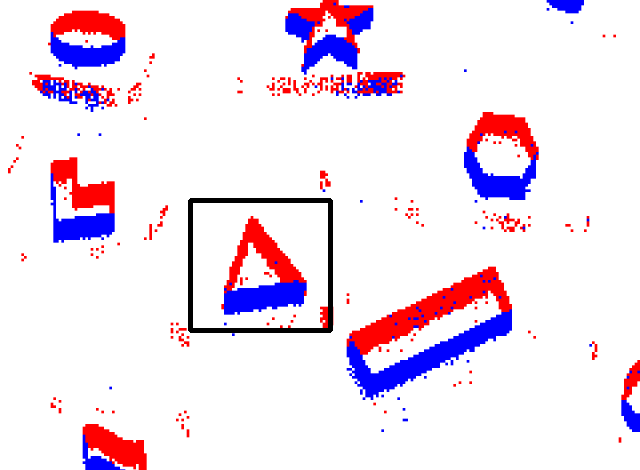}
    \caption{Events}
    \label{fig:raw_ev_ap}
  \end{subfigure}
  \begin{subfigure}[t]{0.23\linewidth}
    \centering
    \includegraphics[width=\linewidth]{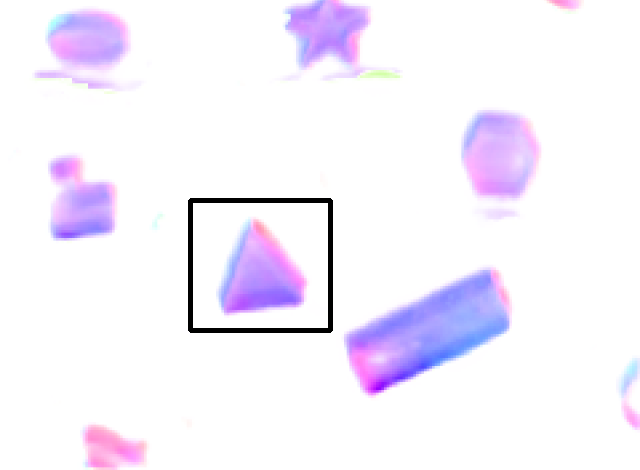}
    \caption{EV-FlowNet}
    \label{fig:gt}
  \end{subfigure}
  \begin{subfigure}[t]{0.23\linewidth}
    \centering \includegraphics[width=\linewidth]{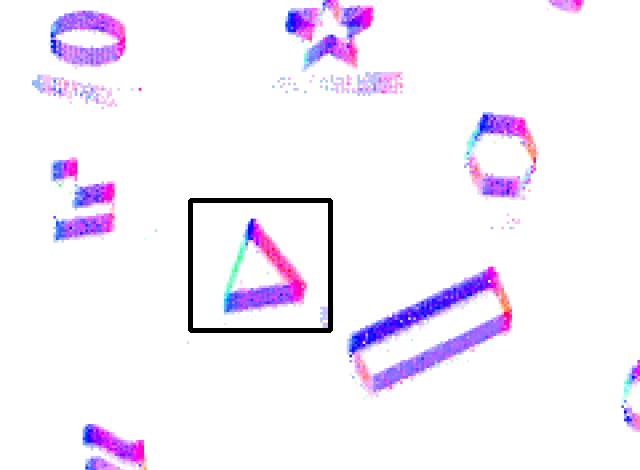}
    \caption{TM}
    \label{fig:raw}
  \end{subfigure}
    \begin{subfigure}[t]{0.23\linewidth}
        \centering
        \begin{overpic}[width=\linewidth]{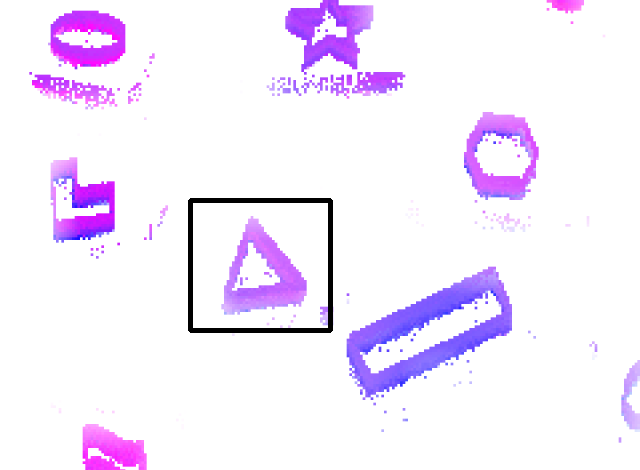}
            \put(90,0){%
                \includegraphics[width=0.15\linewidth]{figs/main_figs/color_wheel.png}
            }
        \end{overpic}
        \caption{Ours}
        \label{fig:op_estimate_ap}
    \end{subfigure}

 \vspace{6mm}
 \centering
  \raisebox{0.4cm}{\rotatebox{90}{\scriptsize{\centering\scalebox{1}{\textbf{Events}}}}}
  \begin{subfigure}[t]{0.23\linewidth}
    \centering
    \includegraphics[width=\linewidth]{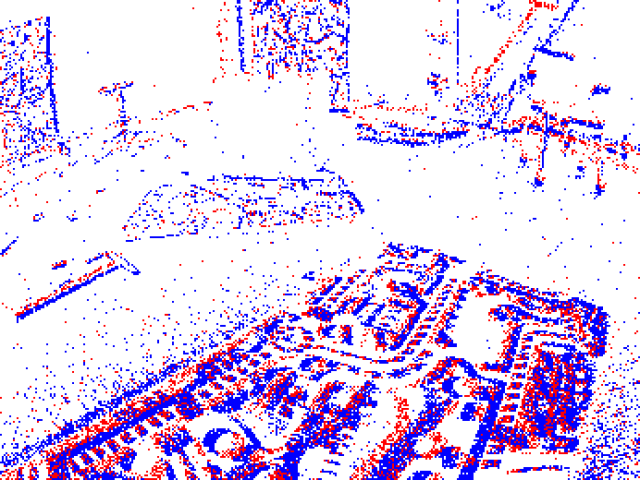}
    \label{fig:raw}
  \end{subfigure}
  \begin{subfigure}[t]{0.23\linewidth}
    \centering
    \includegraphics[width=\linewidth]{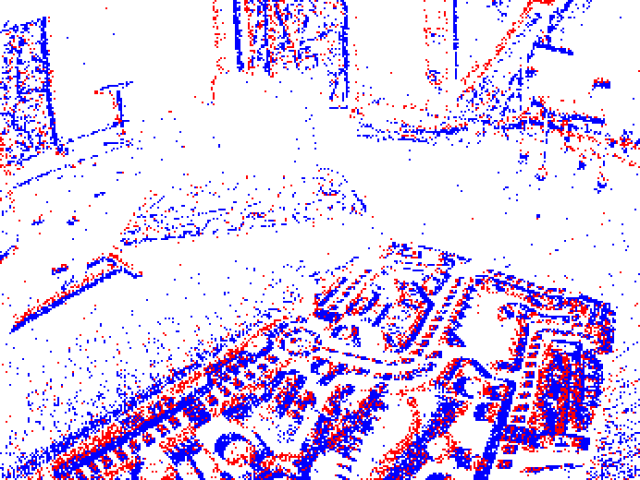}
    \label{fig:gt}
  \end{subfigure}
  \begin{subfigure}[t]{0.23\linewidth}
    \centering 
    \includegraphics[width=\linewidth]{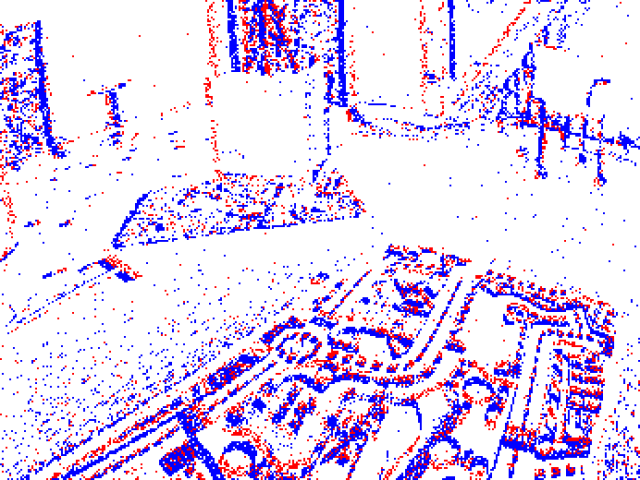}
    \label{fig:raw}
  \end{subfigure}
  \begin{subfigure}[t]{0.23\linewidth}
    \centering
    \includegraphics[width=\linewidth]{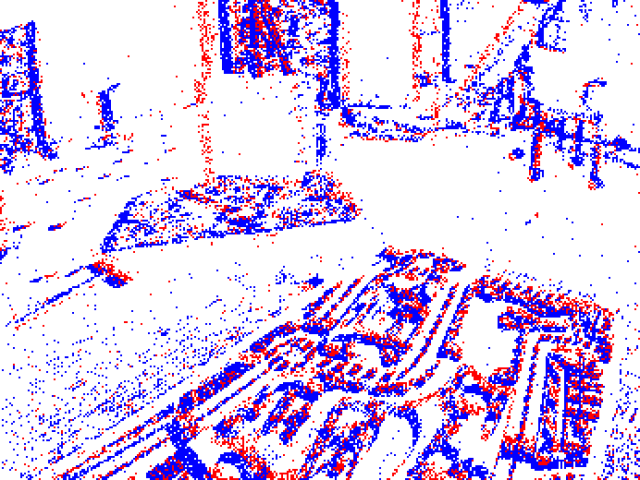}
    \label{fig:gt}
  \end{subfigure}
 \centering
  \raisebox{0.2cm}{\rotatebox{90}{\scriptsize{\centering\scalebox{1}{\textbf{Ground truth}}}}}
  \begin{subfigure}[t]{0.23\linewidth}
    \centering
    \includegraphics[width=\linewidth]{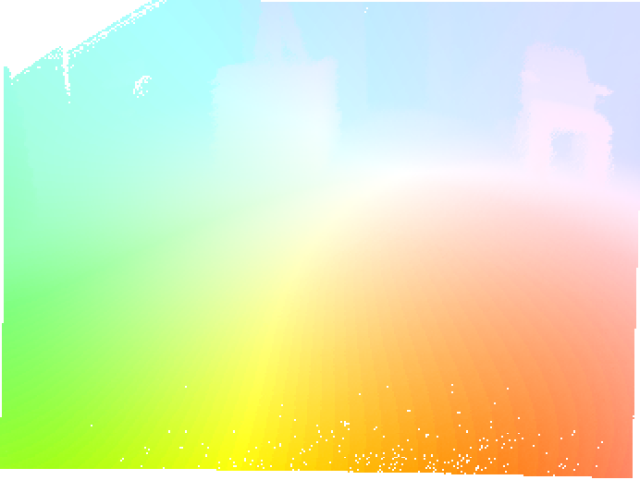}
    \label{fig:raw}
  \end{subfigure}
  \begin{subfigure}[t]{0.23\linewidth}
    \centering
    \includegraphics[width=\linewidth]{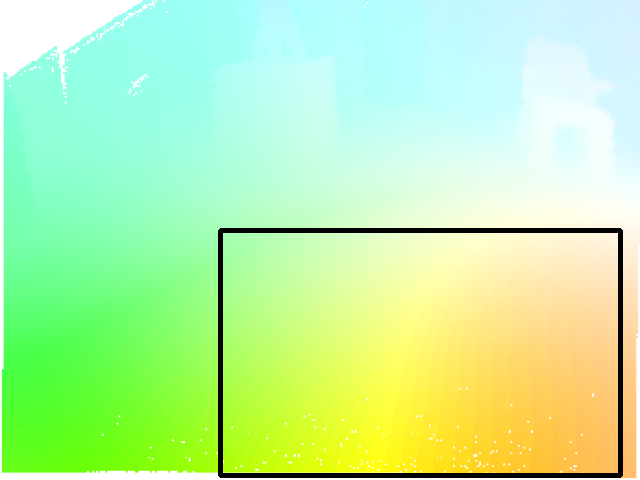}
    \label{fig:gt}
  \end{subfigure}
  \begin{subfigure}[t]{0.23\linewidth}
    \centering \includegraphics[width=\linewidth]{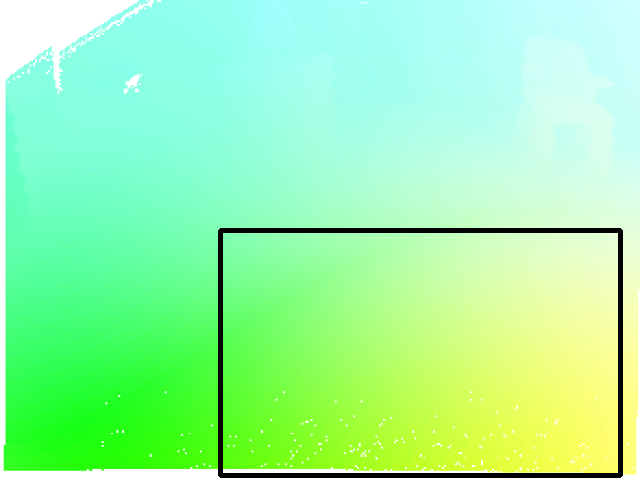}
    \label{fig:raw}
  \end{subfigure}
  \begin{subfigure}[t]{0.23\linewidth}
    \centering
    \includegraphics[width=\linewidth]{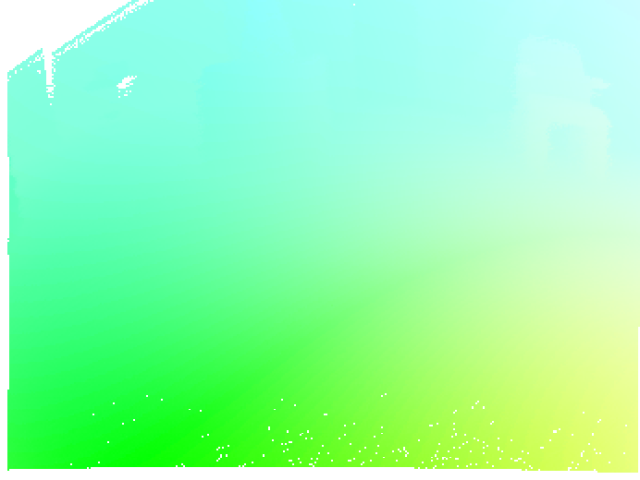}
    \label{fig:gt}
  \end{subfigure}
 \centering
  \raisebox{0.3cm}{\rotatebox{90}{\scriptsize{\centering\scalebox{1}{\textbf{Estimation}}}}}
  \begin{subfigure}[t]{0.23\linewidth}
    \centering
    \includegraphics[width=\linewidth]{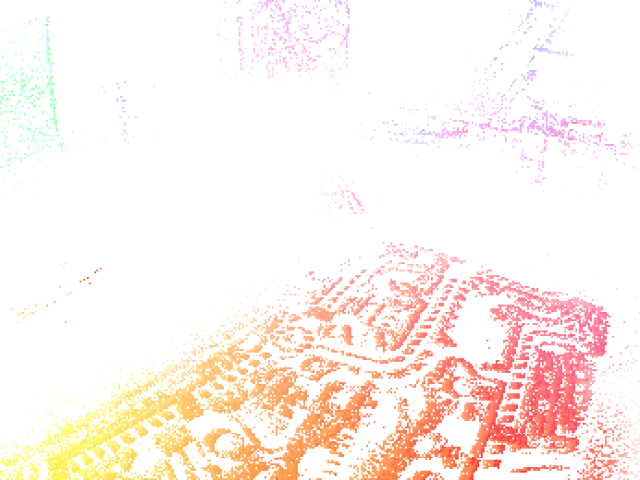}
    \caption{$t_1$}
    \label{fig:limitation_t1}
  \end{subfigure}
  \begin{subfigure}[t]{0.23\linewidth}
    \centering
    \includegraphics[width=\linewidth]{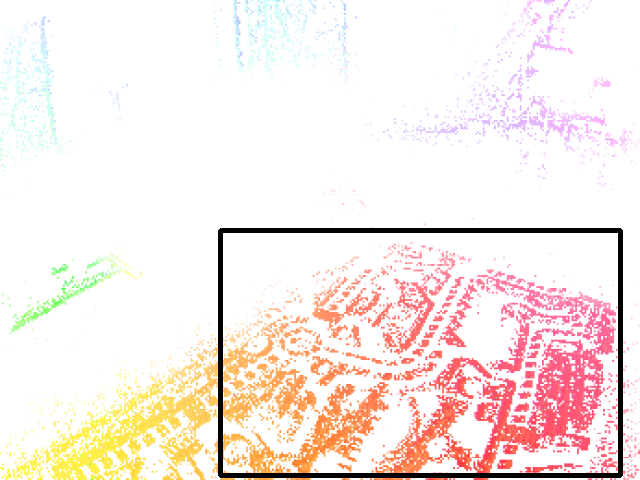}
    \caption{$t_2$}
    \label{fig:limitation_t2}
  \end{subfigure}
  \begin{subfigure}[t]{0.23\linewidth}
    \centering \includegraphics[width=\linewidth]{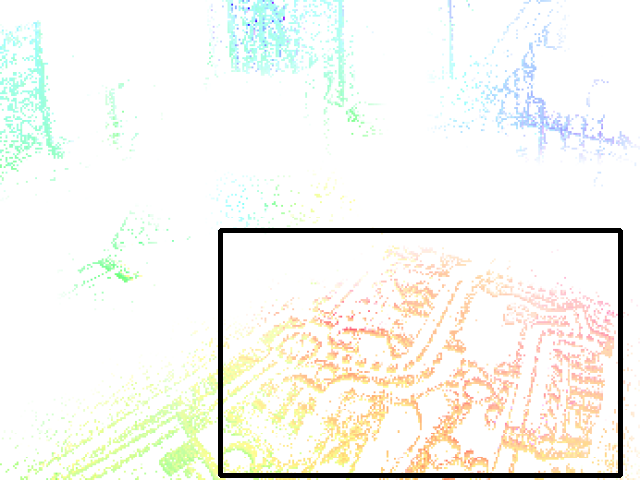}
    \caption{$t_3$}
    \label{fig:limitation_t3}
  \end{subfigure}
  \begin{subfigure}[t]{0.23\linewidth}
    \centering
    \includegraphics[width=\linewidth]{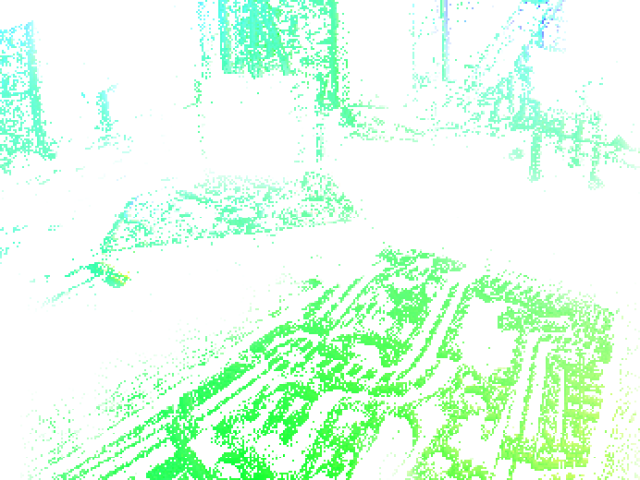}
    \caption{$t_4$}
    \label{fig:limitation_t4}
  \end{subfigure}
  \caption{(a)-(d) Aperture issue. One sample from the ECD dataset with vertical camera translation. Compared with EV-FlowNet and Triplet matching~(TM), our method mitigates the aperture problem more effectively. However, residual effects of the aperture problem are still visible. (e)-(h) Rapid changes in motion direction from indoor\_flying2 of MVSEC dataset. The estimation gradually adapts to the new motion pattern as more consistent event observations become available. Estimation errors can be observed during the transition period when the camera motion direction changes rapidly.}
  \label{fig:limitation}
\end{figure}

Despite achieving state-of-the-art results among event-by-event algorithms and performance comparable to batch-based methods, the proposed method still has several limitations.

One aspect relates to the motion assumption adopted during the triplet searching. The current formulation assumes locally linear velocity over short temporal intervals, which is reasonable for many scenarios. However, in the presence of rapid motion variations, such as acceleration, rotation, or non-rigid deformation, linear motion does not occur. Higher order modeling of motion may further improve the flow estimation accuracy.

In addition, due to the buffer integration, noticeable flow estimation errors occur when the camera or object undergoes abrupt motion speed or direction changes, Fig.~\ref{fig:limitation_t1}-\ref{fig:limitation_t4}. Since during the transition period event observations are not consistent within the buffer and therefore the flow calculation is unreliable.

Another aspect concerns the spatial search strategy. The current implementation constructs triplets within a predefined local neighborhood, which enables highly efficient event-by-event processing. Nevertheless, the use of a fixed search grid may introduce a certain degree of directional discretization. Future work could investigate adaptive neighborhoods, sub-pixel event localization, or continuous motion representations to achieve finer directional estimation while maintaining computational efficiency.

While the proposed method significantly alleviates the aperture problem, it does not completely eliminate its effects, as shown in Fig.~\ref{fig:raw_ev_ap}-\ref{fig:op_estimate_ap}.  When events are generated along elongated edges with limited local structures that have absolutely no information about true flow, the observations cannot uniquely determine the full motion vector. Incorporating multi-scale information or additional contextual cues may help alleviate this limitation and further improve flow estimation robustness.

\section{Discussion}
The aperture problem is a common issue with optical flow algorithms, in particular event-by-event optical flow algorithms, as they use local regions, which therefore constrain the  aperture to a small size. Our algorithm computes flow vectors from the distribution of flow vectors in a larger spatio-temporal region than the previous Triplet searching algorithm and achieves more robustness to the aperture problem. In addition, using the median of the distribution is more robust to biases towards longer edge length within the spatio-temporal region.

The evaluation of batches~(e.g. 1-frame interval and 4-frame interval) was performed to align results with previous state-of-the-art experiments. However, event-by-event algorithms do not require batch to produce flow estimates and evaluating them as such gave our algorithm a disadvantage. However, the standard to compare in this manner was respected to allow a comparison, until more algorithms can produce a real-time, event-by-event output.

\section{Conclusion}
We proposed a method for event-based optical flow estimation using an event-by-event approach in order to maintain low latency in the pipeline and fully take advantage of event-based cameras. We introduced computational acceleration techniques, as well as a technique for reducing the computational scaling coming from processing an increased number of events, such that a guaranteed real-time implementation was realized. The method achieved state-of-the-art performance compared to existing event-by-event algorithms and achieved comparable performance to batch-based algorithms, which inherently have a higher latency. Results were consistent across MVSEC, DSEC, ECD, and M3ED datasets as well as a novel object motion dataset.

Our algorithm uses an event-registration technique that rejects observed optical flow vectors that are inconsistent within a spatial-temporal region. We demonstrate that taking the median of the distribution of flow vectors over a larger spatio-temporal area, and computing flow of a SAE, results in a lightweight algorithm that can be further enhanced with guaranteed real-time methods.

A real-time optical flow algorithm with microsecond latency opens up the use of optical flow for high-frequency motion estimation. For example such an optical flow algorithm could be used to estimate object motion hundreds of times between absolute pose estimations provided by low-frequency neural networks. Additionally, lightweight algorithms that do not require GPUs have strong potential in reducing energy consumption of devices like mobile robot or wearables devices.

\ifCLASSOPTIONcompsoc
  \section*{Acknowledgments}
\else
  \section*{Acknowledgment}
\fi

We thank Dr. Nicola Piga for useful discussions. 



\bibliographystyle{IEEEtran}
\bibliography{main}

@String(CVPR  = {IEEE Conf. Comput. Vis. Pattern Recog.})

@String(AAAI  = {AAAI})

@String(CVPR  = {CVPR})

@inproceedings{lucas1981iterative,
author = {Lucas, Bruce D. and Kanade, Takeo},
title = {An iterative image registration technique with an application to stereo vision},
booktitle = {Proceedings of the 7th International Joint Conference on Artificial Intelligence - Volume 2},
pages = {674–679},
year = {1981}
}

@INPROCEEDINGS{Zhu-RSS-18, 
    AUTHOR    = {Alex Zhu AND Liangzhe Yuan AND Kenneth Chaney AND Kostas Daniilidis}, 
    TITLE     = {EV-FlowNet: Self-Supervised Optical Flow Estimation for Event-based Cameras}, 
    BOOKTITLE = {Proceedings of Robotics: Science and Systems}, 
    YEAR      = {2018}, 
    ADDRESS   = {Pittsburgh, Pennsylvania}, 
    MONTH     = {June}, 
    pages={1-9},
    DOI       = {10.15607/RSS.2018.XIV.062} 
}

@ARTICLE{gallego2020event,
  author={Gallego, Guillermo and Delbrück, Tobi and Orchard, Garrick and Bartolozzi, Chiara and Taba, Brian and Censi, Andrea and Leutenegger, Stefan and Davison, Andrew J. and Conradt, Jörg and Daniilidis, Kostas and Scaramuzza, Davide},
  journal={IEEE Transactions on Pattern Analysis and Machine Intelligence}, 
  title={Event-based Vision: A Survey}, 
  year={2022},
  volume={44},
  number={1},
  pages={154-180},
  doi={10.1109/TPAMI.2020.3008413}
}

@ARTICLE{6589170,
  author={Benosman, Ryad and Clercq, Charles and Lagorce, Xavier and Ieng, Sio-Hoi and Bartolozzi, Chiara},
  journal={IEEE Transactions on Neural Networks and Learning Systems}, 
  title={Event-Based Visual Flow}, 
  year={2014},
  volume={25},
  number={2},
  pages={407-417},
  doi={10.1109/TNNLS.2013.2273537}
}

@ARTICLE{9144436,
  author={Akolkar, Himanshu and Ieng, Sio-Hoi and Benosman, Ryad},
  journal={IEEE Transactions on Pattern Analysis and Machine Intelligence}, 
  title={Real-Time High Speed Motion Prediction Using Fast Aperture-Robust Event-Driven Visual Flow}, 
  year={2022},
  volume={44},
  number={1},
  pages={361-372},
  doi={10.1109/TPAMI.2020.3010468}
}

@article{nagata2021optical,
  title={Optical Flow Estimation by Matching Time Surface with Event-based Cameras},
  author={Nagata, Jun and Sekikawa, Yusuke and Aoki, Yoshimitsu},
  journal={Sensors},
  volume={21},
  number={4},
  pages={1150},
  year={2021},
  publisher={MDPI}
}

@ARTICLE{10008035,
  author={Shiba, Shintaro and Aoki, Yoshimitsu and Gallego, Guillermo},
  journal={IEEE Signal Processing Letters}, 
  title={Fast Event-based Optical Flow Estimation by Triplet Matching}, 
  year={2022},
  volume={29},
  number={},
  pages={2712-2716},
  doi={10.1109/LSP.2023.3234800}
}

@INPROCEEDINGS{Gallego_2018_CVPR,
  author={Gallego, Guillermo and Rebecq, Henri and Scaramuzza, Davide},
  booktitle={IEEE/CVF Conference on Computer Vision and Pattern Recognition}, 
  title={A Unifying Contrast Maximization Framework for Event Cameras, with Applications to Motion, Depth, and Optical Flow Estimation}, 
  year={2018},
  volume={},
  number={},
  pages={3867-3876},
  doi={10.1109/CVPR.2018.00407}
}

@ARTICLE{8660483,
  author={Paredes-Vallés, Federico and Scheper, Kirk Y. W. and de Croon, Guido C. H. E.},
  journal={IEEE Transactions on Pattern Analysis and Machine Intelligence}, 
  title={Unsupervised Learning of a Hierarchical Spiking Neural Network for Optical Flow Estimation: From Events to Global Motion Perception}, 
  year={2020},
  volume={42},
  number={8},
  pages={2051-2064},
  doi={10.1109/TPAMI.2019.2903179}
}

@INPROCEEDINGS{9635975,
  author={Chaney, Kenneth and Panagopoulou, Artemis and Lee, Chankyu and Roy, Kaushik and Daniilidis, Kostas},
  booktitle={2021 IEEE/RSJ International Conference on Intelligent Robots and Systems (IROS)}, 
  title={Self-Supervised Optical Flow with Spiking Neural Networks and Event Based Cameras}, 
  year={2021},
  volume={},
  number={},
  pages={5892-5899},
  doi={10.1109/IROS51168.2021.9635975}
}

@inproceedings{ding2022spatio,
  title={Spatio-temporal Recurrent Networks for Event-based Optical Flow Estimation},
  author={Ding, Ziluo and Zhao, Rui and Zhang, Jiyuan and Gao, Tianxiao and Xiong, Ruiqin and Yu, Zhaofei and Huang, Tiejun},
  booktitle={Proceedings of the AAAI Conference on Artificial Intelligence},
  volume={36},
  number={1},
  pages={525--533},
  year={2022}
}

@inproceedings{lee2020spike,
  title={Spike-flownet: Event-based Optical Flow Estimation with Energy-Efficient Hybrid Neural Networks},
  author={Lee, Chankyu and Kosta, Adarsh Kumar and Zhu, Alex Zihao and Chaney, Kenneth and Daniilidis, Kostas and Roy, Kaushik},
  booktitle={European Conference on Computer Vision},
  pages={366--382},
  year={2020},
  organization={Springer}
}

@ARTICLE{Gehrig21ral,
  author={Gehrig, Mathias and Aarents, Willem and Gehrig, Daniel and Scaramuzza, Davide},
  journal={IEEE Robotics and Automation Letters}, 
  title={DSEC: A Stereo Event Camera Dataset for Driving Scenarios}, 
  year={2021},
  volume={6},
  number={3},
  pages={4947-4954},
  doi={10.1109/LRA.2021.3068942}
  }

@INPROCEEDINGS{7989517,
  author={Zhu, Alex Zihao and Atanasov, Nikolay and Daniilidis, Kostas},
  booktitle={2017 IEEE International Conference on Robotics and Automation (ICRA)}, 
  title={Event-based Feature Tracking with Probabilistic Data Association}, 
  year={2017},
  volume={},
  number={},
  pages={4465-4470},
  doi={10.1109/ICRA.2017.7989517}
}

@ARTICLE{9064948,
  author={Almatrafi, Mohammed and Baldwin, Raymond and Aizawa, Kiyoharu and Hirakawa, Keigo},
  journal={IEEE Transactions on Pattern Analysis and Machine Intelligence}, 
  title={Distance Surface for Event-Based Optical Flow}, 
  year={2020},
  volume={42},
  number={7},
  pages={1547-1556},
  doi={10.1109/TPAMI.2020.2986748}
}

@ARTICLE{9662996,
  author={Brebion, Vincent and Moreau, Julien and Davoine, Franck},
  journal={IEEE Transactions on Intelligent Transportation Systems}, 
  title={Real-Time Optical Flow for Vehicular Perception With Low- and High-Resolution Event Cameras}, 
  year={2022},
  volume={23},
  number={9},
  pages={15066-15078},
  doi={10.1109/TITS.2021.3136358}
}

@inproceedings{zhu2019unsupervised,
  title={Unsupervised Event-based Learning of Optical Flow, Depth, and Egomotion},
  author={Zhu, Alex Zihao and Yuan, Liangzhe and Chaney, Kenneth and Daniilidis, Kostas},
  booktitle={Proceedings of the IEEE/CVF Conference on Computer Vision and Pattern Recognition},
  pages={989--997},
  year={2019}
}

@article{hagenaars2021self,
  title={Self-Supervised Learning of Event-Based Optical Flow with Spiking Neural Networks},
  author={Hagenaars, Jesse and Paredes-Vall{\'e}s, Federico and De Croon, Guido},
  journal={Advances in Neural Information Processing Systems},
  volume={34},
  pages={7167--7179},
  year={2021}
}

@inproceedings{paredes2021back,
  title={Back to Event Basics: Self-Supervised Learning of Image Reconstruction for Event Cameras via Photometric Constancy},
  author={Paredes-Vall{\'e}s, Federico and de Croon, Guido CHE},
  booktitle={Proceedings of the IEEE/CVF Conference on Computer Vision and Pattern Recognition},
  pages={3446--3455},
  year={2021}
}

@InProceedings{Gehrig3dv2021,
  author = {Mathias Gehrig and Mario Millh\"ausler and Daniel Gehrig and Davide Scaramuzza},
  title = {E-RAFT: Dense Optical Flow from Event Cameras},
  booktitle = {International Conference on 3D Vision (3DV)},
  year = {2021}
}

@ARTICLE{shiba2022secrets,
  author={Shiba, Shintaro and Klose, Yannick and Aoki, Yoshimitsu and Gallego, Guillermo},
  journal={IEEE Transactions on Pattern Analysis and Machine Intelligence}, 
  title={Secrets of Event-Based Optical Flow, Depth and Ego-Motion Estimation by Contrast Maximization}, 
  year={2024},
  volume={46},
  number={12},
  pages={7742-7759},
  doi={10.1109/TPAMI.2024.3396116}}

@inproceedings{nagata2023tangentially,
  title={Tangentially Elongated Gaussian Belief Propagation for Event-Based Incremental Optical Flow Estimation},
  author={Nagata, Jun and Sekikawa, Yusuke},
  booktitle={Proceedings of the IEEE/CVF Conference on Computer Vision and Pattern Recognition},
  pages={21940--21949},
  year={2023}
}

@article{calli2015benchmarking,
  author={Calli, Berk and Walsman, Aaron and Singh, Arjun and Srinivasa, Siddhartha and Abbeel, Pieter and Dollar, Aaron M.},
  journal={IEEE Robotics \& Automation Magazine}, 
  title={Benchmarking in Manipulation Research: Using the Yale-CMU-Berkeley Object and Model Set}, 
  year={2015},
  volume={22},
  number={3},
  pages={36-52},
  doi={10.1109/MRA.2015.2448951}}

@article{zhu2018multivehicle,
  title={The Multivehicle Stereo Event Camera Dataset: An Event Camera Dataset for 3D Perception},
  author={Zhu, Alex Zihao and Thakur, Dinesh and {\"O}zaslan, Tolga and Pfrommer, Bernd and Kumar, Vijay and Daniilidis, Kostas},
  journal={IEEE Robotics and Automation Letters},
  volume={3},
  number={3},
  pages={2032--2039},
  year={2018},
  publisher={IEEE}
}

@inproceedings{liu2020globally,
  title={Globally Optimal Contrast Maximisation for Event-based Motion Estimation},
  author={Liu, Daqi and Parra, Alvaro and Chin, Tat-Jun},
  booktitle={Proceedings of the IEEE/CVF Conference on Computer Vision and Pattern Recognition},
  pages={6349--6358},
  year={2020},
  doi={10.1109/CVPR42600.2020.00638}
}

@InProceedings{ronneberger2015u,
author="Ronneberger, Olaf
and Fischer, Philipp
and Brox, Thomas",
title="U-Net: Convolutional Networks for Biomedical Image Segmentation",
booktitle="Medical Image Computing and Computer-Assisted Intervention (MICCAI)",
year="2015",
publisher="Springer",
pages="234--241",
}

@INPROCEEDINGS{ye2020unsupervised,
  author={Ye, Chengxi and Mitrokhin, Anton and Fermüller, Cornelia and Yorke, James A. and Aloimonos, Yiannis},
  booktitle={2020 IEEE/RSJ International Conference on Intelligent Robots and Systems (IROS)}, 
  title={Unsupervised Learning of Dense Optical Flow, Depth and Egomotion with Event-Based Sensors}, 
  year={2020},
  volume={},
  number={},
  pages={5831-5838},
  doi={10.1109/IROS45743.2020.9341224}
}

@inproceedings{teed2020raft,
  title={RAFT: Recurrent All-Pairs Field Transforms for Optical Flow},
  author={Teed, Zachary and Deng, Jia},
  booktitle={European Conference on Computer Vision},
  pages={402--419},
  year={2020},
  organization={Springer}
}

@article{liu2023tma,
  title={TMA: Temporal Motion Aggregation for Event-based Optical Flow},
  author={Liu, Haotian and Chen, Guang and Qu, Sanqing and Zhang, Yanping and Li, Zhijun and Knoll, Alois and Jiang, Changjun},
  journal={arXiv preprint arXiv:2303.11629},
  year={2023}
}

@article{benosman2012asynchronous,
  title={Asynchronous Frameless Event-based Optical Flow},
  author={Benosman, Ryad and Ieng, Sio-Hoi and Clercq, Charles and Bartolozzi, Chiara and Srinivasan, Mandyam},
  journal={Neural Networks},
  volume={27},
  pages={32--37},
  year={2012},
  publisher={Elsevier}
}

@article{brosch2015event,
  title={On Event-based Optical Flow Detection},
  author={Brosch, Tobias and Tschechne, Stephan and Neumann, Heiko},
  journal={Frontiers in Neuroscience},
  volume={9},
  number={137},
  year={2015},
  DOI={10.3389/fnins.2015.00137},
  publisher={Frontiers Media SA}
}

@inproceedings{kosta2023adaptive,
  title={Adaptive-Spikenet: Event-based Optical Flow Estimation Using Spiking Neural Networks with Learnable Neuronal Dynamics},
  author={Kosta, Adarsh Kumar and Roy, Kaushik},
  booktitle={2023 IEEE International Conference on Robotics and Automation (ICRA)},
  pages={6021--6027},
  year={2023},
  organization={IEEE}
}

@article{li2009new,
  author  = {Li, Yingying and Osher, Stanley},
  title   = {A new median formula with applications to {PDE} based denoising},
  journal = {Communications in Mathematical Sciences},
  volume  = {7},
  number  = {3},
  pages   = {741--753},
  year    = {2009},
  doi     = {10.4310/CMS.2009.v7.n3.a11}
}

@article{omeiza2021explanations,
  title={Explanations in Autonomous Driving: A Survey},
  author={Omeiza, Daniel and Webb, Helena and Jirotka, Marina and Kunze, Lars},
  journal={IEEE Transactions on Intelligent Transportation Systems},
  volume={23},
  number={8},
  pages={10142--10162},
  year={2021},
  publisher={IEEE}
}

@ARTICLE{9129849,
  author={Chen, Guang and Cao, Hu and Conradt, Jorg and Tang, Huajin and Rohrbein, Florian and Knoll, Alois},
  journal={IEEE Signal Processing Magazine}, 
  title={Event-Based Neuromorphic Vision for Autonomous Driving: A Paradigm Shift for Bio-Inspired Visual Sensing and Perception}, 
  year={2020},
  volume={37},
  number={4},
  pages={34-49},
  doi={10.1109/MSP.2020.2985815}}

@article{guilluy2021video,
  title={Video stabilization: Overview, challenges and perspectives},
  author={Guilluy, Wilko and Oudre, Laurent and Beghdadi, Azeddine},
  journal={Signal Processing: Image Communication},
  volume={90},
  pages={116015},
  year={2021},
  publisher={Elsevier}
}

@ARTICLE{9271895,
  author={Ramachandra, Bharathkumar and Jones, Michael J. and Vatsavai, Ranga Raju},
  journal={IEEE Transactions on Pattern Analysis and Machine Intelligence}, 
  title={A Survey of Single-Scene Video Anomaly Detection}, 
  year={2022},
  volume={44},
  number={5},
  pages={2293-2312},
  doi={10.1109/TPAMI.2020.3040591}}

@article{fischer2022many,
  title={How many events do you need? Event-based visual place recognition using sparse but varying pixels},
  author={Fischer, Tobias and Milford, Michael},
  journal={IEEE Robotics and Automation Letters},
  volume={7},
  number={4},
  pages={12275--12282},
  year={2022},
  publisher={IEEE}
}

@article{gehrig2022high,
  title={Are high-resolution event cameras really needed?},
  author={Gehrig, Daniel and Scaramuzza, Davide},
  journal={arXiv preprint arXiv:2203.14672},
  year={2022}
}

@article{glover2021luvharris,
  title={luvharris: A practical corner detector for event-cameras},
  author={Glover, Arren and Dinale, Aiko and Rosa, Leandro De Souza and Bamford, Simeon and Bartolozzi, Chiara},
  journal={IEEE Transactions on Pattern Analysis and Machine Intelligence},
  volume={44},
  number={12},
  pages={10087--10098},
  year={2021},
  publisher={IEEE}
}

@article{dodge1999multivariate,
  title={Multivariate L1 mean},
  author={Dodge, Yadolah and Rousson, Valentin},
  journal={Metrika},
  volume={49},
  pages={127--134},
  year={1999},
  publisher={Springer}
}

@inproceedings{rebecq2018esim,
  title={Esim: an open event camera simulator},
  author={Rebecq, Henri and Gehrig, Daniel and Scaramuzza, Davide},
  booktitle={Conference on Robot Learning},
  pages={969--982},
  volume= {87},
  series = {Proceedings of Machine Learning Research},
  year={2018},
}

@article{stumpp2022harms,
  title={Harms: A hardware acceleration architecture for real-time event-based optical flow},
  author={Stumpp, Daniel C and Akolkar, Himanshu and George, Alan D and Benosman, Ryad B},
  journal={IEEE Access},
  volume={10},
  pages={58181--58198},
  year={2022},
  publisher={IEEE}
}

@article{mueggler2017event,
  title={The event-camera dataset and simulator: Event-based data for pose estimation, visual odometry, and SLAM},
  author={Mueggler, Elias and Rebecq, Henri and Gallego, Guillermo and Delbruck, Tobi and Scaramuzza, Davide},
  journal={The International Journal of Robotics Research},
  volume={36},
  number={2},
  pages={142--149},
  year={2017},
  publisher={SAGE Publications Sage UK: London, England}
}

@InProceedings{Chaney_2023_CVPR,
    author    = {Chaney, Kenneth and Cladera, Fernando and Wang, Ziyun and Bisulco, Anthony and Hsieh, M. Ani and Korpela, Christopher and Kumar, Vijay and Taylor, Camillo J. and Daniilidis, Kostas},
    title     = {M3ED: Multi-Robot, Multi-Sensor, Multi-Environment Event Dataset},
    booktitle = {Proceedings of the IEEE/CVF Conference on Computer Vision and Pattern Recognition (CVPR) Workshops},
    month     = {June},
    year      = {2023},
    pages     = {4015-4022}
}

@ARTICLE{9268109,
  author={Zhu, Qingpeng and Triesch, Jochen and Shi, Bertram E.},
  journal={IEEE Journal on Emerging and Selected Topics in Circuits and Systems}, 
  title={{A}n {E}vent-by-{E}vent {A}pproach for {V}elocity {E}stimation and {O}bject {T}racking {W}ith an {A}ctive {E}vent {C}amera}, 
  year={2020},
  volume={10},
  number={4},
  pages={557-566},
  doi={10.1109/JETCAS.2020.3040329}}

\begin{IEEEbiography}[{\includegraphics[width=1in,height=1.25in,clip,keepaspectratio]{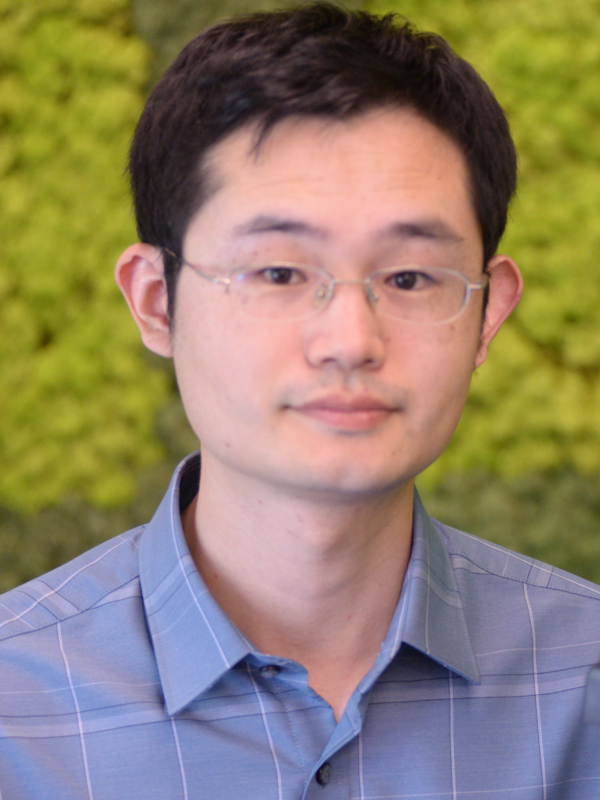}}]{Zhichao Li}
is currently working toward Ph.D. degree as part of the national Ph.D. program in Robotics and Intelligent Machines. He is with Event-Driven Perception for Robotics group, Humanoid Sensing and 
Perception group, Istituto Italiano di Tecnologia, Genoa, Italy, and University of Genoa, Genoa, Italy. His research 
interests include computer vision, robotics, and pattern recognition.

\end{IEEEbiography}

\begin{IEEEbiography}[{\includegraphics[width=1in,height=1.25in,clip,keepaspectratio]{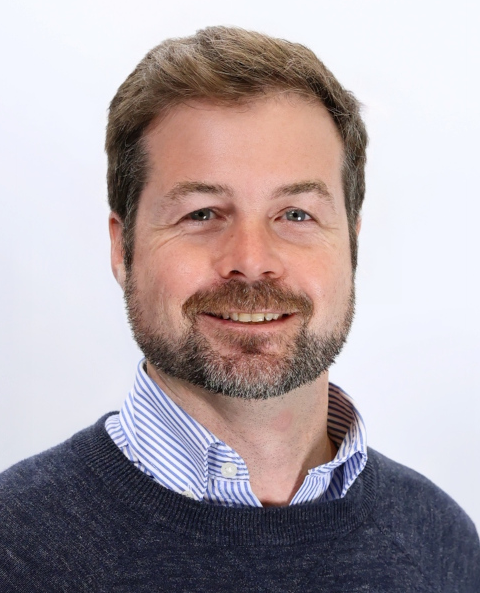}}]{Arren Glover}
 is a Technologist in the Event Driven Perception for Robotics research line (www.edpr.iit.it) at the Italian Institute of Technology. He obtained a Bachelors in Mechatronic Engineering (Honours) from the University of Queensland, Australia, and a Ph.D. in developmental robotics and on-line learning from the Queensland University of Technology, Australia. His interest is in real-time and online robotics with neuromorphic vision, exploiting neuromorphic technologies in robotics and healthcare, including the APRIL and VOJEXT EU Horizon 2020 projects. He has contributed to the event-driven community through open-source algorithms and workshop organisation. 

\end{IEEEbiography}

\begin{IEEEbiography}[{\includegraphics[width=1in,height=1.25in,clip,keepaspectratio]{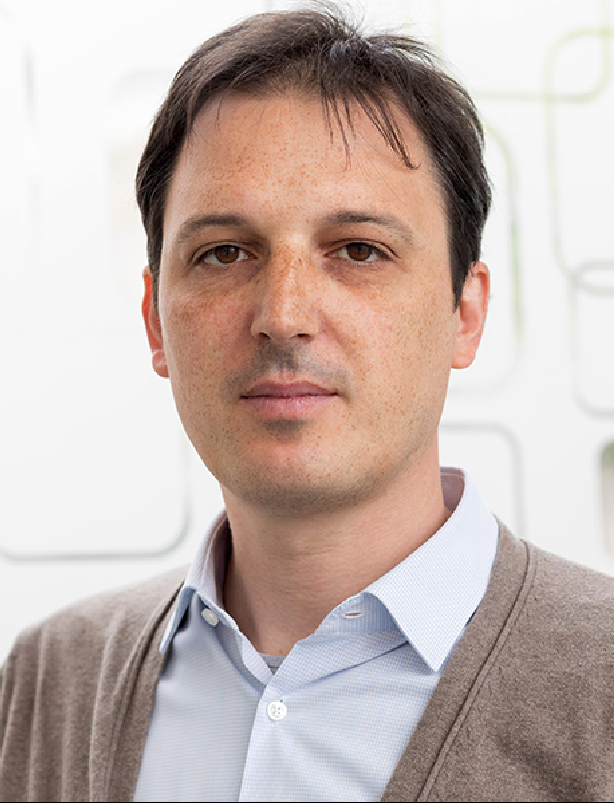}}]{Lorenzo Natale}
is a Tenured Senior Researcher at the Italian Institute of Technology and coordinator of the Center for Robotics and Intelligent Systems. He holds a degree in Electronic Engineering (with honors) and a Ph.D. in Robotics from the University of Genoa. He has been a postdoctoral researcher at MIT CSAIL, an invited professor at the University of Genova, and a visiting professor at the University of Manchester.

He played a central role in the development of the iCub platform its software architecture, and the YARP middleware. His research spans vision, tactile sensing, and robotics software architectures. He was PI in several EU-funded projects, and he is currently coordinator of the Horizon Europe project CONVINCE.

Lorenzo served as General Chair of IEEE ARSO 2018, Program Chair of ICDL-Epirob 2014 and HAI 2017, and as an Associate Editor for IEEE Transactions on Robotics and IEEE Robotics and Automation Letters. He is also Specialty Chief Editor for the Humanoid Robotics Section of Frontiers in Robotics and AI. He is core faculty of the ELLIS Genoa Unit and an Ellis Fellow. 

\end{IEEEbiography}

\begin{IEEEbiography}[{\includegraphics[width=1in,height=1.25in,clip,keepaspectratio]{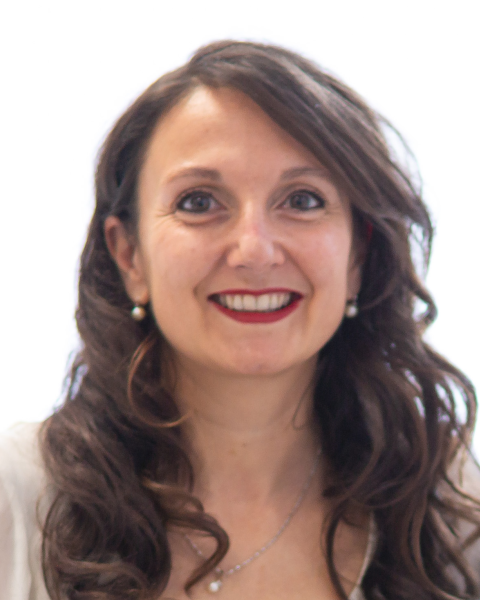}}]{Chiara Bartolozzi}
is senior researcher tenured at the Istituto Italiano di Tecnologia. She earned a degree in Engineering (with honors) at University of Genova (Italy) and a Ph.D. in Neuroinformatics at ETH Zurich. She is leads the Event Driven Perception for Robotics group (www.edpr.iit.it), working on the application of the neuromorphic engineering approach to the design of sensors and algorithms for robotic perception. 
She is an IEEE member of the CAS and RAS societies, chair of WiCAS committee, former chair of NSATC. In 2020, she was general chair of "AICAS2020", on Circuits and systems for efficient embedded AI. She is Editor for NPJ Robotics, IOP Neuromorphic Computing and Engineering, Frontiers in Neuroscience, IEEE JETCAS and TCASI.
\end{IEEEbiography}

\vfill

\AddToHook{enddocument/afteraux}{%
\immediate\write18{
cp output.aux main.aux
}%
}
\end{document}